\pdfoutput=1
\documentclass{article}

\usepackage{microtype}
\usepackage{graphicx}
\usepackage{booktabs}
\usepackage{multirow}
\usepackage{xcolor}
\usepackage{hyperref}

\usepackage[preprint]{icml2026}

\usepackage{amsmath}
\usepackage{amssymb}
\usepackage{mathtools}
\usepackage{amsthm}
\usepackage[capitalize,noabbrev]{cleveref}
\usepackage{needspace}

\theoremstyle{plain}
\newtheorem{theorem}{Theorem}
\newtheorem{proposition}{Proposition}
\newtheorem{lemma}{Lemma}
\newtheorem{corollary}{Corollary}
\theoremstyle{definition}
\newtheorem{definition}{Definition}

\theoremstyle{remark}
\newtheorem{remark}{Remark}

\newcommand{\E}{\mathbb{E}}
\newcommand{\Prob}{\mathbb{P}}
\newcommand{\TV}{\mathrm{TV}}

\newcommand{\Var}{\mathrm{Var}}
\newcommand{\Cov}{\mathrm{Cov}}
\newcommand{\Poi}{\mathrm{Poisson}}
\newcommand{\law}{\mathcal{L}}
\newcommand{\X}{\mathcal{X}}
\newcommand{\Pc}{\mathcal{P}}
\newcommand{\qbar}{\bar q}
\newcommand{\ind}{\mathbf{1}}

\newcommand{\Holder}{\mathcal{H}^{s}_{R}}

\icmltitlerunning{Copying Up to Coincidence}

\begin{document}

\twocolumn[
\icmltitle{Copying Up to Coincidence:\\ Sharp Prices of Novelty and Privacy in Generative Sampling}

\icmlsetsymbol{equal}{*}

\begin{icmlauthorlist}
\icmlauthor{Yuda Bi}{equal,trends}
\icmlauthor{Haoming Yang}{equal,cmu}
\icmlauthor{Jiaxiao Cai}{upenn}
\icmlauthor{Zhuolin Li}{gatech}
\icmlauthor{Yinghao Fang}{uhrs}
\icmlauthor{Vince D. Calhoun}{gatech,trends}
\end{icmlauthorlist}

\icmlaffiliation{trends}{Tri-Institutional Center for Translational Research in Neuroimaging and Data Science (TReNDS), Georgia State University, Georgia Institute of Technology and Emory University, Atlanta, GA, USA}
\icmlaffiliation{cmu}{Carnegie Mellon University, Pittsburgh, PA, USA}
\icmlaffiliation{upenn}{University of Pennsylvania, Philadelphia, PA, USA}
\icmlaffiliation{gatech}{Georgia Institute of Technology, Atlanta, GA, USA}
\icmlaffiliation{uhrs}{University of Health and Rehabilitation Sciences, Qingdao, China}
\icmlcorrespondingauthor{Yuda Bi}{yudabitrends@gmail.com}

\icmlkeywords{generative models, memorization, novelty, differential privacy, private sampling, unbiasedness, Cramer-Rao}

\vskip 0.3in
]

\printAffiliationsAndNotice{\icmlEqualContribution}

\begin{figure*}[t]
\centering
\includegraphics[width=\textwidth]{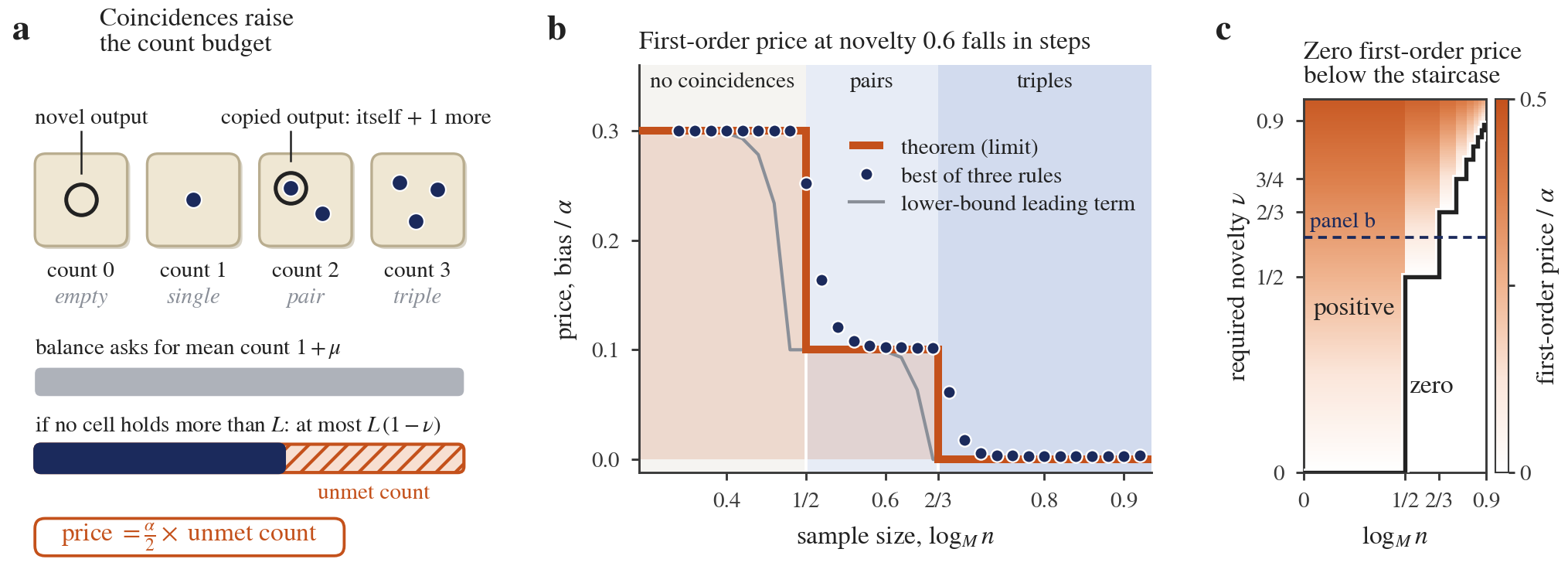}
\caption{Coincidences raise the count budget. (a)~Balance asks the output cell for mean count $1+\mu$; at novelty $\nu$, if no cell holds more than $L$ observations, the mean count is at most $L(1-\nu)$; the first-order price is $\alpha/2$ times the unmet count. (b)~Simulated bias of the best of three count-weight rules on a two-level profile (points), the limit of \cref{thm:staircase} (steps) and the leading term of a finite-sample lower bound with its remainder dropped (grey), at $\nu=0.6$, $M=10^{12}$ and $\alpha=0.1$ (\cref{app:staircase-check}). Near the transitions neither curve is a finite-sample optimum. (c)~The first-order price of \cref{thm:staircase}, computed from the theorem: it is zero below the staircase $\nu=1-1/L$, where $L$ is the count of the fullest cells at that sample size, and a second-order price remains there (\cref{sec:second}); dashed, the slice in (b).}
\label{fig:hero}
\end{figure*}

\newcommand{\txtLowMin}{0.83}\newcommand{\txtLowMax}{0.92}\newcommand{\txtHighMin}{1.05}\newcommand{\txtHighMax}{1.17}\newcommand{\txtTwentyFourMin}{0.84}\newcommand{\txtThirtyTwoMin}{0.94}\newcommand{\cellBracketMin}{0.92}\newcommand{\cellBracketMax}{1.00}\newcommand{\txtHorizon}{12}
\newcommand{\cellExamplePolygon}{0.991}
\newcommand{\cellExampleCS}{1.140}

\newcommand{\privCstarShort}{0.1544}
\newcommand{\privCstar}{0.15441}
\newcommand{\privCstarSix}{0.154411}
\newcommand{\privDstar}{0.47767}
\newcommand{\privSstar}{0.6767}
\newcommand{\privRstar}{3.09}
\newcommand{\privFixedLevel}{0.278}
\newcommand{\privEnumCases}{6}
\newcommand{\privEnumMaxN}{14}
\newcommand{\privEnumMaxM}{6}
\newcommand{\privEnumRatioMin}{0.45}
\newcommand{\privEnumRatioMax}{0.57}
\newcommand{\privRandMaxM}{400}
\newcommand{\privRandRatioMax}{0.992}
\newcommand{\privSmallBias}{0.044}
\newcommand{\privSmallBound}{0.0098}
\newcommand{\privSearchMax}{0.154410}
\newcommand{\privCompareDraws}{20{,}000}
\newcommand{\privLpLowerCases}{84}
\newcommand{\privLpLowerTight}{14}
\newcommand{\privLpLowerMaxN}{6}
\newcommand{\privLpLowerMaxM}{5}
\newcommand{\privEgM}{5\cdot10^{4}}
\newcommand{\privEgBias}{0.01}
\newcommand{\privEgEps}{0.05}
\newcommand{\privEgNLower}{1.46\cdot10^{7}}
\newcommand{\privEgNRule}{1.54\cdot10^{7}}
\newcommand{\privEgNPublished}{9.65\cdot10^{7}}
\newcommand{\privEgNEarlier}{8.3\cdot10^{5}}
\newcommand{\privEgGapPercent}{6}
\newcommand{\privGapAtOne}{1.77}
\newcommand{\privOpenFactorAtOne}{1.72}
\newcommand{\privEgCLower}{0.146}
\newcommand{\privEgCRule}{0.154}
\newcommand{\privEgCPublished}{0.965}
\newcommand{\privEgCEarlier}{0.008}
\newcommand{\privNoiseMin}{0.002}
\newcommand{\privNoiseMax}{0.014}
\newcommand{\privLpCases}{36}
\newcommand{\privLpMax}{-0.047}
\newcommand{\privLocalEnumCases}{5}
\newcommand{\privLocalSimCases}{16}
\newcommand{\privLocalMaxZ}{1.7}
\newcommand{\privLocalEgBias}{0.0338}
\newcommand{\privLocalEgLeading}{0.0338}
\newcommand{\privLocalTruncBias}{0.0076}
\newcommand{\privLocalTruncFree}{0.0002}

\begin{abstract}
Copying a uniformly chosen training observation is unbiased after averaging over training sets, yet novelty and privacy forbid it. We ask how much bias, in total variation between the average output law and the data law, a generator must then accept. With $n$ observations in $M$ nearly equally likely cells, a copied observation lies in a cell that holds about $1+n/M$ observations on average. When cell probabilities vary by a factor $1\pm\alpha$, each unit by which a generator's output cell falls short of this mean count costs worst-case bias $\alpha/2$ to first order. Each constraint caps the mean count at a budget: it is $L(1-\nu)$ for novelty $\nu$ when no cell holds more than $L$ observations, $0$ when every observed cell is blocked, and $e^{\varepsilon}n/M$ under $\varepsilon$-differential privacy. Novelty is therefore free at first order once $n$ exceeds $M^{1-1/\lceil1/(1-\nu)\rceil}$, up to powers of $\alpha$, and costs $\alpha\nu/2$ when no two observations share a cell. When the budget suffices, we determine the second-order price for generators that adapt to the entire sample. Over all laws on $M$ cells, the least bias of private sampling is $C_\star M/(n\varepsilon)$ to leading order as $M\to\infty$, $\varepsilon\to0$ and $n\varepsilon/M\to\infty$, with $C_\star\approx\privCstarShort$; the rule that attains it adds no noise, and published rules give a constant of about $1$.
\end{abstract}

\section{Introduction}
\label{sec:intro}

Generative models are expected to produce novel outputs while staying faithful to the data distribution. Generalization has been framed as achieving novelty and fidelity together \citep{marion2026rethinking}, for diffusion models as creativity without loss of quality \citep{shah2025generation}, and for language generation as producing valid unseen strings with breadth \citep{kleinberg2024language,kalavasis2025limits}. Memorization and extraction studies recover training examples from language and diffusion models \citep{carlini2023extracting,carlini2023quantifying}, and privacy and copyright guarantees limit how much an output may depend on any single example \citep{dwork2006calibrating,vyas2023provable}.

Yet copying a uniformly chosen training observation is exactly faithful in one precise sense: after averaging over training sets, its output has the data distribution. Novelty and privacy both forbid copying, and we ask what the departure must cost. We measure the cost by the total variation distance between the average output law and the data law, the single-output criterion of private sampling \citep{raskhodnikova2021sampling}. It is the largest difference, over regions, between the probabilities that one generated record and one population draw fall in the region. It thus measures how faithfully generated records stand in for population draws, as in synthetic-data release. The closest results show that calibrated language models must hallucinate at a rate close to the fraction of facts seen once in training \citep{kalai2024calibrated}. Generation in the limit can always produce unseen valid strings \citep{kleinberg2024language}, but not with breadth for a large class of generators \citep{kalavasis2025limits}. We instead fix a required novelty probability and determine the optimal bias, with matching constants.

\paragraph{One ledger.}
Divide the data space into $M$ cells that receive $\mu=n/M$ training observations on average; two observations in the same cell form a \emph{coincidence}. A copied observation lies in a cell that holds itself and its coincidences, about $\mu$ of them: for large $M$ its count is close in law to $1+\Poi(\mu)$, with mean $1+\mu$ and variance $\mu$. A rule with fixed count weights is unbiased to first order in $\alpha$ exactly when its output cell reproduces this mean, and to second order exactly when it also reproduces this variance; we call these requirements \emph{balance} (\cref{lem:balance}). The mean requirement binds every generator. In the local class $\Pc_\alpha$, where cell probabilities vary by a factor $1\pm\alpha$ around $1/M$, each unit by which the mean count of the output cell falls short of $1+\mu$ costs at least $\alpha/2$ to first order (\cref{prop:ledger}, for $\mu\le1$).

Constraints cap the mean count. An output is novel when its cell holds no training observation, so if no cell holds more than $L$ observations, a generator that is novel with probability $\nu$ reaches mean count at most $L(1-\nu)$ (\cref{fig:hero}(a)). In the sparse samples of \cref{thm:staircase}, cells holding more than $L$ observations add only a vanishing amount to this bound (\cref{lem:budget}). \Cref{tab:budget} lists this \emph{count budget} for each constraint; balance and budget together form the ledger, and the first-order price is $\alpha/2$ times the amount by which the budget falls short of $1+\mu$. Balance comes from the covariance-with-the-score identity behind Cram\'er--Rao bounds \citep{rao1945information,cramer1946mathematical}, applied to cell counts (\cref{sec:sharpness}).

\begin{table}[t]
\caption{First-order balance requires mean output count $1+\mu$, the mean count that copying attains. Each row gives the largest mean count $\bar c$ that a constraint allows; the first-order price in $\Pc_\alpha$ is then $\frac\alpha2[1+\mu-\bar c]_+$, with $[x]_+:=\max\{x,0\}$.}
\label{tab:budget}
\centering\small
\begin{tabular}{@{}lll@{}}
\toprule
Constraint & Budget $\bar c$ & Result\\
\midrule
novelty $\nu$, fullest cell holds $L$ & $L(1-\nu)$ & \cref{thm:staircase}\\
novelty $\nu$, fixed $\mu$ & unlimited & \cref{cor:nocap}\\
novelty $\nu$, cap $\ell$ & $\ell(1-\nu)$ & \cref{thm:price}\\
every observed cell blocked & $0$ & \cref{cor:zerocap}\\
$\varepsilon$-differential privacy & $\mu e^{\varepsilon}$ & \cref{thm:privacy}(a)\\
\bottomrule
\end{tabular}
\end{table}

\paragraph{Results.} With the budgets of \cref{tab:budget}, the first-order prices are as follows.
\begin{itemize}\setlength{\itemsep}{1pt}\setlength{\parskip}{0pt}\setlength{\topsep}{2pt}
\item \emph{The sample as the budget.} Larger samples contain fuller cells, which raise the budget. When no two observations share a cell ($\alpha^{-2}\ll n\ll\sqrt M$), novelty $\nu$ costs $\alpha\nu/2$; with pairs it costs $\frac\alpha2[2\nu-1]_+$; when the fullest cells hold $L$ observations it costs $\frac\alpha2[1-L(1-\nu)]_+$ as $\mu\to0$ (\cref{thm:staircase}, \cref{fig:hero}(b)). Novelty $\nu$ is free at first order once $n\gg M^{1-1/L_\nu}$, $L_\nu=\lceil1/(1-\nu)\rceil$, up to powers of $\alpha$ (\cref{cor:threshold}, \cref{fig:hero}(c)).
\item \emph{An ample budget.} At fixed $\mu$ the fullest cell grows with $M$, and the price is of second order: $\alpha^2/8$ times the distance from the variance $\mu$ that balance requires to the variances attainable at mean $1+\mu$ (\cref{cor:nocap}). Even the novelty of a fresh observation under equal cell probabilities costs only at second order.
\item \emph{Output policies.} A cap on the training count of the output cell, and filters that block every output matching the training data, restore a first-order price (\cref{thm:price,cor:zerocap}).
\item \emph{Privacy.} A private generator cannot favor well-sampled cells by more than a factor $e^{\varepsilon}$ per observation, which caps the mean count near $\mu e^{\varepsilon}$ (\cref{thm:privacy}(a)). Over all laws, whose hardest cases hide a set of low-probability cells, we find the leading constant $C_\star\approx\privCstarShort$ of private sampling as $\varepsilon\to0$, against about $1$ for published rules \citep{cheu2025multisampling,tasnim2025reveal} (\cref{thm:privacy}(b)).
\end{itemize}

\paragraph{Techniques.}
All lower bounds hold for generators that adapt to the entire sample. They test the generated output against the posterior distribution, given the sample, of a random perturbation of the cell probabilities. At first order, a two-level perturbation detects any shortfall in mean count (\cref{prop:ledger}). At second order one test is not enough: an adaptive rule can shift its mean count to improve its curvature. An odd test detects the mean shift and an even test the variance mismatch; both are run in the same random experiment, and a weighted sum of their bounds cancels the shift (\cref{prop:certificates}). An explicit count-weight rule, padded with a small mass at empty cells so that novelty holds at every law of the class, attains the bound (Algorithm~\ref{alg:matching}).
\section{Model and the Count Ledger}
\label{sec:setup}

\paragraph{The sampling target.}
The training sample is $S=(X_1,\ldots,X_n)$, drawn i.i.d.\ from a law $p$ on a standard Borel space $\X$. A generator is a Markov kernel $Q$ that returns a law $q_S$ and draws $Y\sim q_S$; it includes both training and sampling randomness. Define its average output law and worst-case bias by
\begin{equation}
 \qbar_p:=\E_Sq_S,\qquad
 \beta(Q;\Pc):=\sup_{p\in\Pc}\TV(\qbar_p,p).
\end{equation}
We call $Q$ unbiased over $\Pc$ when this bias is zero. In the Poisson design, the sample size is an independent $\Poi(n)$ variable and the expectation includes it.

The average law is the distribution of one output when the full training-and-generation procedure is repeated. It differs from the law of a single fitted model. For example, with one fair-coin observation, copying outputs the observed side. Averaged over samples this is the coin law, so the bias is zero, yet each fitted law is a point mass at distance $1/2$ from it. In general,
$\TV(\qbar_p,p)\le\E_S\TV(q_S,p)$.
The latter also measures variation between training sets; our target isolates systematic distortion of sampling frequencies.

\paragraph{Resolution and novelty.}
Let cells $B_1,\dots,B_M$ partition $\X$, and let $B(x)$ be the cell containing $x$. The output count and novelty probability are
\[
 \begin{gathered}
 c(Y):=\#\{i:X_i\in B(Y)\},\\
 \nu_p(Q):=\Prob_p(c(Y)=0).
 \end{gathered}
\]
A novel output selects an empty cell. These quantities depend on the chosen partition: an output farther from every observation than the largest cell diameter is novel.

\begin{definition}[Cell model]
\label{def:cell}
A space is partitioned into $M$ cells (or is a set of $M$ points) and $p_0$ gives each cell mass $1/M$. For
$\alpha\in(0,1)$ the class $\Pc_\alpha$ contains the laws with density $\lambda_k$ relative to $p_0$ on cell $k$, where
$\lambda_k\in[1-\alpha,1+\alpha]$ and $M^{-1}\sum_k\lambda_k=1$. Put $\mu=n/M$; in the Poisson design the counts $c_k$ are independent $\Poi(\mu\lambda_k)$. We call the empirical distribution of $(\lambda_k)$ the \emph{profile}.
\end{definition}

\paragraph{Constraints.}
A multiplicity cap $\ell$ allows output only in \emph{eligible} cells, those holding at most $\ell$ training observations. If no cell is eligible, an event of exponentially small probability in our regimes (\cref{app:cell-setting}), the generator outputs $p_0$; we call this the cap convention.

Novelty is required uniformly: $\nu_p(Q)\ge\nu$ for \emph{every} $p\in\Pc_\alpha$, not only for the flat law $p_0$. We call this \emph{uniform novelty}.

\paragraph{A reference count law.}
The class is invariant under relabeling cells, and positions within a cell carry no information about $p$, since every law in the class has the same within-cell law. Averaging a generator over relabelings and redrawing its output from $p_0$ inside the chosen cell therefore gives a count-weight rule whose worst-case bias is no larger and whose minimum novelty over the class is no smaller (\cref{lem:reduction}). Such a rule selects cell $k$ proportionally to $w(c_k)$ and samples from $p_0$ within it. The weights may depend on the entire count histogram; we call them fixed when they do not.

For \emph{fixed} nonzero weights supported on $\{0,\ldots,\ell\}$, the output count at $p_0$ converges, as $M\to\infty$ in either design, to the \emph{reference law}
\begin{equation}
 \label{eq:reference}
 m_c:=\frac{w(c)\pi_c(\mu)}{\sum_{c'}w(c')\pi_{c'}(\mu)},
 \qquad \pi_c(\mu)=e^{-\mu}\frac{\mu^c}{c!},
\end{equation}
and its mass $m_0$ at zero is the limiting novelty at $p_0$. The \emph{limiting bias} of a fixed rule is its bias as $M\to\infty$ with $\mu$ and the profile fixed.

\begin{lemma}[First- and second-order balance]
\label{lem:balance}
Fix $\mu>0$ and nonzero weights supported on $\{0,\ldots,\ell\}$, with reference law $m$. As $\alpha\to0$, the worst-case limiting bias over mean-one profiles in $[1-\alpha,1+\alpha]$ is $o(\alpha)$ if and only if $\E_mc=1+\mu$. It is $o(\alpha^2)$ if and only if, additionally, $\Var_m(c)=\mu$.
\end{lemma}

This is the first-two-moment part of \cref{thm:multiplicity} in \cref{app:cell}; \cref{sec:sharpness} gives the response calculation. Copying has unbounded weights $w(c)=c$, so it lies outside \eqref{eq:reference}, but the same formula gives its limiting output count $1+\Poi(\mu)$ at $p_0$, whose mean $1+\mu$ and variance $\mu$ are exactly these two targets.

\paragraph{Balance and budget.}
The lemma concerns fixed weights. Its first-order half holds for every generator, as a lower bound in terms of the mean count of the output cell.

\begin{proposition}[Mean-count certificate]
\label{prop:ledger}
Let $M\to\infty$ and $\alpha\to0$ with $\alpha(\log M)^{3/2}\to0$ and $M\alpha\to\infty$, and let $\mu=\mu_M\in(0,1]$. In either sampling design, uniformly over $\bar c\ge0$ and over generators $Q$, capped or not, with $\E_p\,c(Y)\le\bar c$ for every $p\in\Pc_\alpha$,
\[
 \beta(Q;\Pc_\alpha)\ \ge\ \frac\alpha2\,\bigl[1+\mu-\bar c\bigr]_+-o(\alpha).
\]
\end{proposition}

We call $\bar c$ the \emph{count budget} that a constraint allows and $1+\mu-\bar c$ the unmet count. The restriction $\mu\le1$ keeps the remainder uniform as $\mu\to0$; for fixed $\mu>1$, \cref{thm:price,thm:privacy} give the same bound for capped and for private generators. Without a cap the budget comes from the sample: a generator with novelty at least $\nu$ has mean output count at most $L(1-\nu)$ plus the expected total number of observations in cells holding more than $L$, for every integer $L$ (\cref{lem:budget}; proofs in \cref{app:staircase}).

\section{First-Order Prices}
\label{sec:multiplicity}

Balance asks for a reference count law with mean $1+\mu$ and variance $\mu$ (\cref{lem:balance}). If counts are restricted to $\{0,\ldots,\ell\}$, a law placing mass at least $\nu$ at zero has mean at most $\ell(1-\nu)$, so the required mean is feasible precisely when
\[
 \nu\le\nu_\ell:=1-(1+\mu)/\ell.
\]
In this feasible branch, define the remaining mismatch:
\begin{equation}
 \label{eq:kappa-main}
 \kappa^\star_\ell(\nu):=
 \min_{\substack{m\text{ on }\{0,\ldots,\ell\}\\
                  \E_mc=1+\mu,\;m_0\ge\nu}}
       |\Var_m(c)-\mu|.
\end{equation}
It is zero when some admissible law has variance exactly $\mu$, for instance when $\nu\le\mu^2/2$, $\mu\le(\sqrt5-1)/2$ and $\ell\ge2$ (\cref{app:cell-quantitative}). Otherwise it is the distance from $\mu$ to the variances that admissible laws can reach, which form an interval (\cref{sec:second}).

\begin{samepage}
\begin{theorem}[Price of novelty under a cap]
\label{thm:price}
Fix $\mu>0$, an integer cap $\ell\ge1$, and $0\le\nu<1$. Let $Q$ range over all generators obeying the cap convention with novelty at least $\nu$ under every $p\in\Pc_\alpha$. In either sampling design, as $\alpha\to0$ and $M\alpha^4\to\infty$, their minimax bias is
\[
\inf_Q\beta(Q;\Pc_\alpha)=
\begin{cases}
\alpha^2\kappa^\star_\ell(\nu)/8+o(\alpha^2),&\nu\le\nu_\ell,\\
\frac\alpha2[1+\mu-\ell(1-\nu)]+o(\alpha),&\nu>\nu_\ell.
\end{cases}
\]
Count-weight rules attain both leading terms. The lower bounds allow adaptation to the entire sample.
\end{theorem}
\end{samepage}

The linear branch is the price of the unmet count $1+\mu-\ell(1-\nu)$. A posterior argument gives the lower bound for every capped generator (\cref{sec:sharpness}), and a rule that outputs only in empty cells and in cells holding exactly $\ell$ observations attains it. The cap $\ell=0$ blocks every observed cell, as deployed matching filters do \citep{salva2023codereferencing,ippolito2023preventing}, and costs $\alpha(1+\mu)/2$ (\cref{cor:zerocap}).

\paragraph{Sparse samples: the sample as a cap.}
When $\mu\to0$, few cells hold several observations, and the count of the fullest cells plays the role of the cap $\ell$. Let
\[
 \Lambda_L:=M\min_{i\le L}\Prob_{p_0}(c_k=i),
\]
where $c_k$ is the count of a fixed cell. In the Poisson design with $\mu\le1$ the minimum is attained at $i=L$, so $\Lambda_L$ is the expected number of cells holding $L$ observations.

\begin{theorem}[Coincidence staircase]
\label{thm:staircase}
Fix an integer $L\ge1$ and $0\le\nu<1$. Let $M\to\infty$ and $\alpha\to0$ with $\alpha(\log M)^{3/2}\to0$, and let $\mu=\mu_M\in(0,1]$ satisfy $\Lambda_L\alpha^2\to\infty$ and $M\mu^{L+1}\to0$. In either sampling design, over all generators whose novelty is at least $\nu$ under every $p\in\Pc_\alpha$,
\[
 \inf_Q\beta(Q;\Pc_\alpha)=\frac\alpha2\bigl[1-L(1-\nu)\bigr]_++o(\alpha).
\]
\end{theorem}

In words, cells holding $L$ observations are plentiful and cells holding more are absent, which, since $\Lambda_L\asymp n^L/M^{L-1}$, means $M^{1-1/L}\ll n\ll M^{1-1/(L+1)}$ up to powers of $\alpha$. The sample then acts as the cap $\ell=L$ of \cref{thm:price}, with $\mu\to0$. When the price is positive, a rule that outputs only in empty cells and in cells holding exactly $L$ observations attains it (\cref{prop:staircase-finite}(b)).

\begin{corollary}[Below the birthday scale]
\label{cor:birthday-cell}
If $n^2/M\to0$, $n\alpha^2\to\infty$ and $\alpha(\log M)^{3/2}\to0$, then $\inf_Q\beta(Q;\Pc_\alpha)=\alpha\nu/2+o(\alpha)$: without coincidences every unit of novelty is paid at first order. The rule that selects a uniformly chosen empty cell with probability close to $\nu$ and otherwise copies attains it.
\end{corollary}

\begin{corollary}[The sample size at which novelty becomes free]
\label{cor:threshold}
Let $L_\nu:=\lceil1/(1-\nu)\rceil$, and let $\mu_M\to0$ and $\alpha\to0$ with $\alpha(\log M)^{3/2}\to0$.
\begin{enumerate}
\item[(a)] If $\Lambda_{L_\nu}\alpha^2\to\infty$, then $\inf_Q\beta(Q;\Pc_\alpha)=o(\alpha)$.
\item[(b)] If $L_\nu\ge2$, $M\mu^{L_\nu}\to0$ and $\Lambda_{L_\nu-1}\alpha^2\to\infty$, then $\inf_Q\beta(Q;\Pc_\alpha)=\frac\alpha2[1-(L_\nu-1)(1-\nu)]+o(\alpha)$, which is of exact order $\alpha$.
\end{enumerate}
Up to powers of $\alpha$, this identifies the threshold exponent $1-1/L_\nu$, away from the crossover window $n\asymp M^{1-1/L_\nu}$. If $\nu=1-1/k$ for an integer $k$, then $L_\nu=k$ and the exponent is $\nu$.
\end{corollary}

Proofs and a finite-sample form are in \cref{app:staircase}.

\paragraph{Where non-novel outputs go.}
Back at fixed $\mu$, the first-order argument behind \cref{thm:price} also shows where an almost unbiased generator must place its non-novel outputs.

\begin{samepage}
\begin{corollary}[Duplication law]
\label{cor:duplication}
Under the assumptions and limit of \cref{thm:price}, if $\beta(Q;\Pc_\alpha)=o(\alpha)$, then some $p\in\Pc_\alpha$ satisfies
\[
\E_p[c(Y)\mid c(Y)\ge1]\ge\frac{1+\mu-o(1)}{1-\nu}.
\]
\end{corollary}
\end{samepage}

\Cref{cor:duplication-finite} gives a finite-sample form. The law concerns the training count of the output cell, not the regeneration of individual training points \citep{kandpal2022deduplicating}.

\section{The Second-Order Price: When the Budget Suffices}
\label{sec:second}

\begin{figure*}[t]
  \centering
  \includegraphics[width=\textwidth]{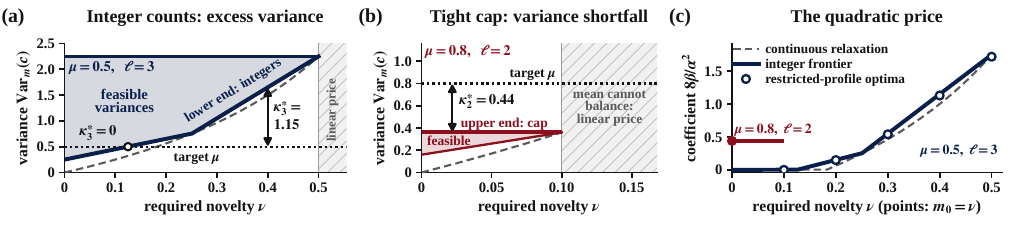}
  \caption{Two sources of quadratic bias at fixed $\mu$. (a)~Integer counts: at $\mu=0.5$ and $\ell=3$ the attainable variances rise above the target $\mu$. (b)~A tight cap: at $\mu=0.8$ and $\ell=2$ the largest attainable variance stays below $\mu$. (c)~The coefficient $\kappa^\star_\ell(\nu)$ at $\mu=0.5$, $\ell=3$ (solid; dashed, the continuous relaxation) and at $\mu=0.8$, $\ell=2$ (red, ending at $\nu_\ell=0.1$, beyond which the price is linear by \cref{thm:price}). Points: numerical optimization over two- and three-level profiles at $\alpha=0.025$, with mass $m_0=\nu$ at zero; each bar rises to the largest bias of the explicit rule over sampled profiles (values in \cref{tab:frontier-points}).}
  \label{fig:frontier}
\end{figure*}

At fixed $\mu$ the fullest cell of the sample grows with $M$. Without a cap the budget is then unlimited, the required mean is always feasible, and the price of novelty is governed by the limit of the mismatch \eqref{eq:kappa-main}.

\begin{theorem}[Price of novelty]
\label{cor:nocap}
Fix $\mu>0$ and $0\le\nu<1$, and let $Q$ range over all generators, with no cap, whose novelty is at least $\nu$ under every $p\in\Pc_\alpha$. Put $\kappa^\star_\infty(\nu):=\lim_{\ell\to\infty}\kappa^\star_\ell(\nu)$. In either sampling design, as $\alpha\to0$ with $M\alpha^4\to\infty$ and $\alpha(\log M)^3\to0$,
\[
 \inf_Q\beta(Q;\Pc_\alpha)=\alpha^2\kappa^\star_\infty(\nu)/8+o(\alpha^2).
\]
\end{theorem}

The limit is reached at a finite cap and equals the positive part of the least variance excess (proof in \cref{app:cell-proofs}):
\[
 \kappa^\star_\infty(\nu)=\bigl[(2j+1)(1+\mu)-j(j+1)(1-\nu)-(1+\mu)^2-\mu\bigr]_+,
\]
where $j=\lfloor(1+\mu)/(1-\nu)\rfloor$; write $\tilde\kappa(\nu)$ for the bracketed expression. For example, matching the novelty $e^{-\mu}$ of a fresh observation under $p_0$ costs $3.03\,\alpha^2/8$ at $\mu=0.5$, whereas blocking every observed cell costs $\alpha(1+\mu)/2$, about twenty times more at $\alpha=0.1$. This novelty level is the missing mass that the Good--Turing estimate tracks and the rate at which calibrated language models produce unseen facts \citep{kalai2024calibrated}.

\paragraph{Where the second-order price comes from.}
Without a cap, only the least attainable variance can bind. It is reached by putting the smallest allowed mass at count zero and the rest on the two integers around the conditional mean $(1+\mu)/(1-\nu)$. Integer counts force this variance above $\mu$: at $\mu=0.5$ and $\nu=0.4$ the masses $0.4,0.3,0.3$ on counts $0,2,3$ have variance $1.65$, so $\kappa^\star_3(0.4)=\kappa^\star_\infty(0.4)=1.15$. A non-integer count $2.5$ on every occupied output would give $1$, the value of the continuous relaxation $(1+\mu)^2\nu/(1-\nu)-\mu$; the difference is the integer correction (\cref{fig:frontier}(a)). Under a finite cap $\ell$ the largest attainable variance, $(1+\mu)(\ell-1-\mu)$ with mass only at $0$ and $\ell$, can also fall short of $\mu$ (\cref{fig:frontier}(b); \cref{app:worked}). Hence $\kappa^\star_\ell(\nu)=\max\{\tilde\kappa(\nu),\mu-(1+\mu)(\ell-1-\mu),0\}$ for $\nu\le\nu_\ell$. Both endpoint laws have mean $1+\mu$, so mixing them reaches every variance in between (formulas and finite-sample bounds in \cref{app:cell-quantitative}).

\paragraph{Sparse samples at second order.}
When $\mu\to0$ and the coincidences in the sample cover the required mean count, the same frontier applies with $\mu=0$.

\begin{corollary}[Coincidences turn a linear price into a quadratic one]
\label{cor:pairs}
Fix $0<\nu<1$ and an integer $L\ge2$ with $\nu<1-1/L$. Let $\mu_M\to0$, $\alpha(\log M)^3\to0$ and $\Lambda_L\alpha^4\to\infty$. Then
\[
 \inf_Q\beta(Q;\Pc_\alpha)=\frac{\alpha^2}8\,\kappa_0(\nu)+o(\alpha^2),
\]
where $\kappa_0(\nu)$, the closed form of $\kappa^\star_\infty(\nu)$ at $\mu=0$, equals $2j-j(j+1)(1-\nu)$ with $j=\lfloor1/(1-\nu)\rfloor$.
\end{corollary}

Here $\kappa_0$ is the piecewise-linear interpolation of the odds $\nu/(1-\nu)$ through $\nu=1-1/j$, $j\ge1$; in particular $\kappa_0(\nu)=2\nu$ for $\nu\le1/2$, so that for $\nu<1/2$ pairs alone reduce the price from $\alpha\nu/2$ to $\alpha^2\nu/4$.

\section{The Price of Privacy}
\label{sec:privacy}

A generator releasing one draw $Y\sim q_S$ is \emph{$\varepsilon$-differentially private} if $q_S(E)\le e^{\varepsilon}q_{S'}(E)$ for all events $E$ and samples $S,S'$ of size $n$ differing in one observation \citep{dwork2006calibrating}.

\paragraph{Privacy caps the mean count.}
Replace one observation $X_i$ by an independent copy and let $Y'$ be the output on the new sample. Since $Y'$ is independent of $X_i$ and has law $\qbar_p$, privacy gives ${\Prob(X_i\in B(Y))}\le{e^{\varepsilon}\Prob(X_i\in B(Y'))}={e^{\varepsilon}\sum_kp(B_k)\,\qbar_p(B_k)}$, the stability step of \citet{dwork2015preserving}. Summing over $i$,
\begin{equation}
\label{eq:dp-mean}
 \E_p\,c(Y)\le e^{\varepsilon}n\sum_kp(B_k)\,\qbar_p(B_k)\le e^{\varepsilon}\mu(1+\alpha)
\end{equation}
for every private generator and every $p\in\Pc_\alpha$, whereas balance requires $1+\mu$ (\cref{lem:balance}). Privacy thus puts $\mu e^{\varepsilon}$ in the place of $\ell(1-\nu)$ in \cref{thm:price}. For count weights, the same cap follows from the growth condition $w(c+1)\le e^{\varepsilon}w(c)$: each additional observation in a cell raises its weight by at most the factor $e^{\varepsilon}$.

Private sampling asks the same question over all laws \citep{raskhodnikova2021sampling}: let $\Pc_\infty$ contain all laws with constant density on each cell. Its hardest laws hide a set of light cells, cells of low probability, which $\Pc_\alpha$ excludes, so the bias is no longer $\alpha/2$ times an unmet count. For $\varepsilon\le1$ the least bias over $\Pc_\infty$ has order $1/(\mu\varepsilon)$. The best published constants are $1/120$ in a lower bound for count-based samplers with Poisson sample sizes \citep[Lemma~4.4]{raskhodnikova2022sampling} and about $1$ in upper bounds \citep{cheu2025multisampling,tasnim2025reveal} (\cref{tab:privacy}). \Citet[Theorem~4.10]{raskhodnikova2022sampling} extend the order of the lower bound to all private samplers at fixed $n$, without an explicit constant.

\begin{theorem}[Price of privacy]
\label{thm:privacy}
Let $Q$ range over the $\varepsilon$-differentially private generators at sample size $n$, and let
\[
 C_\star:=\max_{d>0}\frac{d\,e^{-1-d}}{d+e^{-1-d}}\approx\privCstarShort.
\]
\begin{enumerate}
\item[(a)] \emph{Local class.} Fix $\mu>0$ and $\varepsilon>0$. In the limit of \cref{cor:nocap}, with $[x]_+:=\max\{x,0\}$,
\[
 \inf_Q\beta(Q;\Pc_\alpha)=\tfrac\alpha2\bigl[1+\mu-\mu e^{\varepsilon}\bigr]_++o(\alpha).
\]
\item[(b)] \emph{All laws.} As $M\to\infty$ and $\mu\varepsilon\to\infty$,
\[
 \frac{C_\star\,(1-o(1))}{\mu\,(e^{\varepsilon}-1)}\le\inf_Q\beta(Q;\Pc_\infty)\le\frac{C_\star\,(1+o(1))}{\mu\,\varepsilon}.
\]
\end{enumerate}
The lower bounds hold for every private generator, and count-weight rules attain the upper bounds. The rule for (b) adds no noise; on every sample its cell probabilities are within the upper bound, in total variation, of the empirical cell frequencies.
\end{theorem}

\emph{Part (a).} Privacy is free to first order exactly when $\mu(e^{\varepsilon}-1)\ge1$; as $\varepsilon\to0$ at fixed $\mu$ its price rises to $\alpha/2$, the bias of outputting $p_0$. The lower bound combines \eqref{eq:dp-mean} with the posterior test of \cref{sec:sharpness} that also gives \cref{prop:ledger} (two-level prior, truncated at a cap of order $\log M$). The exponential mechanism with the count as score \citep{mcsherry2007mechanism} attains it, with exponent $\varepsilon-o(1)$, or $\log(1+1/\mu)$ when privacy does not bind, truncated as in \cref{app:privacy}.

\emph{Part (b).} Since $\mu\varepsilon\to\infty$ there, the local first-order price of (a) is zero; the cost comes from the light cells. The two bounds match as $\varepsilon\to0$. For $\varepsilon>3.03$, the published weights $c+1/(e^{\varepsilon}-1)$, with bias at most $1/(\mu(e^{\varepsilon}-1))$, improve on the upper bound in (b) (\cref{app:privacy}).

\begin{table}[t]
\caption{Private sampling on $M$ cells: the sample size needed for bias $\beta_0$ at privacy level $\varepsilon$, in units of $M/(\beta_0\varepsilon)$; compare $C_\star\approx\privCstarShort$. Lower bound: smallest $n$ allowed by the finite-$n$ bound of \cref{prop:dp-lower}. Rule: a sufficient size for the rule of \cref{thm:privacy}(b). Published: the fixed-mixing rule of \citet{tasnim2025reveal}. Earlier: the per-cell lower bound of \citet[Lemma~4.4]{raskhodnikova2022sampling}, available only for $\beta_0\le0.02$ and $\varepsilon\le1/\log(1/\beta_0)$. Computations in \cref{app:privacy}.}
\label{tab:privacy}
\centering\small
\setlength{\tabcolsep}{4pt}
\begin{tabular}[t]{rrrcccc}
\toprule
$M$ & $\beta_0$ & $\varepsilon$ & lower bound & rule & published & earlier\\
\midrule
1{,}000 & 0.05 & 0.5 & 0.102 & 0.156 & 0.731 & --\\
1{,}000 & 0.02 & 0.1 & 0.138 & 0.156 & 0.931 & 0.008\\
10{,}000 & 0.01 & 0.1 & 0.142 & 0.155 & 0.941 & 0.008\\
10{,}000 & 0.01 & 1 & 0.087 & 0.155 & 0.576 & --\\
50{,}000 & 0.01 & 0.05 & 0.146 & 0.154 & 0.965 & 0.008\\
\bottomrule
\end{tabular}

\end{table}

\paragraph{Why the constant is $C_\star$.}
The upper bound takes three steps.
(i)~The empirical cell frequencies average to $p$, so the bias is at most the distance from them. If count weights sum to $n$, that distance is at most the total excess of the weights over the counts, divided by $n$.
(ii)~Copying has no excess but violates the growth condition at empty cells; the published rule with the best worst-case guarantee restores it by adding $1/(e^{\varepsilon}-1)$ to every count, an excess near $M/\varepsilon$. A smoothed copy does better. The weight $c-d/\varepsilon$ obeys the growth condition once $c\ge(1+d)/\varepsilon$; below that, let the weight fall by the factor $e^{\varepsilon}$ per observation, to $e^{-1-d}/\varepsilon$ at an empty cell. Call a cell \emph{overweighted} if its weight exceeds its count: it receives at most $e^{-1-d}/\varepsilon$ too much, and every other cell at most $d/\varepsilon$ too little.
(iii)~Choose $d\le1$ on each sample so that the weights sum to $n$; if no such $d$ exists, $d=1$ already gives the bound below. When the weights sum to $n$, excess equals shortfall, and if a fraction $s$ of the cells is overweighted, both are at most
\[
 \frac M\varepsilon\min\bigl\{s\,e^{-1-d},(1-s)\,d\bigr\}\le\frac{C_\star M}{\varepsilon};
\]
dividing by $n$ gives the upper bound of \cref{thm:privacy}(b). The chosen $d$ moves little between neighboring samples, so no noise is needed: with $\varepsilon(1-o(1))$ in place of $\varepsilon$ in the weights, the rule is $\varepsilon$-private (\cref{prop:dp-rule} gives an explicit privacy level).

The lower bound sharpens the argument of \citet{raskhodnikova2021sampling}: hide a set of light cells of equal mass beside one heavy cell. Moving a cell into the set changes few observations, so privacy limits the factor by which the output probability of that cell can grow. But low bias puts nearly all light mass on the hidden set and almost none on the other light cells. Averaging over the hidden sets gives an inequality valid for every private generator at every $n$; optimizing its size and mass gives $C_\star$ (\cref{app:privacy}).

\section{How the Bounds Are Proved}
\label{sec:sharpness}

\paragraph{From a score identity to count balance.}
For a fixed sample size, let $g$ be a bounded, centered perturbation for which $p_t=p(1+tg)$ remains in the model for small $t$. If a generator is unbiased along this path, then for every bounded output statistic $h$,
\[
 \E_{p_t}h(Y)=\E_{p_t}h(X).
\]
Differentiating at zero gives the response identity
\[
 \E_p\!\left[h(Y)\sum_{i=1}^n g(X_i)\right]=\E_p[gh].
\]
The sample score records how much the observations favor the regions where $g$ is positive. An unbiased output must respond to that evidence at the same rate as fresh data.

In the cell class, perturbations change cell probabilities, while the conditional distribution inside a cell remains fixed. Cell indicators therefore translate the response constraint into a statement about training counts. Take $h=\ind_B$ and $g=\ind_B-p(B)$ for a cell $B$ and sum over cells. At the flat law the left side becomes $\E\,c(Y)-\mu$ and the right side $1-1/M$, so $\E\,c(Y)=1+\mu-1/M$: an unbiased output cell holds almost one more observation, on average, than a typical cell.

\subsection{Response and the Quadratic Coefficient}

For a fixed reference law $m$, a cell whose density relative to $p_0$ is $\lambda$ has relative output probability, or response,
\[
 \Psi_m(\lambda)=e^{-\mu(\lambda-1)}\sum_cm_c\lambda^c.
\]
If $F$ is the profile, the empirical distribution of cell densities, the average-law bias satisfies
\begin{equation}
 \label{eq:response-main}
 \TV(\qbar_p,p)=\tfrac12\E_F
 \left|\frac{\Psi_m(\lambda)}{\E_F\Psi_m}-\lambda\right|
 +O(M^{-1/2}).
\end{equation}
\Cref{thm:multiplicity} proves this uniformly over profiles for either sampling design. The denominator renormalizes output mass over all cells; it changes with the profile even though the weights were fixed at the flat law.

At $\lambda=1$, the response has value one and derivative $\E_mc-\mu$. Matching the derivative of the target response $\lambda$ therefore requires $\E_mc=1+\mu$. Under that condition, the second derivative is $\Var_m(c)-\mu$. This gives \cref{lem:balance}.

Write $x=\lambda-1$, so $\E_Fx=0$. Once the mean balances, the leading normalized density error is
\[
 \frac{\Var_m(c)-\mu}{2}
       \bigl(x^2-\E_Fx^2\bigr).
\]
Its largest mean absolute value is attained by a three-level profile: one quarter of cells have density $1-\alpha$, one half have density $1$, and one quarter have density $1+\alpha$. Here $x^2$ equals zero or $\alpha^2$ with equal probability, so its mean absolute deviation is $\alpha^2/2$. Combining this with the Taylor factor $1/2$ and the factor $1/2$ in TV gives $\alpha^2/8$ times the variance mismatch. No profile gives more: a variable in $[0,\alpha^2]$ has mean absolute deviation at most $\alpha^2/2$ (\cref{app:cell-expansion}). This calculation does not yet establish a minimax lower bound: a generator can inspect the histogram, infer which profile is more plausible, and change its weights accordingly.

\subsection{A Lower Bound for Sample-Adaptive Rules}

Randomly assign each cell a lower, central or higher density with probabilities $1/4,1/2,1/4$, then normalize the resulting law. Conditional on the whole training sample, the posterior distribution of those hidden assignments describes which perturbation the selected output cell is likely to carry. Testing the generated output against that posterior gives a bias certificate for every generator.

As in \cref{sec:intro}, an odd test detects mean-count mismatch and an even test detects curvature. The even certificate is used with either sign, so it captures both excess variance and the cap-induced variance shortfall.

\begin{proposition}[Two posterior certificates]
\label{prop:certificates}
In the setting and limit of \cref{thm:price}, draw the hidden levels as above with amplitude $\alpha(1-o(1))$, and let $c$ be the training count of the output cell ($c=0$ if no cell is eligible). Put $\delta:=\E c-(1+\mu)$ and $\Gamma:=\E[(c-\mu)^2-c]$, with expectations over levels, sample and output. Uniformly over generators $Q$ obeying the cap, $\beta(Q;\Pc_\alpha)\ge\frac{\alpha}{4}|\delta|-o(\alpha)$ and $\beta(Q;\Pc_\alpha)\ge\frac{\alpha^2}{8}|\Gamma|-o(\alpha^2)$.
Let $[\underline v,\bar v]$ be the variance interval of the laws admissible in \eqref{eq:kappa-main}. If the novelty of $Q$ is at least $\nu\le\nu_\ell$ throughout $\Pc_\alpha$, then $\Gamma\ge\underline v-\mu-2(\ell+\mu)|\delta|-o(1)$ and $\Gamma\le\bar v-\mu+(\ell-2\mu-1)\delta$.
\end{proposition}

In words, $\underline v$ and $\bar v$ are the least and the largest variance that a count law on $\{0,\ldots,\ell\}$ with mean $1+\mu$ and empty mass at least $\nu$ can have. Here $\Gamma=\Var(c)-\mu+\delta+\delta^2$, so at a balanced mean $\Gamma$ is the variance mismatch. An adaptive rule can shift its mean count, making $\delta\ne0$, to move $\Gamma$ toward zero. The odd certificate, computed in the \emph{same} random experiment, bounds the bias by that shift at first order. Since output counts are capped, the two constraints on $\Gamma$ give $|\Gamma|\ge\kappa^\star_\ell(\nu)-2(\ell+\mu)|\delta|-o(1)$, and adding $\alpha(\ell+\mu)$ times the first certificate to the second gives
\begin{align*}
 (1+\alpha(\ell+\mu))\beta&\ge\tfrac{\alpha^2}8|\Gamma|+\tfrac{\alpha^2(\ell+\mu)}4|\delta|-o(\alpha^2)\\
 &\ge\tfrac{\alpha^2}8\kappa^\star_\ell(\nu)-o(\alpha^2),
\end{align*}
the quadratic branch of \cref{thm:price}. A two-level prior doubles the constant of the first certificate and gives the linear branch; after truncation at a cap of order $\log M$ it also gives \cref{prop:ledger}. Full certificates and remainders are in \cref{prop:bump}.

\subsection{A Matching Generator}

\begin{algorithm}[t]
\caption{Implementing the matching count rule}
\label{alg:matching}
\begin{algorithmic}[1]
\STATE Fix the cell class $\Pc_\alpha$, $\mu$, cap $\ell$ and novelty target $\nu$.
\STATE If $\nu\le\nu_\ell$, choose a mean-$1+\mu$ count law whose variance is nearest $\mu$, by mixing the two variance endpoints.
\STATE Otherwise, put masses $\nu$ and $1-\nu$ at counts $0$ and $\ell$.
\STATE Add a small mass at count zero so that a finite-$M$ novelty bound is at least $\nu$ on every profile (\cref{lem:cert}; at fixed $n$, the binomial form of \cref{lem:uniform}).
\STATE Set weights proportional to $m_c/\pi_c(\mu)$ using this adjusted law ($\mathrm{Bin}(n,1/M)$ probabilities at fixed $n$). Count the sample in each cell.
\STATE Select a cell proportionally to its weight and draw from $p_0$ inside it. If all weights vanish, use the fallback of the cap convention (\cref{sec:setup}).
\end{algorithmic}
\end{algorithm}

\Cref{thm:price} requires novelty at every law of the class. For fixed weights the limiting novelty equals $m_0$ at the flat law but varies with the profile (\cref{lem:uniform}). The matching construction therefore adds a vanishing amount of mass at count zero before converting to weights, enough to cover the profile-dependent change and the finite-sample error; its contribution to the bias is $o(\alpha^2)$ (\cref{app:cell-proofs}). Every parameter of the rule is fixed before the sample is seen (Algorithm~\ref{alg:matching}; worked example in \cref{app:worked}). \Cref{fig:mechanism} in the appendix summarizes the argument.

\section{Numerical Checks}
\label{sec:experiments}
\label{sec:exp-cell}

\paragraph{The staircase.}
In the Poisson design at $M=10^{12}$, $\alpha=0.1$ and $\nu=0.6$, the least bias among three count-weight rules (\cref{app:staircase-check}) follows the three steps $0.3\alpha$, $0.1\alpha$ and $0$ of \cref{thm:staircase}, with transitions near $n=M^{1/2}$ and $n=M^{2/3}$ (\cref{fig:hero}(b), \cref{tab:staircase}).

\paragraph{Average-law response.}
Simulations with $M=2\cdot10^5$ and $\mu=0.5$ track the response formula \eqref{eq:response-main} for fixed weights and for histogram-dependent weights (\cref{tab:cell,tab:reduction}). Rules with the same balanced mean but different variances differ in bias as the response predicts.

\paragraph{Integer versus continuous compensation.}
Numerically optimizing the limiting response \eqref{eq:response-main} over two- and three-level profiles separates the two predictions in \cref{fig:frontier}. At $\mu=0.5$, $\nu=0.4$ and $\alpha=0.0125$, the computed objective is $\cellExamplePolygon$ times the integer prediction and $\cellExampleCS$ times its continuous relaxation (\cref{tab:polygon}); the limiting response has no sampling noise.

\paragraph{The private rule.}
On small instances, enumeration confirms the privacy level of the rule in \cref{thm:privacy}(b) and linear programs over all private generators confirm the mean-count cap \eqref{eq:dp-mean}. At $M=\privEgM$, $\beta_0=\privEgBias$ and $\varepsilon=\privEgEps$, sample size $\privEgCRule$ in units of $M/(\beta_0\varepsilon)$ suffices for the rule, against $\privEgCPublished$ for the best published guarantee (\cref{tab:privacy}).

\section{Related Work}
\label{sec:related}

\paragraph{Sampling and count-based estimation.}
Private sampling uses the same single-output TV objective under differential privacy \citep{raskhodnikova2021sampling,cheu2025multisampling,tasnim2025reveal}; \cref{thm:privacy} gives its leading constant in the central model as $\varepsilon\to0$, and exact global and local minimax optimality are known under local privacy \citep{park2024exactly,ghoukasian2025locally}. Sample amplification instead controls an enlarged sample's joint law \citep{axelrod2024statistical}. Natural estimators, like count-weight rules, assign equal probabilities to equally frequent symbols, but optimize competitive KL risk \citep{orlitsky2015competitive}. Our optimization instead imposes uniform novelty and an optional cap over sample-adaptive rules.

\paragraph{Memorization in generative models.}
An exact empirical score can reproduce training samples; explicit smoothing of that score can produce new ones \citep{scarvelis2025closedform}. Support conditions for reverse diffusion likewise characterize when memorization occurs \citep{pidstrigach2022manifolds}. Other diffusion analyses study smoothing and recombination \citep{biroli2024dynamical,kadkhodaie2024generalization,kamb2025analytic}. These results concern particular score-based dynamics or approximations. Our frontier concerns arbitrary generation kernels in a local statistical class under specified output constraints.

Near access-freeness limits how far an output law may depend on a protected training item \citep{vyas2023provable}, and accurate learners must retain training information \citep{feldman2025tradeoffs}. Synthetic-data release tests based on distances to the training set require at least the novelty of a fresh observation \citep{ganev2025inadequacy}. Classical tools and copying diagnostics are discussed in \cref{app:related-more}.

\section{Discussion}
\label{sec:discussion}

\paragraph{Limitations.}
The main theorems concern a single output in cell models with a known within-cell law; the matching rules can give no weight to cells seen once (\cref{app:worked}), which repeated sampling from one training set would expose. The cap of \cref{thm:price} is imposed as an output policy. The staircase is determined inside each window $M^{1-1/L}\ll n\ll M^{1-1/(L+1)}$ and not at the crossovers between windows. Matching bounds for smooth classes, where the response viewpoint of \cref{sec:sharpness} gives lower bounds (\cref{app:smooth}), the second-order price of privacy and the constant of \cref{thm:privacy}(b) at fixed $\varepsilon$ remain open.

\clearpage
\section*{Impact Statement}
This work determines statistical limits on novelty and on differentially private generation. Its privacy guarantee covers one record released per training set: releasing many records from the same data composes the guarantee, and the novelty of an output does not measure record-level privacy.

\section*{AI Disclosure Statement}
Generative AI tools were used to assist with this work: in developing and checking mathematical derivations and proofs, in writing and debugging simulation code, and in drafting and editing the manuscript. The authors verified all statements, proofs and numerical results and take full responsibility for the content.

\bibliography{refs}
\bibliographystyle{icml2026}

\newpage
\appendix
\onecolumn

\raggedbottom
\paragraph{Reading guide to the appendices.}
The four theorems of the main text can be checked from three appendices; the others contain supplementary results that these proofs do not use.

\emph{\Cref{cor:nocap,thm:price}, with \cref{lem:balance,prop:certificates,cor:duplication}: \cref{app:cell}.} Read in this order: the response of fixed weights (\cref{thm:multiplicity}); the explicit frontier and its finite-sample form (\cref{prop:finite}); the reduction to count weights and attainment (\cref{lem:reduction,lem:averaging,cor:closedall,lem:uniform}); the posterior certificates (\cref{lem:postrep,lem:localpost,lem:expansion,prop:bump}); then \cref{app:cell-proofs}, which ends with the removal of the cap.

\emph{\Cref{thm:staircase}, with \cref{prop:ledger,cor:birthday-cell,cor:threshold,cor:pairs}: \cref{app:staircase}.} The lower bounds combine the mean-count certificate (\cref{prop:meancount}) with the coincidence budget (\cref{lem:budget}); the upper bounds use rules on counts at most $L$ (\cref{prop:staircase-finite}(b), \cref{lem:uniform-var}); the second-order statement uses \cref{lem:second-uniform}.

\emph{\Cref{thm:privacy}: \cref{app:privacy}.} Part (a) combines \cref{lem:dp-mean} with \cref{prop:bump,lem:uniform} and the truncation step \eqref{eq:trunc}. Part (b) is self-contained: a lower bound at every sample size (\cref{prop:dp-lower}), the balancing rule (\cref{prop:dp-rule}) and the constant (\cref{lem:dp-constant}).

\begin{center}
\small
\begin{tabular}{@{}l p{0.385\textwidth} p{0.27\textwidth} p{0.2\textwidth}@{}}
\toprule
 & Contents & Role & Uses\\
\midrule
\ref{app:cell} & multiplicity law, finite-sample frontier, posterior certificates, attainment, removal of the cap & proves \cref{cor:nocap,thm:price} and \cref{cor:duplication,cor:zerocap} & --\\
\ref{app:staircase} & sparse samples: mean-count certificate, coincidence staircase, finite-sample form, numerical check & proves \cref{thm:staircase,prop:ledger} and \cref{cor:birthday-cell,cor:threshold,cor:pairs} & \cref{app:cell}\\
\ref{app:smooth} & lower bounds for smooth classes, including position-aware generators & extension & \cref{app:cell}\\
\ref{app:experiments} & protocols and complete tables for \cref{sec:experiments} & numerical support & --\\
\ref{app:privacy} & mean-count cap, lower bound at every sample size, balancing rule, numerical checks & proves \cref{thm:privacy} & \cref{app:cell} for part (a)\\
\ref{app:related-more} & further related work & supporting & --\\
\bottomrule
\end{tabular}
\end{center}

\paragraph{Notation.}
\begin{center}
\small
\begin{tabular}{@{}ll@{\qquad}ll@{}}
\toprule
Symbol & Meaning & Symbol & Meaning\\
\midrule
$n$, $S$ & sample size, training sample & $M$, $B_k$, $u_k$ & number of cells, cell $k$, the law $p_0(\cdot\mid B_k)$\\
$Q$, $q_S$, $\qbar_p$ & generator, its output law, the average output law & $\Pc_\alpha$, $\Pc_\infty$ & local class, all laws constant on cells\\
$\beta(Q;\Pc)$ & worst-case bias over the class $\Pc$ & $\lambda_k$, $F$ & density of cell $k$ relative to $p_0$, its profile\\
$\mu=n/M$ & observations per cell & $c_k$, $c(Y)$ & count of cell $k$, of the output cell\\
$\nu_p(Q)$, $\nu$ & novelty, required novelty & $\ell$, $\nu_\ell$ & multiplicity cap, mean-feasibility threshold\\
$w(c)$, $m$, $\pi_c(\mu)$ & count weights, reference law, Poisson mass & $\kappa^\star_\ell(\nu)$ & least variance mismatch\\
$\Psi_m$ & response of a reference law & $\delta$, $\Gamma$ & mean-count and second-moment mismatch\\
$\varepsilon$ & privacy level & $C_\star$, $d_\star$ & constant of \cref{thm:privacy}, its maximizer\\
$\bar c$ & count budget (\cref{prop:ledger}) & $L$, $\Lambda_L$ & fullest-cell count, its abundance (\cref{app:staircase})\\
\bottomrule
\end{tabular}
\end{center}
Without a subscript, $\varepsilon$ is the privacy level. Each appendix also uses local symbols; the most frequent are listed below, with the place where each is defined.

\begin{center}
\small
\begin{tabular}{@{}l p{0.30\textwidth} p{0.56\textwidth}@{}}
\toprule
 & Symbol & Meaning (where defined)\\
\midrule
\ref{app:cell} & $a$; $\operatorname{supp}F$, $f_\lambda$ & $1+\mu$; the levels of a profile and their cell fractions (\cref{app:cell-setting})\\
 & $\mathbf N=(N_j)$; $N$ & count histogram; total sample size in the Poisson design\\
 & $A_\ell$; $\mathcal E_\ell$ & eligible cells; the event that none is eligible\\
 & $\kappa$, $\tilde\kappa$; $\eta_2^\star$ & continuous relaxation and integer lower end of the variance gap; threshold of zero quadratic price (\cref{app:cell-quantitative})\\
 & $\bar W(j)$; $\Gamma_m$ & averaged weights (\cref{lem:averaging}); $\Var_m(c)-\mu+\delta+\delta^2$, the fixed-law version of $\Gamma$ (\cref{app:cell-expansion})\\
 & $\sigma$, $\Pi_2$, $\Pi_3$; $\psi_k$, $\bar\psi$ & signs and their priors; bumps and their mass (\cref{app:cell-posterior})\\
 & $W_k$, $V_k$, $j_k$; $\mathcal L_k$; $t_k$ & cell statistics; local likelihood; tilt\\
 & $\kappa_\psi$, $\tilde\kappa_\psi$, $K_\psi$ & smooth-bump versions of $\kappa$ and $\tilde\kappa$, and the lower constraint on $\Gamma$ (\cref{prop:bump})\\
 & $C_1$, $C_2$, $\omega$; $s_\ell$ & Lipschitz constants and multiplier of the combination; variance shortfall $\mu-(1+\mu)(\ell-1-\mu)$\\
 & remainders & $\varepsilon_M$ \eqref{eq:epsM}, $\zeta_M$ \eqref{eq:zetaM}, $\tau_M$ (\cref{prop:finite}), $E_1,E_2,E_1',\mathcal R,\epsilon_{\rm tail}$ \eqref{eq:bump-rem}, $e_\ell$ \eqref{eq:trunc}, $\epsilon_{\rm dup}$ (\cref{cor:duplication-finite}); step-size bound $\alpha_0(\mu,\ell)$ (\cref{prop:finite})\\
 & $\xi$ & padding mass of the matching rule\\
\ref{app:staircase} & $b_j$; $\Theta_L$, $d_L$; $\ell_M$; $\Xi_\ell$ & probability of count $j$ under $p_0$; deep-cell term and unmet count; $\lceil\log M\rceil$; mass in cells holding more than $\ell$\\
 & $\mathrm{lr}_j$, $r_m$; $\varrho$, $r_\alpha$; $\tilde\kappa_\mu$ & likelihood ratios and expected weight; remainders of \cref{lem:uniform-var}; $\tilde\kappa$ at small $\mu$ (\cref{lem:second-uniform})\\
\ref{app:smooth} & $R$; $\rho$, $d$; $\mathcal R_M$ & H\"older radius; cell side and dimension; remainder\\
\ref{app:privacy} & $\varepsilon_a$, $\ell_\varepsilon$; $\Delta_\varepsilon$ & exponent and truncation level of the rule for \cref{thm:privacy}(a); $1+\mu-\mu e^{\varepsilon}$\\
 & $\varepsilon'$; $w_d$, $\hat d(S)$, $s$ & parameter of the balancing rule (\cref{prop:dp-rule}); smoothed-copy weight, level, fraction of overweighted cells\\
 & $a$, $\tau$, $\Omega$, $p_A$; $K$; $\delta_{\rm DP}$ & size and mass of the hidden set, the factor in \eqref{eq:dp-lower}, the hidden-set laws; replaced observations; additive term of approximate privacy\\
\bottomrule
\end{tabular}
\end{center}

\begin{figure}[!htbp]
\centering
\includegraphics[width=\textwidth]{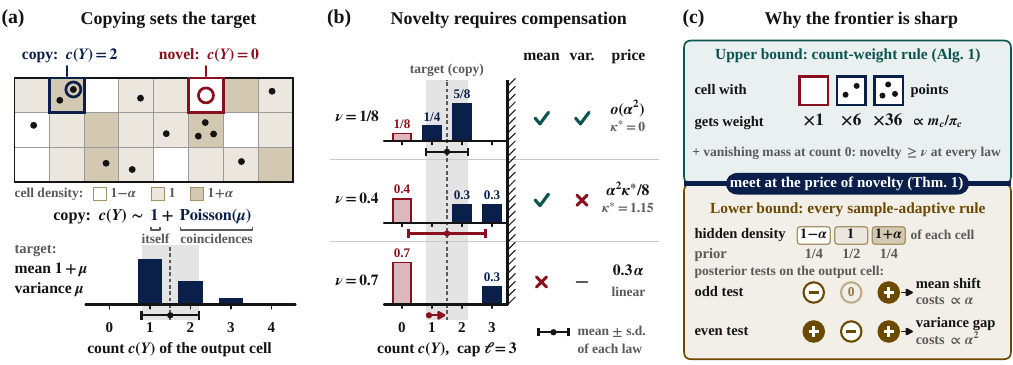}
\caption{Why novelty has a sharp price, at $\mu=0.5$ with cap $\ell=3$. (a)~An output $Y$ is scored by the training count $c(Y)$ of its cell; a copied observation sees itself plus coincident observations, which fixes the mean and variance that balance requires (\cref{lem:balance}). (b)~Optimal reference count laws as the required novelty $\nu$ grows: mass at count $0$ must be compensated by larger counts, until first the variance and then the mean can no longer balance (\cref{thm:price}). (c)~A count-weight rule attains the price (Algorithm~\ref{alg:matching}), and odd and even posterior tests exclude a smaller leading term for every sample-adaptive rule (\cref{sec:sharpness}).}
\label{fig:mechanism}
\end{figure}

\Cref{fig:mechanism} summarizes the second-order argument of \cref{sec:second,sec:sharpness}.

\clearpage

\raggedbottom
\section{Proofs for the Cell Model}
\label{app:cell}

\subsection{Full Multiplicity Law}
Write $(c)_j=c(c-1)\cdots(c-j+1)$ for the falling factorial. The reference law $m$ is defined in \cref{eq:reference}.

\begin{theorem}[Multiplicity law]
\label{thm:multiplicity}
Fix $\mu>0$ and nonzero weights $w$ supported on $\{0,\ldots,\ell\}$, with flat reference law $m$. For either sampling design, uniformly over profiles $F$ of $p\in\Pc_\alpha$,
\begin{equation}
  \label{eq:closedform}
  \TV(\qbar_p,p)=\tfrac12\E_{\lambda\sim F}\Big|\frac{\Psi_m(\lambda)}{\E_F\Psi_m}-\lambda\Big|+O(M^{-1/2}),
\end{equation}
where $\Psi_m(\lambda)=e^{-\mu(\lambda-1)}\sum_cm_c\lambda^c$. Write $\beta_\infty(m;\alpha)$ for the supremum of this limiting functional over mean-one profiles. The following concern the limiting reference $m$:
\begin{enumerate}
\item[(i)] Allowing any $m$ whose generating function is analytic near $1$, $\beta_\infty(m;\alpha)=0$ for some $\alpha>0$ if and only if $m=\law(1+\Poi(\mu))$, corresponding to the unbounded weights $w(c)=c$. Here $\alpha$ is chosen within the analytic neighborhood; no finitely supported $m$ has this property.
\item[(ii)] For each integer $r\ge1$, $\beta_\infty(m;\alpha)=o(\alpha^r)$ as $\alpha\to0$ if and only if $\E_m[(c)_j]=\mu^j+j\mu^{j-1}$ for $1\le j\le r$.
\item[(iii)] First-order balance requires $\E_mc=1+\mu$; second-order balance additionally requires $\Var_m(c)=\mu$. The full expansion is in \cref{app:cell-expansion}.
\end{enumerate}
\end{theorem}

\subsection{Setting and Exceptional Samples}
\label{app:cell-setting}

\paragraph{Setting.}
The cells $B_1,\dots,B_M$ partition $\X$ (in the discrete case $B_k=\{k\}$); $p_0(B_k)=1/M$, $u_k:=p_0(\cdot\mid B_k)$, and
$\Pc_\alpha$ consists of the laws $p=\sum_k(\lambda_k/M)\,u_k$ with $\lambda_k\in[1-\alpha,1+\alpha]$ and $M^{-1}\sum_k\lambda_k=1$.
With a $\Poi(n)$ sample the counts $c_k$ are independent $\Poi(\mu\lambda_k)$ and, given the counts, the positions of the
points are independent with laws $u_k$, whatever $p\in\Pc_\alpha$. At fixed $n$ the counts are multinomial and the conditional position laws are unchanged. The next averaged-weight bounds use Poisson sampling; \cref{lem:uniform} and the posterior method cover both designs. The \emph{count histogram} is
$\mathbf N=(N_j)_{j\ge0}$, $N_j:=\#\{k:c_k=j\}$. We use $\Phi_m(z):=\sum_cm_cz^c$. For a profile $F$ with levels $\lambda\in\operatorname{supp}F$ and cell fractions $f_\lambda$, write
$\bar\pi_j:=\E_F\pi_j(\mu\lambda)$ and
\begin{equation}
\label{eq:epsM}
\varepsilon_M:=\sum_{j\le\ell}\Big(2\sqrt{|\operatorname{supp}F|/(M\bar\pi_j)}+\sqrt{|\operatorname{supp}F|M\bar\pi_j}\,e^{-M\bar\pi_j/16}\Big).
\end{equation}
This is $O(M^{-1/2})$ for fixed $\mu,\ell,|\operatorname{supp}F|$, but its constant grows like $(\ell!/\mu^\ell)^{1/2}$. It requires many cells at every allowed multiplicity.

\paragraph{Exceptional samples.}
Let $A_\ell=\{k:c_k\le\ell\}$ and $\mathcal E_\ell=\{A_\ell=\varnothing\}$. A capped generator must select a cell in $A_\ell$ when $A_\ell$ is nonempty and uses $p_0$ otherwise. Fixed weights with zero denominator use uniform eligible-cell selection first. These rules define a probability kernel on every sample. In all bump families below, $p(B_k)\le3/M$ for $\alpha\le1/2$. Under Poisson sampling,
\[
\Prob(\mathcal E_\ell)\le\Prob(\min_kc_k>0)\le(1-e^{-3\mu})^M\le e^{-Me^{-3\mu}}.
\]
Writing $N$ for the total sample size, Cauchy--Schwarz and $\E(1+N)^4\le15(1+n)^4$ bound $\E[(1+N)^2;\mathcal E_\ell]$ by $4(1+n)^2e^{-Me^{-3\mu}/2}$. Conditioning the Poisson law on $N=n$ costs at most $3\sqrt{n+1}$, so for fixed or Poisson sample size the probability and the discarded first two count moments are bounded by a constant times
\begin{equation}
\label{eq:zetaM}
\zeta_M:=8(1+n)^3e^{-Me^{-3\mu}/2}.
\end{equation}
This is exponentially small for fixed $\mu$. At fixed $n\le\ell M$, cap failure is impossible; if $n<M$, an empty cell always exists. Novelty $1$ is infeasible in the finite Poisson model because all cells can be occupied.

\subsection{Explicit Cell Frontier and Finite-Sample Form}
\label{app:cell-quantitative}
Write $a:=1+\mu$. Novelty is multiplicity $0$, so $\E_mc\le\ell(1-m_0)$ and first-order balance requires $\nu\le\nu_\ell:=1-a/\ell$.
Given balance, non-novel outputs have mean count at least $a/(1-\nu)$. An integer variable $Z$ with mean $t$ has
$\Var Z\ge\{t\}(1-\{t\})$, whereas $c^2\le\ell c$ bounds the total variance above by $a(\ell-a)$.
In this feasible region, the smallest attainable $|\Var_m(c)-\mu|$ is
\[
\kappa^\star_\ell(\nu):=\max\{\tilde\kappa(\nu),\,\mu-a(\ell-a),\,0\}.
\]
Here $\kappa(\nu):=a^2\nu/(1-\nu)-\mu$, and $\tilde\kappa$ interpolates it linearly through the \emph{rungs}
$\nu_j:=1-a/j$, $j\ge1$. The feasible variance interval is $[\mu+\tilde\kappa(\nu),a(\ell-a)]$. Its extra lower-end cost comes from mixing adjacent integer counts.

The adjacent-count construction follows from a simple integer inequality. For every integer $c\ge1$ and integer $j\ge1$,
\[
 (c-j)(c-j-1)\ge0.
\]
At a balanced mean and empty mass at least $\nu$, it gives
\[
 \E_mc^2\ge(2j+1)(1+\mu)-j(j+1)(1-\nu).
\]
Take $j=\lfloor(1+\mu)/(1-\nu)\rfloor$. Equality is attained by putting the nonempty mass at $j$ and $j+1$, using only $j$ when the conditional mean is an integer. Since the total mean is fixed, minimizing this second moment minimizes variance. The inequality also shows why allowing extra empty mass cannot improve the minimum: it leaves fewer nonempty outputs to carry the same mean.

\begin{proposition}[Finite-sample frontier]
\label{prop:finite}
Fix $\mu>0$, a cap $\ell\in\{1,2,\ldots\}$, and $0\le\nu<1$. In either sampling design, let $Q$ obey the cap convention and have novelty at least $\nu$ under every $p\in\Pc_\alpha$. Write $\beta=\beta(Q;\Pc_\alpha)$. For $\alpha\le\alpha_0(\mu,\ell):=1/[4(\ell+4\mu+2)]$ and $M\ge16$,
\begin{align}
  \beta&\ge\tfrac{\alpha}{2}\big[1+\mu-\ell(1-\nu)\big]_+
       -C\big(\alpha^3+\alpha\tau_M+\zeta_M\big),\label{eq:first}\\
  \beta&\ge\tfrac{\alpha^2}{8}\kappa^\star_\ell(\nu)
       -C\big(\alpha^3+\alpha^2\tau_M+\zeta_M\big).\label{eq:second}
\end{align}
The second bound assumes $\nu\le\nu_\ell$. Here $\tau_M:=\sqrt{\log M/M}+1/(\alpha^2M)$, $\zeta_M$ is \eqref{eq:zetaM}, and $C=C(\mu,\ell)$ is polynomial (\cref{app:cell-proofs}). For fixed $\mu$, $\ell$ and $\nu<1$, count-weight rules with novelty $\ge\nu$ under every $p$ attain bias
$\frac{\alpha^2}8\kappa^\star_\ell(\nu)+O(\alpha^3)+O(M^{-1/2})$ when $\nu\le\nu_\ell$, including when the coefficient is zero.
For $\nu>\nu_\ell$, a rule using empty and $\ell$-point cells attains \eqref{eq:first} to first order.
\end{proposition}

For arbitrary $\mu$, put $b:=a^2+\mu$ and $j:=\lfloor b/a\rfloor$. A flat-reference law with $m_0\ge\nu$ matches both moments exactly when
$\ell\ge b/a$ and
\[
\nu\le\eta_2^\star:=1-\frac{(2j+1)a-b}{j(j+1)}.
\]
For $\mu<(\sqrt5-1)/2$ one has $b/a<2$, so $j=1$ and $\eta_2^\star=1-(3a-b)/2=\mu^2/2$; at $\mu=(\sqrt5-1)/2$ the choice $j=2$ gives the same value.
The first-order certificate also controls nonempty multiplicity.

\begin{corollary}[Finite-sample duplication law]
\label{cor:duplication-finite}
For the capped, uniformly novel generators of \cref{thm:price}, with $\alpha\le\alpha_0(\mu,\ell)$ and $M\ge16$, some $p\in\Pc_\alpha$ has $\E_pc(Y)\ge A_\beta$, where
$A_\beta:=1+\mu-2\beta/\alpha-\epsilon_{\rm dup}$ and $\epsilon_{\rm dup}:=C(\alpha^2+\sqrt{\log M/M}+1/(\alpha M)+\zeta_M/\alpha)$.
If $A_\beta>0$, this $p$ also satisfies $\E_p[c(Y)\mid c(Y)\ge1]\ge A_\beta/(1-\nu)$.
\end{corollary}

\subsection{Count-Weight Rules: Reduction and Uniformity}
\label{app:cell-reduction}

\begin{lemma}[Reduction to count-histogram rules]
\label{lem:reduction}
For every generator $Q$ there is a generator $\bar Q$ with $\beta(\bar Q;\Pc_\alpha)\le\beta(Q;\Pc_\alpha)$,
$\nu_p(\bar Q)\ge\inf_{p'\in\Pc_\alpha}\nu_{p'}(Q)$ for every $p\in\Pc_\alpha$, outputs only at multiplicities at which $Q$
outputs, and the following form: $\bar Q$ picks cell $B_k$ with probability $h_{\mathbf N}(c_k)$ and then a point from $u_k$, where
$h_{\mathbf N}:\mathbb N\to[0,1]$ depends on the sample only through $\mathbf N$, $\sum_jN_jh_{\mathbf N}(j)=1$, and $h_{\mathbf N}(j):=0$ when $N_j=0$. Such a $\bar Q$ is the count-weight
generator with weights $w=h_{\mathbf N}$.
\end{lemma}

\begin{proof}
\emph{Positions.} Replace $q_S(B_k)$ by its conditional expectation given counts, then sample $u_k$. The conditional law is parameter-independent; cell marginals, novelty and multiplicities are preserved, while TV contracts under this common within-cell kernel. \emph{Relabeling.} Average the resulting generator over cell permutations, undoing each permutation on output. Convexity of TV and permutation invariance of $\Pc_\alpha$ give bias at most $\beta(Q;\Pc_\alpha)$; the new novelty is the permutation average of the old novelty, hence at least its infimum. \emph{Form.} Two pairs consisting of a count vector and a distinguished cell belong to the same permutation orbit exactly when they have the same histogram and the distinguished counts agree. Equivariance therefore makes the distinguished cell's output probability a function of $(c_k,\mathbf N)$ alone. In particular, equal-count cells have equal probabilities, giving $h_{\mathbf N}$ and its normalization.
\end{proof}

\begin{lemma}[Averaged weights]
\label{lem:averaging}
Let $\bar Q$ have the form of \cref{lem:reduction} obeying cap $\ell$, set $h_{\mathbf N}^*(j):=h_{\mathbf N}(j)\ind_{\mathcal E_\ell^c}$, let $p\in\Pc_\alpha$ have profile $F$, and
put $\bar W(j):=M\,\E_p[h_{\mathbf N}^*(j)]$ and $Q_\lambda:=\qbar_p(\bigcup_{k:\lambda_k=\lambda}B_k)$. Then
\[
\sum_{\lambda\in\operatorname{supp}F}\Big|Q_\lambda-f_\lambda\sum_{j\le\ell}\pi_j(\mu\lambda)\,\bar W(j)\Big|\le\varepsilon_M+\Prob(\mathcal E_\ell),\qquad
\Big|\nu_p(\bar Q)-\sum_{\lambda\in\operatorname{supp}F}f_\lambda\,\pi_0(\mu\lambda)\,\bar W(0)\Big|\le\varepsilon_M .
\]
\end{lemma}

\begin{proof}
On $\mathcal E_\ell^c$ use $h_{\mathbf N}^*$ below; the omitted output mass is at most $\Prob(\mathcal E_\ell)$ and has no empty-cell output. Let $N^\lambda_j:=\#\{k:\lambda_k=\lambda,\,c_k=j\}$, so $\E N^\lambda_j=Mf_\lambda\pi_j(\mu\lambda)$, $\Var N^\lambda_j\le Mf_\lambda\pi_j(\mu\lambda)$, and
$Q_\lambda=\E\sum_jN^\lambda_jh_{\mathbf N}^*(j)+b_\lambda$, $\sum_\lambda b_\lambda=\Prob(\mathcal E_\ell)$, whence $Q_\lambda-f_\lambda\sum_j\pi_j(\mu\lambda)\bar W(j)=b_\lambda+\sum_{j\le\ell}\Cov(N^\lambda_j,h_{\mathbf N}^*(j))$; likewise
$\nu_p=\E[N_0h_{\mathbf N}^*(0)]=\sum_\lambda\E[N^\lambda_0h_{\mathbf N}^*(0)]$. Fix $j$ and let $\bar N_j:=\E N_j=M\bar\pi_j$ and $E_j:=\{N_j\ge\bar N_j/2\}$.
On $E_j$, $h_{\mathbf N}^*(j)\le1/N_j\le2/\bar N_j$; always $h_{\mathbf N}^*(j)\le1$; and $\Prob(E_j^c)\le e^{-\bar N_j/8}$ by Chernoff's bound for
the sum of independent indicators $N_j$. Hence
$|\Cov(N^\lambda_j,h_{\mathbf N}^*(j))|\le\E|N^\lambda_j-\E N^\lambda_j|\,(2/\bar N_j)+\E[|N^\lambda_j-\E N^\lambda_j|;E_j^c]
\le\sqrt{Mf_\lambda\pi_j(\mu\lambda)}\,(2/\bar N_j+e^{-\bar N_j/16})$, and summing over $\lambda$ with
$\sum_\lambda\sqrt{Mf_\lambda\pi_j(\mu\lambda)}\le\sqrt{|\operatorname{supp}F|\bar N_j}$ gives the $j$-th term of \eqref{eq:epsM}.
\end{proof}

\begin{corollary}[Closed form for symmetrized rules]
\label{cor:closedall}
In the setting of \cref{lem:averaging}, let $m$ be the multiplicity law of the averaged weights $\bar W$,
$m_j\propto\pi_j(\mu)\bar W(j)$, which can depend on $p$. Then
$\big|\TV(\qbar^{\bar Q}_p,p)-\tfrac12\E_F|\Psi_m(\lambda)/\E_F\Psi_m-\lambda|\big|\le\varepsilon_M+\Prob(\mathcal E_\ell)$ and
$\big|\nu_p(\bar Q)-m_0\,\E_F[e^{-\mu(\lambda-1)}]/\E_F\Psi_m\big|\le2\varepsilon_M+2\Prob(\mathcal E_\ell)$.
\end{corollary}

\begin{proof}
With $G(\lambda):=\sum_j\pi_j(\lambda)\bar W(j)$, the identity $\pi_j(\mu\lambda)=\pi_j(\mu)e^{-\mu(\lambda-1)}\lambda^j$ gives
$G(\mu\lambda)=G(\mu)\Psi_m(\lambda)$, so \cref{lem:averaging} reads $Q_\lambda=f_\lambda G(\mu)\Psi_m(\lambda)+e_\lambda$ with $\sum_\lambda|e_\lambda|\le\varepsilon_M+\Prob(\mathcal E_\ell)$.
Summing over $\lambda$, $G(\mu)\E_F\Psi_m=1-\sum_\lambda e_\lambda$, hence $\sum_\lambda|Q_\lambda-f_\lambda\Psi_m(\lambda)/\E_F\Psi_m|\le2\varepsilon_M+2\Prob(\mathcal E_\ell)$. As $\bar Q$ is
equivariant, $\qbar^{\bar Q}_p(B_k)$ is the same for all cells of a level, and the conditional laws of $\qbar^{\bar Q}_p$ and $p$ within each cell coincide, so
$\TV(\qbar^{\bar Q}_p,p)=\frac12\sum_\lambda|Q_\lambda-f_\lambda\lambda|$, which gives the first claim. For the second,
$\sum_\lambda f_\lambda\pi_0(\mu\lambda)\bar W(0)=G(\mu)m_0\E_Fe^{-\mu(\lambda-1)}$ and $m_0\E_Fe^{-\mu(\lambda-1)}\le\E_F\Psi_m$.
\end{proof}

\begin{lemma}[Uniformity for fixed weights]
\label{lem:uniform}
Let $0\le w\le\bar w$ be fixed, nonzero weights, let $G(\lambda)=\sum_cw(c)\pi_c(\lambda)$ and $g_0:=\inf_{\lambda\in[1-\alpha,1+\alpha]}G(\mu\lambda)>0$. With any cell-probability fallback followed by $u_k$ when $D:=\sum_kw(c_k)=0$,
\[
\Big|\TV(\qbar_p,p)-\tfrac12\E_F\big|\Psi_m(\lambda)/\E_F\Psi_m-\lambda\big|\Big|\le\frac{\bar w}{2g_0\sqrt M}.
\]
The novelty differs from $m_0\E_Fe^{-\mu(\lambda-1)}/\E_F\Psi_m$ by at most $\bar w/(g_0\sqrt M)$. At fixed $n\ge1$, $M\ge2$, replace the flat reference by $m_c\propto w(c)\Prob(\mathrm{Bin}(n,1/M)=c)$ and put
\begin{equation}
\label{eq:Psi-nM}
\Psi^{n,M}_m(\lambda):=\left(\frac{M-\lambda}{M-1}\right)^n
 \Phi_m\!\left(\frac{\lambda(M-1)}{M-\lambda}\right).
\end{equation}
With $g_0:=\inf_{\lambda\in[1-\alpha,1+\alpha]}\E_{\mathrm{Bin}(n,\lambda/M)}w>0$, the TV error is at most $\bar w\sqrt{2n}/(2Mg_0)$; the novelty numerator is $m_0\E_F[(M-\lambda)/(M-1)]^n$, with twice this error. Constants depend on the weights.
\end{lemma}

\begin{proof}
Write $v_k=w(c_k)$ and let $q_k$ be the conditional output cell probabilities, including the fallback. When $D>0$, $\sum_k|q_k-v_k/\E D|=|1-D/\E D|$; when $D=0$ both sides equal $1$. Thus
\[
\sum_k|\E q_k-\E v_k/\E D|\le\frac{\E|D-\E D|}{\E D}\le\frac{\bar w}{g_0\sqrt M},
\]
since $\E D\ge Mg_0$ and $\Var D\le M\bar w^2$. Also $\E v_k=G(\mu\lambda_k)$ and $G(\mu\lambda)=G(\mu)\Psi_m(\lambda)$. The same samplewise bound applies after restricting the sum to empty cells, proving the novelty bound.
For fixed $n$, replacing one observation changes at most two weights, so Efron--Stein gives $\Var D\le2n\bar w^2$ \citep{efron1981}. The exact binomial likelihood ratio is
$\Prob_{\lambda/M}(c)/\Prob_{1/M}(c)=[(M-\lambda)/(M-1)]^n[\lambda(M-1)/(M-\lambda)]^c$, giving the stated functional. For fixed $\mu=n/M$ and finite support, its Poisson counterpart differs by $O(M^{-1})$ uniformly on $[1-\alpha,1+\alpha]$; the flat reference laws also differ by $O(M^{-1})$.
\end{proof}

\begin{lemma}[Novelty certificate for Poisson counts]
\label{lem:cert}
Let the counts be independent with $c_k\sim\mathrm{Poisson}(\mu\lambda_k)$, let $w(c)=m_c/\pi_c(\mu)$ with $m_0>0$, and put $w_0:=w(0)$,
$P(\lambda):=\sum_cm_c\lambda^c$ and $h(\lambda):=e^{-\mu(\lambda-1)}\{m_0-\nu P(\lambda)\}$. If $\E_Fh\ge\nu w_0/M$, the count-weight rule has
novelty at least $\nu$ at $p$.
\end{lemma}

\begin{proof}
Let $D:=\sum_kw(c_k)$. An empty cell $k$ is selected with probability $w_0/D$, so the novelty is at least
$\sum_kw_0\Prob(c_k=0)\,\E[D^{-1}\mid c_k=0]$. Given $c_k=0$ the other counts keep their laws, so
$\E[D\mid c_k=0]=w_0+\E D-\E w(c_k)\le w_0+\E D$, and Jensen's inequality gives $\E[D^{-1}\mid c_k=0]\ge(w_0+\E D)^{-1}$.
The novelty is therefore at least $U/(w_0+\E D)$ with $U:=w_0\sum_k\Prob(c_k=0)$. The identity
$\pi_c(\mu\lambda)=\pi_c(\mu)e^{-\mu(\lambda-1)}\lambda^c$ gives $\E w(c_k)=e^{-\mu(\lambda_k-1)}P(\lambda_k)$ and
$w_0\Prob(c_k=0)=m_0e^{-\mu(\lambda_k-1)}$, so $U-\nu\E D=M\E_Fh\ge\nu w_0$, which is the claim.
\end{proof}

The condition is linear in $F$, so its least value over mean-one profiles on $[1-\alpha,1+\alpha]$ is attained by profiles with at
most two support points. Rounding each support point to its neighbors on a grid of spacing $\Delta$, with the mean kept, changes
$\E_Fh$ by at most $K\Delta^2/8$ for any $K\ge\sup|h''|$, so the condition is checked on a finite grid.

\subsection{The Second-Order Expansion}
\label{app:cell-expansion}
With $x=\lambda-1$, $\delta=\E_mc-1-\mu$ and $\Gamma_m=\Var_m(c)-\mu+\delta+\delta^2$, the limiting functional equals
\begin{equation}
  \label{eq:expansion}
  \tfrac12\E_F\big|\delta x+\tfrac{\Gamma_m}{2}(x^2-\E_Fx^2)\big|+O(\alpha^3).
\end{equation}
Under first-order balance, the three-level example reaches the uniform upper bound. Since $0\le x^2\le\alpha^2$, a variable in this interval has mean absolute deviation at most $\alpha^2/2$. For a fixed mean, convexity of absolute distance moves its mass to the two endpoints without decreasing that deviation; the endpoint expression is largest when the two probabilities are equal. The symmetric outer levels ensure $\E_Fx=0$ as well. Thus the example satisfies the profile constraint while attaining the largest curvature contribution. Finite cell proportions can approximate these fractions as $M$ grows.

\paragraph{Proof of \cref{thm:multiplicity}.}
\Cref{lem:uniform} proves the common limiting functional in both designs, including zero-denominator samples. Parts (i)--(iii) concern this Poisson-limit reference. For the unbounded copying weights the marginals are exact: copying at fixed $n\ge1$ is exactly unbiased, with flat reference $1+\mathrm{Bin}(n-1,1/M)$, and Poisson copying has marginal $(1-e^{-n})p+e^{-n}p_0$.

\emph{(i)} If the supremum vanishes, then $\Psi_m(\lambda)/\E_F\Psi_m=\lambda$ for every admissible profile. For
$1-\alpha\le\lambda_1<1<\lambda_2\le1+\alpha$, the two-point profile with masses $\frac{\lambda_2-1}{\lambda_2-\lambda_1}$ and
$\frac{1-\lambda_1}{\lambda_2-\lambda_1}$ has mean $1$, so $\Psi_m(\lambda_1)/\lambda_1=\Psi_m(\lambda_2)/\lambda_2$. Hence $\Psi_m(\lambda)=C\lambda$ on
$[1-\alpha,1+\alpha]$, that is $\Phi_m(z)=Cz\,e^{\mu(z-1)}$ on an interval. Restricting to a smaller positive amplitude if needed, both sides are analytic on a disc of radius greater than $1$ and agree on an interval, hence on that disc; evaluating at $z=1$ gives $C=1$, and comparing coefficients gives $m_0=0$ and
$m_c=e^{-\mu}\mu^{c-1}/(c-1)!$ for $c\ge1$, the law of $1+\Poi(\mu)$. Then $w(c)\propto m_c/\pi_c(\mu)=c/\mu$. Conversely $\Psi_m(z)=z$ makes the limiting functional zero.

\emph{(iii)} Write $x=\lambda-1$, so $\E_Fx=0$ and $v:=\Var_F\lambda=\E_Fx^2\le\alpha^2$. Taylor expansion at $\lambda=1$ gives
$\Psi_m(1+x)=1+\Psi_m'(1)x+\frac12\Psi_m''(1)x^2+O(\alpha^3)$, with $\Psi_m'(1)=\Phi_m'(1)-\mu=\E_mc-\mu=1+\delta$ and
\[
\Psi_m''(1)=\Phi_m''(1)-2\mu\Phi_m'(1)+\mu^2=\E_m[c(c-1)]-2\mu\E_mc+\mu^2=\Var_m(c)-\mu+\delta+\delta^2=\Gamma_m .
\]
Hence $\E_F\Psi_m=1+\frac12\Gamma_mv+O(\alpha^3)$ and
$\Psi_m(1+x)/\E_F\Psi_m-(1+x)=\delta x+\frac{\Gamma_m}2(x^2-v)+O(\alpha^3)$, which is \eqref{eq:expansion}. The
constant in $O(\alpha^3)$ is controlled by $\sup_{|x|\le\alpha}|\Psi_m'''(1+x)|$.

\emph{(ii)} $\Psi_m(\lambda)/\E_F\Psi_m-\lambda=O(\alpha^{r+1})$ for every profile if and only if $\Psi_m(z)-z=O((z-1)^{r+1})$,
that is, $\Phi_m^{(j)}(1)=\frac{d^j}{dz^j}[z\,e^{\mu(z-1)}]_{z=1}$ for $j\le r$, which is the stated equality of factorial
moments ($\E[(1+N)_j]=\mu^j+j\mu^{j-1}$ for $N\sim\Poi(\mu)$). If the first mismatch occurs at order $j\le r$, a two-level
profile (odd $j$) or a symmetric three-level profile (even $j$) makes $\E_F|x^j-\E_Fx^j|\asymp\alpha^j$, so the bias is of
exact order $\alpha^j$. \qed

\subsection{The Posterior Method}
\label{app:cell-posterior}
The lower bounds of \cref{thm:price,cor:duplication}, and of \cref{thm:holder} in \cref{app:smooth}, follow from one argument that
applies to every generator directly, without the reduction of \cref{lem:reduction}, with polynomial constants in $\mu,\ell$ plus the explicit cap-exception term. Let $B_1,\dots,B_M$ partition $\X$ with $p_0(B_k)=1/M$, and let $\psi_k:\X\to[0,1]$
vanish outside $B_k$ with $\int\psi_k\,dp_0=\bar\psi/M$ for a common $\bar\psi\in(0,1]$. For $\sigma\in\{-1,0,1\}^M$ with
$S_\sigma:=\sum_k\sigma_k$ let
\begin{equation}
\label{eq:bumpfamily}
p_\sigma:=Z_\sigma^{-1}\Big(1+\alpha\sum_k\sigma_k\psi_k\Big)p_0,\qquad Z_\sigma:=1+\alpha\bar\psi S_\sigma/M .
\end{equation}
The cell model has $\psi_k=\ind_{B_k}$, $\bar\psi=1$; \cref{thm:holder} uses smooth bumps. The sample size is $N=n$ or $N\sim\Poi(n)$, independent of $\sigma$, and conditional on $N$ the observations are i.i.d.\ $p_\sigma$; $\mu:=n/M$, $\hat\mu:=N/M$. For a cell $B_k$ let
$j_k$ be its number of points, $W_k:=\sum_{X_i\in B_k}\psi_k(X_i)$ and $V_k:=\sum_{X_i\in B_k}\psi_k(X_i)^2$, so
$V_k\le W_k\le j_k$, with equalities in the cell model. The signs are i.i.d.\ with law $\Pi_3:=(\frac14,\frac12,\frac14)$ on
$(-1,0,1)$, or $\Pi_2:=(\frac12,0,\frac12)$. Below, $\E$ is over the joint law of $(\sigma,X,Y)$ with $Y\sim q_X$, $k(Y)$ is
the cell of $Y$, and $\E_{\rm out}f:=\E f_{k(Y)}$ for cell statistics $f_k$; for a function $g$ of $X$ alone,
$\E_{\rm out}g=\E g$, because the output probabilities of the cells sum to one. The local likelihood below always uses the actual, untruncated cell statistics.

\begin{lemma}[Posterior representation]
\label{lem:postrep}
For every generator, every $\mathsf t:\{-1,0,1\}\to[-1,1]$ and every set $\mathcal G$ of sign vectors,
\[
\beta_{\mathcal G}:=\sup_{\sigma\in\mathcal G}\TV(\qbar_{p_\sigma},p_\sigma)\ \ge\ \tfrac12\big|\E_{\rm out}h^{\mathsf t}-T_{\mathsf t}\big|-\Prob(\sigma\notin\mathcal G),
\]
where $h^{\mathsf t}_k:=\E[\mathsf t(\sigma_k)\mid X]$ is the posterior expectation and $T_{\mathsf t}:=\E\sum_k\mathsf t(\sigma_k)\,p_\sigma(B_k)$.
\end{lemma}

\begin{proof}
Let $\Phi_\sigma:=\sum_k\mathsf t(\sigma_k)(\qbar_{p_\sigma}(B_k)-p_\sigma(B_k))$. Testing with $\mathsf t(\sigma_{k(\cdot)})$ gives
$2\TV(\qbar_{p_\sigma},p_\sigma)\ge|\Phi_\sigma|$, and $|\Phi_\sigma|\le2$, so $\beta_{\mathcal G}\ge\frac12\E[|\Phi_\sigma|;\sigma\in\mathcal G]
\ge\frac12|\E\Phi_\sigma|-\Prob(\sigma\notin\mathcal G)$. Since $Y$ depends on $\sigma$ only through $X$,
$\E\sum_k\mathsf t(\sigma_k)\qbar_{p_\sigma}(B_k)=\E\sum_kq_X(B_k)\,\E[\mathsf t(\sigma_k)\mid X]=\E_{\rm out}h^{\mathsf t}$.
\end{proof}

\begin{lemma}[Local posterior]
\label{lem:localpost}
Given $X$ and $\sigma_{-k}$, $\Prob(\sigma_k=s\mid\sigma_{-k},X)\propto\Pi(s)\,\mathcal L_k(s)\,(1+sb_k)^{-N}$, where
$\mathcal L_k(s):=\prod_{X_i\in B_k}(1+s\alpha\psi_k(X_i))$, $b_k:=\alpha\bar\psi/(M+\alpha\bar\psi S_{-k})$ and
$S_{-k}:=\sum_{l\ne k}\sigma_l$.
\end{lemma}

\begin{proof}
Under either design the likelihood is proportional to $Z_\sigma^{-N}\prod_l\mathcal L_l(\sigma_l)$, because
$\psi_l$ vanishes outside $B_l$, and $Z_\sigma=(1+\alpha\bar\psi S_{-k}/M)(1+\sigma_kb_k)$.
\end{proof}

A sign is thus updated by the points of its own cell and by a global tilt $(1+sb_k)^{-N}\approx e^{-s\alpha t_k}$ with
$t_k:=Nb_k/\alpha=\hat\mu\bar\psi/(1+\alpha\bar\psi S_{-k}/M)$: a cell holding less $\psi$-weight than the $\approx\mu\bar\psi$
expected of it is evidence for a negative sign.

\begin{lemma}[Expansion]
\label{lem:expansion}
Fix $k$, let $j:=j_k$, $t:=t_k$, and let $\alpha(j+t)\le\frac14$. Under $\Pi_3$, $\E[2\sigma_k^2-1\mid\sigma_{-k},X]$ and
$\E[\sigma_k\mid\sigma_{-k},X]$ differ from $\frac{\alpha^2}4[(W_k-t)^2-V_k]$ and from $\frac\alpha2(W_k-t)$ by at most
$8\alpha^3(j+t)^3+Nb_k^2$. Under $\Pi_2$, $\E[\sigma_k\mid\sigma_{-k},X]$ differs from $\alpha(W_k-t)$ by at most
$32\alpha^3(j+t)^3+Nb_k^2$.
\end{lemma}

\begin{proof}
Put $\mathsf r_\pm:=\mathcal L_k(\pm1)e^{\mp\alpha t}$. With $(1\pm b_k)^{-N}$ replaced by $e^{\mp Nb_k}$, \cref{lem:localpost}
turns the three conditional expectations into $\varphi:=\frac{\mathsf r_++\mathsf r_--2}{\mathsf r_++\mathsf r_-+2}$,
$\chi:=\frac{\mathsf r_+-\mathsf r_-}{\mathsf r_++\mathsf r_-+2}$ and $\eta:=\frac{\mathsf r_+-\mathsf r_-}{\mathsf r_++\mathsf r_-}$. The replacement
multiplies $\mathsf r_\pm$ by factors in $[1,e^{Nb_k^2}]$, as $0\le x-\log(1+x)\le x^2$ for $|x|\le\frac12$; since
$\mathsf r_+|\partial_{\mathsf r_+}f|+\mathsf r_-|\partial_{\mathsf r_-}f|\le1$ for $f\in\{\varphi,\chi,\eta\}$, it moves each of them by at most
$Nb_k^2$. Now let the amplitude be a complex number $z$, with the points and $t$ fixed. For $|z|\le r:=1/(2(j+t))$,
$|\mathsf r_\pm-1|\le e^{|z|(j+t)}-1<0.65$, so $\varphi,\chi,\eta$ are analytic there with $|\varphi|,|\chi|<\frac12$ and
$|\eta|<2$. The map $z\mapsto-z$ exchanges $\mathsf r_+$ and $\mathsf r_-$, so $\varphi$ is even and $\chi,\eta$ are odd, and from
$\mathcal L_k(\pm1)=1\pm zW_k+\frac{z^2}2(W_k^2-V_k)+O(z^3)$ one gets $\mathsf r_++\mathsf r_-=2+z^2[(W_k-t)^2-V_k]+O(z^4)$ and
$\mathsf r_+-\mathsf r_-=2z(W_k-t)+O(z^3)$: the Taylor polynomials of order two are the stated approximations. By Cauchy's
estimate the remainder of a function bounded by $B$ on $|z|=r$ is at most $B(|z|/r)^3/(1-|z|/r)\le16B|z|^3(j+t)^3$ for
$|z|\le r/2$.
\end{proof}

\begin{proposition}[Bump families]
\label{prop:bump}
Let the generator obey cap $\ell$, let the output's cell be empty with probability at least
$\nu$ under the joint law, and let $\alpha\le\alpha_0(\mu,\ell)$ of \cref{prop:finite} and $M\ge16$. Define $W_k^*:=W_k\ind_{\mathcal E_\ell^c}$, $V_k^*:=V_k\ind_{\mathcal E_\ell^c}$, $\delta:=\E_{\rm out}W^*-\bar\psi(1+\mu)$ and $\Gamma:=\E_{\rm out}[(W^*-\mu\bar\psi)^2-V^*]$. The likelihood retains the actual statistics. Under $\Pi_3$,
\begin{equation}
\label{eq:bumpbounds}
\beta_{\mathcal G}\ \ge\ \tfrac\alpha4\,|\delta|-E_1-\Prob(\mathcal G^c),\qquad
\beta_{\mathcal G}\ \ge\ \tfrac{\alpha^2}8\,|\Gamma|-E_2-\Prob(\mathcal G^c),
\end{equation}
and under $\Pi_2$, $\beta_{\mathcal G}\ge\frac\alpha2|\delta|-E_1'-\Prob(\mathcal G^c)$, with the remainders $E_1,E_2,E_1'$ of \eqref{eq:bump-rem}.
Moreover $\delta\le\ell(1-\nu)-\bar\psi(1+\mu)$, and $\Gamma\ge K_\psi(\nu,\delta)$, where, with $\{x\}$ the fractional part
and $g(x):=x^2+\{x\}(1-\{x\})-(2\mu\bar\psi+1)x+\mu^2\bar\psi^2$,
\begin{equation}
\label{eq:Kpsi}
K_\psi(\nu,\delta):=\nu\,g(0)+(1-\nu)\,g\Big(\frac{\bar\psi(1+\mu)+\delta}{1-\nu}\Big).
\end{equation}
\end{proposition}

The remainders in \cref{prop:bump} are
\begin{equation}
\label{eq:bump-rem}
E_1:=\frac{\alpha^2\mu}{\sqrt M}+\frac\alpha{2M}+\frac{\mathcal R}2,\quad
E_2:=\frac{\alpha^2(\ell+\mu)(\sqrt\mu+4\alpha\mu)}{4\sqrt M}+\frac{\alpha^2(\mu^2+2\mu+2)}{4M}+\frac{\mathcal R}2,\quad
E_1':=\frac{2\alpha^2\mu}{\sqrt M}+\frac\alpha{2M}+\frac{\mathcal R'}2,
\end{equation}
where $\mathcal R:=8\alpha^3(\ell+4\mu+2)^3+4(2\mu+1)\alpha^2/M+\epsilon_{\rm tail}+16\zeta_M$, $\mathcal R'$ is $\mathcal R$ with $32$ in place of $8$, and
$\epsilon_{\rm tail}:=2(3+\ell+2\mu)^2e^{-\gamma_\mu M/2}$ with $\gamma_\mu:=(2\mu+1)\log\frac{2\mu+1}\mu-\mu-1\ge1.25$, so that
$\epsilon_{\rm tail}\le1.2(3+\ell+2\mu)^2/M$. At fixed $n$, take $\epsilon_{\rm tail}=0$.

\begin{proof}
For this proof write $W,V,j$ for $W^*,V^*,j\ind_{\mathcal E_\ell^c}$; $t$ and all likelihoods retain their original definitions. \emph{Remainders.} On $\mathcal E_\ell$, discarding the posterior term costs at most $\Prob(\mathcal E_\ell)$ and the corresponding surrogate terms are bounded by a constant times $(1+N)^2$; the estimate above bounds their contribution by $16\zeta_M$. On $\mathcal E_\ell^c$ and $E:=\{\hat\mu\le2\mu+1\}$, every cell has $t_k\le2\hat\mu\bar\psi\le2(2\mu+1)$ (as
$\alpha\bar\psi|S_{-k}|/M\le\frac12$) and $Nb_k^2\le4\hat\mu\alpha^2/M$, and the output's cell has $j\le\ell$, so
\cref{lem:expansion} applies to it with $j+t\le\ell+4\mu+2$. Off $E$ the conditional expectations are at most $1$ and their
approximations at most $(1+\ell+2\hat\mu)^2$ in absolute value; $\Prob(E^c)\le e^{-\gamma_\mu M}$ by Chernoff's bound for
$\Poi(\mu M)$, and $\E(1+\ell+2\hat\mu)^4\le(3+\ell+2\mu)^4$, so by Cauchy--Schwarz these cells contribute at most
$\epsilon_{\rm tail}$. As $q_X(B_k)$ is a function of $X$, the tower property gives, under $\Pi_3$,
\[
\E_{\rm out}h^{2\sigma^2-1}=\tfrac{\alpha^2}4\E_{\rm out}[(W-t)^2-V]+r_2,\qquad
\E_{\rm out}h^{\sigma}=\tfrac\alpha2\E_{\rm out}[W-t]+r_1,\qquad|r_1|,|r_2|\le\mathcal R,
\]
and $\E_{\rm out}h^\sigma=\alpha\E_{\rm out}[W-t]+r_1'$ with $|r_1'|\le\mathcal R'$ under $\Pi_2$.

\emph{Tilt.} $t_k-\mu\bar\psi=(\hat\mu-\mu)\bar\psi+\hat\mu\bar\psi\theta_k$ with $|\theta_k|\le2\alpha(|S_\sigma|+1)/M$. Here
$\E_{\rm out}(\hat\mu-\mu)=0$, $\E|\hat\mu-\mu|\le\sqrt{\mu/M}$, and, $N$ being independent of $\sigma$,
$\E_{\rm out}|\hat\mu\theta|\le2\alpha\mu(\E|S_\sigma|+1)/M\le4\alpha\mu/\sqrt M$.
Also $\E_{\rm out}(t-\mu\bar\psi)^2\le2\mu/M+32\alpha^2(\mu^2+\mu/M)/M\le2\mu(\mu+2)/M$:
use $\E(|S_\sigma|+1)^2\le4M$, independence of $N$ and $\sigma$, and $\alpha\le1/4$.

\emph{Targets.} With $Q_\sigma:=\sum_k\sigma_k^2$ and $\tilde\alpha:=\alpha\bar\psi$, $\sum_k\sigma_kp_\sigma(B_k)=(S_\sigma+\tilde\alpha Q_\sigma)/(M+\tilde\alpha S_\sigma)$
and $\sum_k(2\sigma_k^2-1)p_\sigma(B_k)=(2Q_\sigma-M+\tilde\alpha S_\sigma)/(M+\tilde\alpha S_\sigma)$. Conditionally on $Q_\sigma$, $S_\sigma$ is symmetric with
$\E[S_\sigma^2\mid Q_\sigma]=Q_\sigma$, so expanding $1/(M+\tilde\alpha S_\sigma)=(M-\tilde\alpha S_\sigma)/(M^2-\tilde\alpha^2S_\sigma^2)$ gives
$|T_\sigma-\frac{\tilde\alpha}2|\le\frac{\tilde\alpha}M$ and $|T_{2\sigma^2-1}|\le\frac{\tilde\alpha^2}M$ under $\Pi_3$ (for $M\ge16$), and $|T_\sigma-\tilde\alpha|\le\frac{\tilde\alpha}M$ under
$\Pi_2$ (\cref{app:experiments} checks these targets numerically for $M\le1000$).

\emph{The bounds.} Under $\Pi_3$, $\E_{\rm out}h^\sigma-T_\sigma=\frac\alpha2\delta-\frac\alpha2\bar\psi\,\E_{\rm out}\hat\mu\theta+(\frac{\tilde\alpha}2-T_\sigma)+r_1$,
and \cref{lem:postrep} gives the first bound of \eqref{eq:bumpbounds}; $\Pi_2$ is the same with $\alpha$ in place of
$\frac\alpha2$. For the second, the absolute difference between $\E_{\rm out}[(W-t)^2-V]$ and $\Gamma$ is at most
$2(\ell+\mu)(\sqrt{\mu/M}+4\alpha\mu/\sqrt M)+2\mu(\mu+2)/M$. Apply the absolute-value form of \cref{lem:postrep}.

\emph{Constraints.} $W$ vanishes on empty cells and $W\le j\le\ell$, so $\E_{\rm out}W\le\ell(1-m_0)\le\ell(1-\nu)$, $m_0$ the
probability that the output's cell is empty. Given $W$, $V\le\lfloor W\rfloor+\{W\}^2$: the convex function
$\sum_i\psi_i^2$ is largest at a vertex of $\{\psi\in[0,1]^j:\sum_i\psi_i=W\}$, and vertices have at most one fractional
coordinate. Hence $(W-\mu\bar\psi)^2-V\ge g(W)$; $g$ is convex, $x^2+\{x\}(1-\{x\})$ being the linear interpolation of $x^2$
at the integers; and Jensen's inequality over the non-empty cells gives $\Gamma\ge m_0g(0)+(1-m_0)g(\E_{\rm out}W/(1-m_0))=K_\psi(m_0,\delta)$.
Finally $K_\psi(\cdot,\delta)$ is nondecreasing: its derivative is $g(0)-g(x)+xg'(x)\ge0$ by convexity, with $x$ the argument of $g$.
\end{proof}

\emph{The polygon.} At $\delta=0$, with $t:=\bar\psi(1+\mu)/(1-\nu)$,
$K_\psi(\nu,0)=\kappa_\psi(\nu)+(1-\nu)\{t\}(1-\{t\})=:\tilde\kappa_\psi(\nu)$, where
$\kappa_\psi(\nu)=\bar\psi^2(1+\mu)^2\frac\nu{1-\nu}+\bar\psi^2-\bar\psi(1+\mu)$ is the Cauchy--Schwarz term. Where $\lfloor t\rfloor=j$,
i.e.\ for $\nu\in[\nu_j^\psi,\nu_{j+1}^\psi)$ with $\nu_j^\psi:=1-\bar\psi(1+\mu)/j$,
\[
\tilde\kappa_\psi(\nu)=2j\bar\psi(1+\mu)-j(j+1)(1-\nu)-\bar\psi^2\mu(\mu+2),
\]
which is affine in $\nu$ and equals $\kappa_\psi$ at the rungs $\nu^\psi_j$: $\tilde\kappa_\psi$ is the piecewise-linear interpolation of
$\kappa_\psi$ through the rungs, increasing and convex with slope $j(j+1)$ on $[\nu_j^\psi,\nu_{j+1}^\psi]$. Below $\nu_1^\psi$ (if positive) $\tilde\kappa_\psi=-\bar\psi^2\mu(\mu+2)<0$. For $\bar\psi=1$ these
are the cell quantities $\tilde\kappa$ and $\nu_j$ of \cref{app:cell-quantitative}, and $[\tilde\kappa]_+$ is the closed form of $\kappa^\star_\infty$ in \cref{sec:second}. If $\nu\le\nu^\psi_\ell$, both $\bar\psi(1+\mu)/(1-\nu)$ and $\E_{\rm out}W^*/(1-\nu)$ lie in $[0,\ell]$. There $g$ has slopes $2(j-\mu\bar\psi)$, bounded by $C_1:=2(\ell+\mu)$, so
\begin{equation}
\label{eq:Klip}
K_\psi(\nu,\delta)\ \ge\ \tilde\kappa_\psi(\nu)-C_1|\delta|\qquad(\nu\le\nu_\ell^\psi).
\end{equation}
\emph{Combination.} Put $\omega:=\alpha C_1/2$. Multiply the first certificate in \eqref{eq:bumpbounds} by $\omega$ and add the second using \eqref{eq:Klip}. The $|\delta|$ terms cancel exactly:
\begin{equation}
\label{eq:secondgeneral}
(1+\omega)\beta_{\mathcal G}\ \ge\ \tfrac{\alpha^2}8\tilde\kappa_\psi(\nu)-E_2-\omega E_1-(1+\omega)\Prob(\mathcal G^c).
\end{equation}
For positive $\tilde\kappa_\psi$, division by $1+\omega$ costs at most $C_1\tilde\kappa_\psi\alpha^3/16$. Thus the error is $C(\alpha^3+\alpha^2M^{-1/2}+\alpha^2/M+\epsilon_{\rm tail}+\zeta_M)+\Prob(\mathcal G^c)$: the former $\alpha/(2M)$ term is multiplied by $\omega=O(\alpha)$.

\subsection{Proofs of the Cell-Model Results}
\label{app:cell-proofs}

\paragraph{Proof of \cref{thm:price,prop:finite,prop:certificates}.}
Use the cell family with amplitude $\alpha':=\alpha/(1+2\eta_M)$, $\eta_M:=\sqrt{4\log M/M}$, and
$\mathcal G:=\{|S_\sigma|\le M\eta_M\}$. For $\sigma\in\mathcal G$ the levels $(1\pm\alpha')/Z_\sigma$ and $1/Z_\sigma$ lie in
$[1-\alpha,1+\alpha]$, so $p_\sigma\in\Pc_\alpha$, while Hoeffding's inequality gives $\Prob(\mathcal G^c)\le2/M^2$. The
output's cell is empty with probability at least $\underline\nu_M:=\max\{0,\nu-2/M^2\}$ under both priors, since the novelty is at least
$\nu$ at every $p_\sigma$ with $\sigma\in\mathcal G$.

\emph{First-order bound.} \Cref{prop:bump} with $\Pi_2$ and
$\delta\le\ell(1-\underline\nu_M)-1-\mu$ gives $\beta(Q;\Pc_\alpha)\ge\frac{\alpha'}2[1+\mu-\ell(1-\underline\nu_M)]_+-E'_1-2/M^2$, and
$\frac{\alpha'}2\ge\frac\alpha2(1-2\eta_M)$, which is \eqref{eq:first} with error
$\alpha(1+\mu)\eta_M+\ell\alpha/M^2+E_1'+2/M^2\le C(\alpha^3+\alpha\sqrt{\log M/M}+1/M+\zeta_M)$ (the claim is trivial when $2\eta_M\ge1$);
this needs only $\alpha\le\alpha_0(\mu,\ell)$, as does \cref{cor:duplication}.

\emph{Second-order bound.} In the cell model, $W=V=c^*$ and $(c^*)^2\le\ell c^*$. Thus, with
$s_\ell:=\mu-(1+\mu)(\ell-1-\mu)$ and $C_2:=|\ell-2\mu-1|$,
\[
\Gamma\le-s_\ell+(\ell-2\mu-1)\delta,\qquad |\Gamma|\ge s_\ell-C_2|\delta|.
\]
Multiply the first certificate in \eqref{eq:bumpbounds} by $\alpha C_2/2$ and add the second; the $|\delta|$ terms cancel.
Together with \eqref{eq:secondgeneral}, this gives coefficient $\max\{\tilde\kappa(\underline\nu_M),s_\ell,0\}$ at $\alpha'$.
Use $\alpha'^2\ge\alpha^2(1-4\eta_M)$ and $\tilde\kappa(\underline\nu_M)\ge\tilde\kappa(\nu)-2\ell(\ell+1)/M^2$ to get
\eqref{eq:second} with error $C(\alpha^3+\alpha^2\sqrt{\log M/M}+1/M+\zeta_M)$; when $4\eta_M\ge1$ the bound is trivial.
All constants are polynomial in $(\mu,\ell)$. At fixed $n$, $N=n$ and the size-tail term vanishes; cell-count independence is unused.

\emph{Attainment.} Let $\nu\le\nu_\ell$ and $a:=1+\mu$. Among laws on $\{0,\ldots,\ell\}$ with mean $a$ and $m_0\ge\nu$,
the least variance is attained at $m_0=\nu$ with the remaining mass on $\lfloor t\rfloor,\lceil t\rceil$,
$t:=a/(1-\nu)$; explicitly $m_j=(1-\nu)(j+1-t)$ and $m_{j+1}=(1-\nu)(t-j)$ for $j=\lfloor t\rfloor$.
At integer $t$, only level $t$ is used. This gives $\Gamma_m=\tilde\kappa(\nu)$.
The largest variance is attained by $m_0=1-a/\ell$, $m_\ell=a/\ell$, giving $\Gamma_m=-s_\ell$.
Convex mixtures preserve the mean and $m_0\ge\nu$ and fill the interval
$[\tilde\kappa(\nu),-s_\ell]$. Choose its point nearest zero, so $|\Gamma_m|=\kappa^\star_\ell(\nu)$.
With $w(c)\propto m_c/\pi_c(\mu)$, \eqref{eq:expansion} gives
$\TV\le|\Gamma_m|\alpha^2/8+O(\alpha^3)+O(M^{-1/2})$, uniformly over profiles:
$\E_F|x^2-\E_Fx^2|\le\alpha^2/2$, with equality at the symmetric three-level profile.

For uniform novelty replace $m$ by $m^\xi:=(1-\xi)m+\xi\,\mathbf 1_{\{c=0\}}$, the mixture with the point mass at count zero,
$\xi:=C\alpha^2+C'M^{-1/2}$. Its empty mass increases by $\xi(1-m_0)$, while its mean changes by $O(\xi)$.
For all these finite-support laws, \cref{lem:uniform} is uniform in a neighborhood of $m$.
Since $\E_Fx=0$, the novelty ratio
$m_0^\xi\E_Fe^{-\mu x}/\E_F\Psi_{m^\xi}$ equals $m_0^\xi+O(\alpha^2)+O(M^{-1/2})$.
As $m_0<1$, choosing $C,C'$ large enforces novelty $\ge\nu$. Step 4 of Algorithm~\ref{alg:matching}, which adds this mass $\xi$, certifies it directly with \cref{lem:cert} and the grid argument after it: the novelty bound of \cref{lem:uniform} is a ratio of two linear functionals of $F$ less a constant, so over profiles with $\E_Fx=0$ its least value is attained at a profile with at most two support points. The bias changes by only
$O(\alpha\xi)=O(\alpha^3)+O(M^{-1/2})$. This also covers $\nu=\nu_\ell$.
For $\nu>\nu_\ell$, start instead with $m_0=\nu$, $m_\ell=1-\nu$ and use the same padding.
Then $\delta=\ell(1-\nu)-a+O(\xi)<0$, giving worst-case bias
$\alpha[a-\ell(1-\nu)]/2+O(\alpha^2)+O(M^{-1/2})$.
For fixed $\mu$, $\ell$ and $\nu<1$, these constructions apply for small $\alpha$ and large $M$; $M\alpha^4\to\infty$ suffices.

\emph{The certificates of \cref{prop:certificates}.} In the cell model $W=V=c^*$, so the $\delta$ and $\Gamma$ of \cref{prop:bump} are those of \cref{prop:certificates} at amplitude $\alpha'$. Since $\beta(Q;\Pc_\alpha)\ge\beta_{\mathcal G}$, $|\delta|\le\ell+1+\mu$, $|\Gamma|\le(\ell+\mu)^2+\ell$ and $\alpha'\ge\alpha(1-2\eta_M)$, \eqref{eq:bumpbounds} gives the two certificates with remainders at most $C(\alpha\eta_M+E_1+M^{-2})$ and $C(\alpha^2\eta_M+E_2+M^{-2})$, which are $o(\alpha)$ and $o(\alpha^2)$ when $M\alpha^4\to\infty$. By the attainment argument above, $\underline v-\mu=\tilde\kappa(\nu)$ and $\bar v-\mu=-s_\ell$. The lower constraint is therefore \eqref{eq:Klip} at $\underline\nu_M$ with $C_1=2(\ell+\mu)$ and $\tilde\kappa(\underline\nu_M)\ge\tilde\kappa(\nu)-2\ell(\ell+1)/M^2$, and the upper constraint is the bound $\Gamma\le-s_\ell+(\ell-2\mu-1)\delta$ of the second-order step. Together they give $|\Gamma|\ge\kappa^\star_\ell(\nu)-2(\ell+\mu)|\delta|-o(1)$, because $|\ell-2\mu-1|\le2(\ell+\mu)$. \qed

\paragraph{The two-moment cancellation threshold.}
With $\E c=a:=1+\mu$ and $\E c^2=b:=a^2+\mu$, the inequality $c^2\le\ell c$ requires $\ell\ge b/a$.
Put $j:=\lfloor b/a\rfloor$. For positive integers $c$,
$(c-j)(c-j-1)\ge0$, so
$b-(2j+1)a+j(j+1)(1-m_0)\ge0$, giving $m_0\le\eta_2^\star$.
Equality is attained by
\[
m_j=\frac{(j+1)a-b}{j},\qquad m_{j+1}=\frac{b-ja}{j+1},\qquad
m_0=1-m_j-m_{j+1}=\eta_2^\star .
\]
These masses are nonnegative and their support obeys the cap whenever $\ell\ge b/a$; at integer $b/a$, $m_{j+1}=0$.
Thus $\kappa^\star_\ell(\nu)=0$ exactly when the stated cap condition holds and $\nu\le\eta_2^\star$ (which is $\mu^2/2$ for $\mu\le(\sqrt5-1)/2$, \cref{app:cell-quantitative}).

\begin{samepage}
\begin{corollary}[Blocking every observed cell]
\label{cor:zerocap}
Fix $\mu>0$ and let $Q$ range over all generators obeying the cap convention with $\ell=0$. In either sampling design, as
$\alpha\to0$ and $M\alpha^4\to\infty$,
\[
\inf_Q\beta(Q;\Pc_\alpha)=\frac\alpha2(1+\mu)+o(\alpha),
\]
the linear branch of \cref{thm:price} at $\ell=0$. Uniform selection among empty cells attains it.
\end{corollary}
\end{samepage}

\begin{proof}
By \cref{lem:reduction} it suffices to consider count-weight rules that output only where $Q$ does. With $\ell=0$ all eligible cells
are empty and carry the same weight, so such a rule selects uniformly among empty cells and outputs $p_0$ when there is none: it is
the fixed-weight rule $w=\ind\{c=0\}$. Here $\Psi_m(\lambda)=e^{-\mu(\lambda-1)}$, $\bar w=1$ and $g_0=e^{-\mu(1+\alpha)}$, so by \cref{lem:uniform},
in either design, the bias is $\frac12\E_F|e^{-\mu x}/\E_Fe^{-\mu x}-1-x|+O(M^{-1/2})$ with $x=\lambda-1$. Since $\E_Fx=0$ and
$|x|\le\alpha$, the integrand is $(1+\mu)|x|+O(\alpha^2)$. The largest $\E_F|x|$ over $\Pc_\alpha$ is $\alpha$, attained by the two-level
profile, and $M^{-1/2}=o(\alpha^2)$.
\end{proof}

\paragraph{Proof of \cref{cor:duplication,cor:duplication-finite}.}
Here the posterior expectation uses $c^*:=c\ind_{\mathcal E_\ell^c}$; the actual count is at least $c^*$ and its excess expectation is $O(\zeta_M)$. Let $Q$ be arbitrary obeying cap $\ell$, and use the two-level
family and the set $\mathcal G$ of the proof of \cref{thm:price}. \Cref{prop:bump} gives
$\frac{\alpha'}2|\E_{\rm out}c^*-1-\mu|\le\beta+E_1'+2/M^2$, hence, as the claims are void when $2\beta/\alpha>1+\mu$,
$\E_{\rm out}c^*\ge1+\mu-2\beta/\alpha-C(\alpha^2+\sqrt{\log M/M}+1/(\alpha M)+\zeta_M/\alpha)$. Since
$\E_{\rm out}c^*\le\max_{\sigma\in\mathcal G}\E_{p_\sigma}c(Y)+\ell\,\Prob(\mathcal G^c)$, some $p=p_\sigma\in\Pc_\alpha$ has
$\E_pc(Y)\ge1+\mu-2\beta/\alpha-C(\alpha^2+\sqrt{\log M/M}+1/(\alpha M)+\zeta_M/\alpha)$.
If $A_\beta>0$, then $\E_pc(Y)\ge A_\beta$ implies positive occupied-output probability, and division by
$1-\nu_p(Q)\le1-\nu$ proves \cref{cor:duplication}. In the H\"older class of \cref{app:smooth} the bump family of \cref{thm:holder} needs no set $\mathcal G$, and the same argument
gives some $p$ with $\E_pW(Y)\ge\bar\psi(1+\mu)-2\beta/\alpha-C(\alpha^2+M^{-1/2}+1/(\alpha M)+\zeta_M/\alpha)$; since the number $N_\rho(Y)$ of
training points within $\rho\sqrt d$ of $Y$ is at least $W(Y)$ and vanishes for novel outputs,
$\E_p[N_\rho(Y)\mid N_\rho(Y)\ge1]\ge\E_pW(Y)/(1-\nu)$ when the displayed lower bound for $\E_pW(Y)$ is positive and radius-$\rho\sqrt d$ novelty is at least $\nu$. \qed

\paragraph{Removing the cap by truncation.}
\label{app:cell-truncation}
For $\ell+1\ge\mu(1+\alpha)$, a union--Chernoff bound in either sampling design gives
\begin{equation}
\label{eq:trunc}
\sup_p\Prob_p(\max_kc_k>\ell)\le e_\ell:=\min\bigl\{1,M[e\mu(1+\alpha)/(\ell+1)]^{\ell+1}\bigr\}.
\end{equation}
Modify an arbitrary generator only on this event to obey the cap convention. Its bias changes by at most $e_\ell$ and its uniform novelty falls by at most $e_\ell$.
Thus the finite-sample bounds \eqref{eq:first}--\eqref{eq:second} apply to the original rule at novelty $[\nu-e_\ell]_+$ with an additional $-e_\ell$.
Taking $\ell\asymp\log M$ suppresses this tail, but retaining a quadratic leading term also requires $\alpha\le\alpha_0(\mu,\ell)$,
$C(\mu,\ell)(\alpha+\tau_M)\to0$ and $e_\ell=o(\alpha^2)$.

\paragraph{Proof of \cref{cor:nocap}.}
Write $a:=1+\mu$. For every integer $\ell\ge\ell_0:=\lceil\max\{a/(1-\nu),\,(a^2+\mu)/a\}\rceil$ we have $\nu\le\nu_\ell$ and $\mu-a(\ell-a)\le0$, so $\kappa^\star_\ell(\nu)=[\tilde\kappa(\nu)]_+$. Hence $\kappa^\star_\infty(\nu)=[\tilde\kappa(\nu)]_+$, and by the polygon formula with $\bar\psi=1$,
$\tilde\kappa(\nu)=(2j+1)a-j(j+1)(1-\nu)-a^2-\mu$ for $j=\lfloor a/(1-\nu)\rfloor$.

\emph{Upper bound.} A capped rule is in particular a generator, so the count-weight rule of the attainment proof with cap $\ell_0$ has novelty at least $\nu$ under every $p\in\Pc_\alpha$ and bias $\frac{\alpha^2}8[\tilde\kappa(\nu)]_++O(\alpha^3)+O(M^{-1/2})$.

\emph{Lower bound.} Only $\tilde\kappa(\nu)>0$ needs proof. Let $Q$ be any generator with novelty at least $\nu$ under every $p\in\Pc_\alpha$ and put $\ell_M:=\lceil\log M\rceil$. Let $Q'$ agree with $Q$ on $\{\max_kc_k\le\ell_M\}$, where every cell is eligible and the output obeys the cap $\ell_M$, and follow the cap convention on the complement. By the truncation bound, $\beta(Q;\Pc_\alpha)\ge\beta(Q';\Pc_\alpha)-e_{\ell_M}$ and $Q'$ has novelty at least $\nu-e_{\ell_M}$ under every $p\in\Pc_\alpha$, where $e_{\ell_M}\le M(2e\mu/\log M)^{\log M}$ once $\log M\ge2e\mu$; this is smaller than every power of $M$.

Apply the second-order step of the proof of \cref{thm:price} to $Q'$ with cap $\ell_M$ and novelty $\nu':=[\nu-e_{\ell_M}]_+$. For large $M$, $\nu'\le\nu_{\ell_M}$ and $\alpha\le\alpha_0(\mu,\ell_M)$, so \eqref{eq:secondgeneral} holds with multiplier $\alpha'(\ell_M+\mu)\le1$ in place of $\omega$. Its remainders are explicit: $E_2$, the multiple of $E_1$, the division by one plus the multiplier, the factor $\alpha'^2\ge\alpha^2(1-4\eta_M)$ and $\Prob(\mathcal G^c)\le2/M^2$ cost at most
\[
C\big(\alpha^3\ell_M^3+\alpha^2\ell_MM^{-1/2}+\ell_M^2e^{-\gamma_\mu M/2}+\zeta_M+M^{-2}\big),\qquad C=C(\mu,\nu).
\]
Because $\tilde\kappa$ is convex and nondecreasing with slope $j(j+1)$ at $\nu$, $\tilde\kappa(\nu'-2/M^2)\ge\tilde\kappa(\nu)-j(j+1)(e_{\ell_M}+2/M^2)$. When $M\alpha^4\to\infty$ and $\alpha(\log M)^3\to0$, every remainder is $o(\alpha^2)$, so $\beta(Q;\Pc_\alpha)\ge\frac{\alpha^2}8\tilde\kappa(\nu)-o(\alpha^2)$ uniformly in $Q$. \qed

\subsection{A Worked Count-Weight Rule}\label{app:worked}
Algorithm~\ref{alg:matching} in \cref{sec:sharpness} states the matching rule.
The excess-variance example gives a particularly simple recipe. At $\mu=0.5$, $\nu=0.4$ and $\ell=3$, the selected reference law places masses $0.4,0.3,0.3$ at counts $0,2,3$. Dividing these masses by their Poisson probabilities and cancelling a common factor gives
\[
 w(0):w(2):w(3)=1:6:36.
\]
Give every empty cell weight one, every two-point cell weight six, and every three-point cell weight thirty-six; give other counts weight zero. Sum these weights over all cells, empty ones included, select proportionally, and sample within the selected cell. A count-three cell receives thirty-six times the probability of an empty cell, but there are typically many more empty cells. The resulting total probabilities of the count classes, rather than the weight ratios alone, determine novelty and the moments.

This distinction explains the division by $\pi_c(\mu)$. Near the flat law, the number of cells of count $c$ is approximately $M\pi_c(\mu)$. Multiplying that availability by $m_c/\pi_c(\mu)$ allocates total mass proportionally to $m_c$. The construction compensates for the rarity of higher-count cells; merely assigning weights equal to $m_c$ would implement a different count law. In a perturbed population, the distribution of available counts changes, which is exactly what the response function accounts for.

\paragraph{When the quadratic price vanishes.}
At $\mu=0.5$ and $\ell=3$, the law with masses $1/8,1/4,5/8$ at counts $0,1,2$ has mean $1.5$ and variance $0.5$. It meets both balance conditions with positive empty mass. In general both conditions can be met with empty mass at least $\nu$ exactly when $\ell\ge((1+\mu)^2+\mu)/(1+\mu)$ and $\nu$ is at most a threshold depending only on $\mu$ (\cref{app:cell-quantitative}), which is $\mu^2/2$ for $\mu\le(\sqrt5-1)/2$.

\paragraph{The lower variance boundary.}
As novelty increases, the conditional mean passes successive integers and the supporting pair changes. Each pair gives a linear segment in novelty; together they form the lower variance boundary. The continuous relaxation replaces these adjacent integer counts by one possibly non-integer count. It agrees with the integer boundary at the transition points, but lies below it between them. This is the geometric origin of the piecewise-linear correction.

\paragraph{Reading the minimax statement.}
The parameter $\alpha$ controls how far the cell probabilities may depart from the flat law, independently of novelty: even an almost flat population produces many empty training cells when $\mu$ is fixed. The joint limit separates the first- and second-order response from finite-sample fluctuations.

\paragraph{Insufficient variance under a tight cap.}
With $\mu=0.8$ and $\ell=2$, the mean target is $1.8$. The inequality $c^2\le2c$ limits variance at that mean to $1.8(2-1.8)=0.36$. The shortfall from the target $0.8$ is $0.44$, even at zero required novelty. The cap alone can create a quadratic obstruction.

\section{The Sparse Regime: Coincidences and the Count Budget}
\label{app:staircase}

The main theorems fix the number $\mu=n/M$ of observations per cell. This appendix lets $\mu$ tend to zero and shows that the first-order price of novelty is then decided by the fullest cells of the sample. Throughout, the model is the cell model of \cref{def:cell} in either sampling design, generators are arbitrary (no cap is imposed) and $0<\mu\le1$. Let $b_j$ be the probability under $p_0$ that a given cell holds exactly $j$ observations, that is $b_j=\pi_j(\mu)$ in the Poisson design and $b_j=\Prob(\mathrm{Bin}(n,1/M)=j)$ at fixed $n$, and put
\[
 \Lambda_L:=M\min_{i\le L}b_i,\qquad
 \Theta_L:=\frac{M\,(\mu(1+\alpha))^{L+1}}{L!},\qquad
 d_L:=1+\mu-L(1-\nu).
\]
In the Poisson design $\Lambda_L=M\pi_L(\mu)$, the expected number of cells that hold exactly $L$ observations under $p_0$; for $L\ge2$ such a cell holds $\binom L2$ coincidences. For $n\ge2L$ in either design $\Lambda_L\asymp n^L/M^{L-1}$, and $M\mu^{L+1}=n^{L+1}/M^L$, so the conditions below read $n\gg M^{1-1/L}$ and $n\ll M^{1-1/(L+1)}$ up to powers of $\alpha$. We write $\ell_M:=\lceil\log M\rceil$.

\subsection{Statements}

\Cref{thm:staircase} and \cref{cor:birthday-cell,cor:threshold} are stated in \cref{sec:multiplicity}, and \cref{cor:pairs} in \cref{sec:second}. The theorem is the limit of two bounds that hold at every sample size. The first bounds the bias of every generator from below in terms of the difference between its mean output count and that of a copied observation; \cref{prop:ledger} is its asymptotic form.

\begin{proposition}[Finite-sample mean-count certificate]
\label{prop:meancount}
Let $M\ge16$, $0<\mu\le1$ and $\alpha\le1/(4(\ell_M+6))$. Draw the cell densities from the two-level prior $\Pi_2$ of \cref{app:cell-posterior} with amplitude $\alpha':=\alpha/(1+2\eta_M)$, $\eta_M=\sqrt{4\log M/M}$, and write $\E_\pi$ for the expectation over densities, sample and output. In either sampling design, every generator $Q$ satisfies
\[
 \beta(Q;\Pc_\alpha)\ \ge\ \frac{\alpha'}2\,\bigl|\E_\pi c(Y)-(1+\mu)\bigr|-r_M,
 \qquad
 r_M:=C\Bigl(\alpha^3\ell_M^3+\frac{\alpha^2}{\sqrt M}+\frac{\alpha}{M}+\frac{1}{M^2}+e_{\ell_M}+\Xi_{\ell_M}+\zeta_M+\epsilon_{\rm tail}\Bigr),
\]
with an absolute constant $C$. Here $e_\ell$ is the truncation bound \eqref{eq:trunc}, $\zeta_M$ is \eqref{eq:zetaM}, $\epsilon_{\rm tail}$ is defined after \eqref{eq:bump-rem}, and $\Xi_\ell:=M(3\mu)^{\ell+1}/\ell!$ bounds the mass in cells holding more than $\ell$ observations; for $\ell=\ell_M$ and $\mu\le1$ all four are smaller than every power of $M$.
\end{proposition}

\begin{proposition}[Finite-sample form]
\label{prop:staircase-finite}
Let $L\ge1$ be an integer, $0\le\nu<1$, $0<\mu\le1$, $M\ge16$ and $\alpha\le1/(4(\ell_M+6))$.
\begin{enumerate}
\item[(a)] \emph{Every generator.} In either sampling design, if the novelty of $Q$ is at least $\nu$ under every $p\in\Pc_\alpha$, then
\[
 \beta(Q;\Pc_\alpha)\ \ge\ \frac{\alpha'}2\bigl[d_L-\Theta_L\bigr]_+-r_M-\frac{2(\ell_M+1)}{M^2}.
\]
\item[(b)] \emph{A matching rule on counts at most $L$.} In either sampling design, with $n\ge2L$ at fixed $n$, there are constants $C$ and $\eta_0>0$ depending only on $L$ and $\nu$ such that, whenever $\alpha^2+\Lambda_L^{-1/2}\le\eta_0$, some count-weight rule supported on $\{0,\dots,L\}$ has novelty at least $\nu$ under every $p\in\Pc_\alpha$ and bias
\[
 \beta\ \le\
 \begin{cases}
 \dfrac\alpha2\,d_L+C\bigl(\alpha^2+\Lambda_L^{-1/2}\bigr), & d_L\ge0,\\[2mm]
 \dfrac{\alpha^2}8\,\kappa^\star_L(\nu)+C\bigl(\alpha^3+\Lambda_L^{-1/2}\bigr), & d_L<0 .
 \end{cases}
\]
\end{enumerate}
\end{proposition}

\paragraph{The mechanism.}
Two facts produce these statements, and the same two facts produce every first-order price in the paper.
\emph{Balance.} By \cref{prop:meancount}, every generator has bias at least $\alpha'/2$ for each unit by which the mean count of its output cell differs from $1+\mu$, the mean count that a copied observation sees, up to the remainder $r_M$.
\emph{Budget.} The output cell cannot hold more observations than the sample put into one cell, and a novel output holds none, so $c(Y)\le\max_kc_k\cdot\ind\{c(Y)\ge1\}$ and therefore $\E\,c(Y)\le L\,(1-\nu)$ up to the mass of cells holding more than $L$ observations (\cref{lem:budget}).
The price is $\alpha/2$ times the unmet count. A cap $\ell$ replaces the budget by $\ell(1-\nu)$ (\cref{thm:price}), blocking every observed cell by $0$ (\cref{cor:zerocap}), and privacy by $\mu e^{\varepsilon}(1+\alpha)$ (\cref{lem:dp-mean}). When $\mu$ is fixed the fullest cell grows with $M$, the budget is unlimited, and no first-order price remains (\cref{cor:nocap}).

\subsection{Proofs of the Lower Bounds}

\paragraph{Proof of \cref{prop:meancount}.}
Write $\ell:=\ell_M$ and let $\mathcal T:=\{\max_kc_k\le\ell\}$.
\emph{Truncation.} Let $Q'$ agree with $Q$ on $\mathcal T$ and follow the cap convention with cap $\ell$ on the complement. For each $p\in\Pc_\alpha$ the average laws of $Q$ and $Q'$ differ by at most $\Prob_p(\mathcal T^c)\le e_\ell$ in total variation, so $\beta(Q;\Pc_\alpha)\ge\beta(Q';\Pc_\alpha)-e_\ell$.
\emph{Certificate.} Use the cell family \eqref{eq:bumpfamily} with the prior $\Pi_2$, the amplitude $\alpha'$ and the set $\mathcal G=\{|S_\sigma|\le M\eta_M\}$ of the proof of \cref{thm:price}; for $\sigma\in\mathcal G$ the law $p_\sigma$ lies in $\Pc_\alpha$, and $\Prob(\mathcal G^c)\le2/M^2$. As $\mu\le1$, the assumption on $\alpha$ gives $\alpha\le\alpha_0(\mu,\ell)$ of \cref{prop:finite}, and the $\Pi_2$ bound of \cref{prop:bump} applied to $Q'$ reads
\[
 \beta(Q';\Pc_\alpha)\ \ge\ \tfrac{\alpha'}2\,\bigl|\E_{\rm out}c^*-(1+\mu)\bigr|-E_1'-2/M^2 ,
\]
where $c^*\le\ell$ is the count of the output cell of $Q'$, set to zero on cap failure, and $E_1'\le C(\alpha^3\ell^3+\alpha^2M^{-1/2}+\alpha/M+\epsilon_{\rm tail}+\zeta_M)$ for $\mu\le1$. This bound does not use the novelty of the generator.
\emph{Back to $Q$.} On $\mathcal T$ every cell is eligible and the two generators coincide, so $c^*=c(Y)$ there. On $\mathcal T^c$ we have $c^*\le\ell<\max_kc_k$ and $c(Y)\le\max_kc_k$. Every $p_\sigma$ gives each cell mass at most $3/M$, so as in \cref{lem:budget} below,
\[
 \bigl|\E_{\rm out}c^*-\E_\pi c(Y)\bigr|\le\E_\pi\Bigl[\max_kc_k;\,\max_kc_k>\ell\Bigr]\le\E_\pi\sum_kc_k\ind\{c_k\ge\ell+1\}\le\frac{M(3\mu)^{\ell+1}}{\ell!}=\Xi_\ell .
\]
Combine the three steps, using $\alpha'\le1$. \qed

The bound is uniform over $\mu\in(0,1]$ because every ingredient of \cref{prop:bump} is: the posterior representation and the local posterior (\cref{lem:postrep,lem:localpost}) do not involve $\mu$; the expansion (\cref{lem:expansion}) involves it only through the tilt $t_k\le2(2\mu+1)$; and $E_1'$, $\epsilon_{\rm tail}$ and $\zeta_M$ are bounded uniformly, the last two exponentially small in $M$.

\begin{lemma}[Coincidence budget]
\label{lem:budget}
Let $p$ give every cell mass at most $\bar\lambda/M$ and let $L\ge0$ be an integer. In either sampling design, every generator satisfies
\[
 \E_p\,c(Y)\ \le\ L\,\Prob_p\bigl(c(Y)\ge1\bigr)+\frac{M(\mu\bar\lambda)^{L+1}}{L!}.
\]
\end{lemma}

\begin{proof}
Pointwise, $c(Y)\le L\,\ind\{c(Y)\ge1\}+c(Y)\ind\{c(Y)>L\}$ and $c(Y)\ind\{c(Y)>L\}\le\sum_kc_k\ind\{c_k\ge L+1\}$. If $c\sim\Poi(\theta)$, then $\E[c;c\ge L+1]=\theta\,\Prob(c\ge L)\le\theta^{L+1}/L!$. If $c$ is binomial with parameters $n$ and $q$, then $\E[c;c\ge L+1]=nq\,\Prob(\mathrm{Bin}(n-1,q)\ge L)\le nq\binom{n-1}{L}q^L\le(nq)^{L+1}/L!$. Here $\theta$ and $nq$ are at most $\mu\bar\lambda$; sum over the $M$ cells.
\end{proof}

\paragraph{Proof of \cref{prop:ledger}.}
Only $\bar c<1+\mu$ needs proof, and the assumptions of \cref{prop:meancount} hold for large $M$ because $\alpha\log M\to0$. For $\sigma\in\mathcal G$ the law $p_\sigma$ lies in $\Pc_\alpha$, so $\E_{p_\sigma}c(Y)\le \bar c$. For $\sigma\notin\mathcal G$ use $\E_{p_\sigma}c(Y)\le\E_{p_\sigma}\max_kc_k\le\ell_M+\Xi_{\ell_M}$ and $\Prob(\mathcal G^c)\le2/M^2$. Hence $(1+\mu)-\E_\pi c(Y)\ge1+\mu-\bar c-2(\ell_M+\Xi_{\ell_M})/M^2$, and \cref{prop:meancount} gives
\[
 \beta(Q;\Pc_\alpha)\ \ge\ \frac{\alpha'}2\,\bigl[1+\mu-\bar c\bigr]_+-r_M-\frac{2(\ell_M+\Xi_{\ell_M})}{M^2}.
\]
Since $1+\mu-\bar c\le2$ and $\alpha-\alpha'\le2\alpha\eta_M$, replacing $\alpha'$ by $\alpha$ costs at most $2\alpha\eta_M=o(\alpha)$. In $r_M$, the term $\alpha^3\ell_M^3$ is $o(\alpha)$ because $\alpha(\log M)^{3/2}\to0$, the terms $\alpha^2M^{-1/2}$ and $\alpha/M$ are $o(\alpha)$, and $M^{-2}$, $\ell_M/M^2$ and the four terms smaller than every power of $M$ are $o(\alpha)$ because $M\alpha\to\infty$. No bound depends on $Q$, on $\bar c$ or on $\mu\in(0,1]$. \qed

\paragraph{Proof of \cref{prop:staircase-finite}(a).}
Only $d_L-\Theta_L>0$ needs proof. For $\sigma\in\mathcal G$ the law $p_\sigma$ lies in $\Pc_\alpha$: its cells have mass at most $(1+\alpha)/M$ and the output of $Q$ is novel with probability at least $\nu$, so \cref{lem:budget} with $\bar\lambda=1+\alpha$ gives $\E_{p_\sigma}c(Y)\le L(1-\nu)+\Theta_L$. For $\sigma\notin\mathcal G$ use $\E_{p_\sigma}c(Y)\le\E_{p_\sigma}\max_kc_k\le\ell_M+\Xi_{\ell_M}$ and $\Prob(\mathcal G^c)\le2/M^2$. Hence
\[
 \E_\pi c(Y)\le L(1-\nu)+\Theta_L+\frac{2(\ell_M+\Xi_{\ell_M})}{M^2},
 \qquad
 (1+\mu)-\E_\pi c(Y)\ \ge\ d_L-\Theta_L-\frac{2(\ell_M+\Xi_{\ell_M})}{M^2} ,
\]
and \cref{prop:meancount} gives the claim; the term $\Xi_{\ell_M}/M^2$ is absorbed in $r_M$. \qed

\begin{lemma}[Second-order lower bound, uniformly in $\mu$]
\label{lem:second-uniform}
Let $0\le\nu<1$, $0<\mu\le1$, $M\ge16$ with $\ell_M\ge2/(1-\nu)$, and $\alpha\le1/(4(\ell_M+6))$. In either sampling design, every generator whose novelty is at least $\nu$ under every $p\in\Pc_\alpha$ satisfies
\[
 \beta(Q;\Pc_\alpha)\ \ge\ \frac{\alpha^2}8\,\tilde\kappa_\mu(\nu)-\frac{C}{(1-\nu)^2}\Bigl(\alpha^3\ell_M^3+\alpha^2\ell_M\sqrt{\tfrac{\log M}{M}}+\frac1{M^2}+e_{\ell_M}+\zeta_M+\epsilon_{\rm tail}\Bigr),
\]
with an absolute constant $C$, where $\tilde\kappa_\mu(\nu)=(2j+1)(1+\mu)-j(j+1)(1-\nu)-(1+\mu)^2-\mu$ and $j=\lfloor(1+\mu)/(1-\nu)\rfloor$.
\end{lemma}

\begin{proof}
This is the lower bound in the proof of \cref{cor:nocap} with its constants followed through for $\mu\le1$; write $\ell:=\ell_M$. Truncate as in the proof of \cref{prop:meancount}: $Q'$ obeys the cap $\ell$, $\beta(Q;\Pc_\alpha)\ge\beta(Q';\Pc_\alpha)-e_\ell$, and under the prior $\Pi_3$ on $\mathcal G$ the output cell of $Q'$ is empty with probability at least $\nu':=[\nu-e_\ell-2/M^2]_+$. Since $\ell\ge2/(1-\nu)\ge(1+\mu)/(1-\nu)$, we have $\nu'\le\nu\le\nu_\ell$, so \eqref{eq:Klip} and \eqref{eq:secondgeneral} apply to $Q'$ with $C_1=2(\ell+\mu)$ and $\omega=\alpha'C_1/2\le\alpha(\ell+1)\le\frac14$:
\[
 (1+\omega)\,\beta_{\mathcal G}\ \ge\ \tfrac{\alpha'^2}8\tilde\kappa_\mu(\nu')-E_2-\omega E_1-(1+\omega)\,\Prob(\mathcal G^c).
\]
For $\mu\le1$ the remainders of \cref{prop:bump} satisfy $\mathcal R\le8\alpha^3(\ell+6)^3+12\alpha^2/M+\epsilon_{\rm tail}+16\zeta_M$, $E_1\le\alpha^2/\sqrt M+\alpha/(2M)+\mathcal R/2$ and $E_2\le\alpha^2(\ell+1)/(2\sqrt M)+5\alpha^2/(4M)+\mathcal R/2$. With $j\le2/(1-\nu)$ we have $0\le\tilde\kappa_\mu\le(2j+1)(1+\mu)\le10/(1-\nu)$ wherever $\tilde\kappa_\mu$ is positive, and $\tilde\kappa_\mu$ is convex and nondecreasing in $\nu$ with slope $j(j+1)\le6/(1-\nu)^2$, so $\tilde\kappa_\mu(\nu')\ge\tilde\kappa_\mu(\nu)-6(e_\ell+2/M^2)/(1-\nu)^2$. Dividing by $1+\omega$ costs at most $\omega\alpha^2\tilde\kappa_\mu/8\le2\alpha^3(\ell+1)/(1-\nu)$, and $\alpha'^2\ge\alpha^2(1-4\eta_M)$. Collect the terms.
\end{proof}

\subsection{Proofs of the Upper Bounds}

For a law $m$ on $\{0,\dots,L\}$ the \emph{reference weights} are $w(c)=m_c/b_c$ on the support of $m$ and $w(c)=0$ elsewhere. Let $\mathrm{lr}_j(\lambda)$ be the likelihood ratio of the count $j$ in a cell of density $\lambda$ against density $1$:
\[
 \mathrm{lr}_j(\lambda)=e^{-\mu(\lambda-1)}\lambda^j\ \ \text{(Poisson design)},\qquad
 \mathrm{lr}_j(\lambda)=\lambda^j\Bigl(\frac{M-\lambda}{M-1}\Bigr)^{n-j}\ \ \text{(fixed $n$)},
\]
and let $r_m(\lambda):=\sum_jm_j\mathrm{lr}_j(\lambda)$ be the expected weight of such a cell. In the Poisson design $r_m=\Psi_m$; at fixed $n$ it is the response \eqref{eq:Psi-nM}.

\begin{lemma}[Uniformity in variance form]
\label{lem:uniform-var}
Let $M\ge4$, $\alpha\le\frac12$, $0<\mu\le1$, and $n\ge2L$ at fixed $n$. Let $m$ be a law on $\{0,\dots,L\}$ with reference weights $w$, with any fallback when $D:=\sum_kw(c_k)=0$. For every $p\in\Pc_\alpha$ with profile $F$,
\[
 \Bigl|\TV(\qbar_p,p)-\tfrac12\E_F\Bigl|\frac{r_m(\lambda)}{\E_Fr_m}-\lambda\Bigr|\Bigr|\le\frac\varrho2,
 \qquad
 \Bigl|\nu_p-\frac{m_0\,\E_F\mathrm{lr}_0(\lambda)}{\E_Fr_m}\Bigr|\le\varrho,
\]
where
\[
 \varrho:=\frac{\sqrt{\Var D}}{\E D}\ \le\ r_\alpha\Bigl(\sum_j\frac{m_j^2}{Mb_j}\Bigr)^{1/2}\ \le\ \frac{r_\alpha}{\sqrt{\Lambda_L}},
 \qquad r_\alpha:=\sqrt{c_{\rm d}}\;\frac{e^{9\mu\alpha/2}(1+\alpha)^{L/2}}{(1-\alpha)^{L}} ,
\]
with $c_{\rm d}=1$ in the Poisson design and $c_{\rm d}=6(L+2)$ at fixed $n$.
\end{lemma}

\begin{proof}
\emph{The two comparisons.} With $v_k=w(c_k)$ and $q_k$ the conditional output probabilities, $\sum_k|q_k-v_k/\E D|=|1-D/\E D|$ on every sample, as in the proof of \cref{lem:uniform}. Hence $\sum_k|\E q_k-\E v_k/\E D|\le\E|D-\E D|/\E D\le\varrho$, and the same holds after restricting the sum to empty cells. Since $\E v_k=r_m(\lambda_k)$ and $\E[v_k;c_k=0]=m_0\mathrm{lr}_0(\lambda_k)$, these are the two displayed bounds.

\emph{Likelihood ratios.} For $|\lambda-1|\le\alpha$ and $j\le L$ we have $(1-\alpha)^Le^{-3\mu\alpha}\le\mathrm{lr}_j(\lambda)\le(1+\alpha)^Le^{3\mu\alpha}$: in the Poisson design the exponential factor lies in $[e^{-\mu\alpha},e^{\mu\alpha}]$, and at fixed $n$ the factor $((M-\lambda)/(M-1))^{n-j}$ lies between $(1-\alpha/(M-1))^n\ge e^{-8\mu\alpha/3}$ and $(1+\alpha/(M-1))^n\le e^{4\mu\alpha/3}$ for $M\ge4$. Therefore $\E D=\sum_kr_m(\lambda_k)\ge M(1-\alpha)^Le^{-3\mu\alpha}$ and
\[
 \sum_k\E v_k^2=\sum_k\sum_j\frac{m_j^2}{b_j}\,\mathrm{lr}_j(\lambda_k)\le M(1+\alpha)^Le^{3\mu\alpha}\sum_j\frac{m_j^2}{b_j}.
\]

\emph{Variance, Poisson design.} The counts are independent, so $\Var D\le\sum_k\E v_k^2$.

\emph{Variance, fixed $n$.} By the Efron--Stein inequality \citep{efron1981}, $\Var D\le\frac12\sum_i\E(D-D^{(i)})^2$, where $D^{(i)}$ is computed after replacing $X_i$ by an independent copy $X_i'$. If the two lie in different cells $k$ and $k'$, then $D-D^{(i)}=[w(c_k)-w(c_k-1)]-[w(c_{k'}+1)-w(c_{k'})]$, and otherwise the difference is zero, so $\frac12\sum_i\E(D-D^{(i)})^2\le\mathrm{I}+\mathrm{II}$ with
\[
 \mathrm I:=\E\sum_kc_k\bigl(w(c_k)-w(c_k-1)\bigr)^2,\qquad
 \mathrm{II}:=n\sum_k\varpi_k\,\E\bigl(w(c_k+1)-w(c_k)\bigr)^2,\qquad \varpi_k:=\lambda_k/M .
\]
Let $c\sim\mathrm{Bin}(n,q)$ with $q\le3/(2M)$ and let $g\ge0$ vanish above $L$. Then $\E[c\,g(c)]\le L\,\E g(c)$; the identity $(j+1)\Prob(c=j+1)=nq\,\Prob(\mathrm{Bin}(n-1,q)=j)$ and $\Prob(\mathrm{Bin}(n-1,q)=j)\le\Prob(c=j)/(1-q)$ give $\E[c\,g(c-1)]\le\frac{nq}{1-q}\E g(c)\le\frac85\mu(1+\alpha)\,\E g(c)$; and $nq\,\Prob(c=j-1)=\frac{nj(1-q)}{n-j+1}\Prob(c=j)\le2L\,\Prob(c=j)$ for $j\le L\le n/2$ gives $nq\,\E g(c+1)\le2L\,\E g(c)$. With $g=w^2$ and $(x-y)^2\le2x^2+2y^2$,
\[
 \mathrm I\le\bigl(2L+\tfrac{16}5\mu(1+\alpha)\bigr)\sum_k\E v_k^2,\qquad
 \mathrm{II}\le\bigl(4L+2\mu(1+\alpha)\bigr)\sum_k\E v_k^2 ,
\]
so $\Var D\le6(L+\mu(1+\alpha))\sum_k\E v_k^2\le6(L+2)\sum_k\E v_k^2$.

\emph{Conclusion.} Divide $\sqrt{\Var D}$ by $\E D$, and use $\sum_jm_j^2/b_j\le1/\min_{j\le L}b_j$.
\end{proof}

Compared with \cref{lem:uniform}, the remainder is governed by the expected number $\Lambda_L$ of cells at the deepest count used, not by the largest weight; this is what allows $\mu\to0$.

\paragraph{Proof of \cref{prop:staircase-finite}(b).}
Write $x=\lambda-1$, so $|x|\le\alpha\le\frac12$ and $\E_Fx=0$. Three properties of the likelihood ratios are used, for $j\le L$, $\mu\le1$ and $M\ge4$: $\mathrm{lr}_j(1)=1$; $\mathrm{lr}_j'(1)=\vartheta\,(j-\mu)$ with $\vartheta=1$ in the Poisson design and $\vartheta=M/(M-1)$ at fixed $n$, where $\mathrm{lr}_j'(1)=j-(n-j)/(M-1)$; and $|\mathrm{lr}_j''|\le K$ on $|x|\le\frac12$ for a constant $K$ depending only on $L$. Moreover $\mathrm{lr}_0$ is convex, so $\E_F\mathrm{lr}_0\ge1$ by Jensen's inequality. Constants $C$ below depend only on $L$ and $\nu$.

\emph{Linear branch, $d_L\ge0$.} Put $\xi:=K\alpha^2/8+r_\alpha\Lambda_L^{-1/2}$, $m_0:=\nu+\xi$ and $m_L:=1-m_0$, which is a law when $\xi\le1-\nu$. Then $r_m(1+x)=1+sx+\theta(x)$ with $s=\vartheta(Lm_L-\mu)$ and $|\theta(x)|\le Kx^2/2$, so that $\E_Fr_m=1+\bar\theta$ with $|\bar\theta|\le K\alpha^2/2$ and
\[
 \tfrac12\E_F\Bigl|\frac{r_m}{\E_Fr_m}-\lambda\Bigr|\le\tfrac12|1-s|\,\E_F|x|+C\alpha^2\le\frac\alpha2\,\Bigl(d_L+L\xi+\frac{2(L+1)}M\Bigr)+C\alpha^2,
\]
because $1+\mu-Lm_L=d_L+L\xi\ge0$ and $|\vartheta-1|\,|Lm_L-\mu|\le2(L+1)/M$. For the novelty, $\E_F\mathrm{lr}_0\ge1$ and Taylor's formula gives $\E_F\mathrm{lr}_L\le1+K\alpha^2/2$, so
\[
 \frac{m_0\,\E_F\mathrm{lr}_0}{\E_Fr_m}\ \ge\ \frac{m_0}{1+m_LK\alpha^2/2}\ \ge\ m_0-\frac{K\alpha^2}8 .
\]
By \cref{lem:uniform-var} the novelty is at least $m_0-K\alpha^2/8-\varrho\ge\nu$ at every $p\in\Pc_\alpha$, and the bias is at most $\frac\alpha2d_L+C(\alpha^2+\Lambda_L^{-1/2})$, as $1/M\le\Lambda_L^{-1/2}$.

\emph{Quadratic branch, $d_L<0$.} This is $\nu<\nu_L$, and the attainment argument in the proof of \cref{thm:price} applies with cap $L$. Choose the mean-$(1+\mu)$ law $m$ on $\{0,\dots,L\}$ with $m_0\ge\nu$ whose variance is nearest $\mu$, and mix it with a point mass at $0$ so that the empty mass becomes $m_0+\xi$ with $\xi=C\alpha^2+r_\alpha\Lambda_L^{-1/2}$; the mixing weight is $\xi/(1-m_0)\le\xi/(1-\nu_L)$. The expansion \eqref{eq:expansion} holds for $r_m$ with $\delta$ and $\Gamma_m$ changed by at most $C/M$ at fixed $n$, and its remainder is controlled by third derivatives of the $\mathrm{lr}_j$, which are bounded for $\mu\le1$ by a constant depending on $L$ only. The mixing changes $\delta$ and $\Gamma_m$ by $O(\xi)$, hence the bias by $O(\alpha\xi)$, and the novelty bound is as in the linear branch with \cref{lem:uniform-var} in place of \cref{lem:uniform}. \qed

\paragraph{Proof of \cref{thm:staircase} and of \cref{cor:birthday-cell,cor:threshold}.}
Under the assumptions $\Theta_L\to0$ and $\mu\le(M\mu^{L+1})^{1/(L+1)}\to0$, so $d_L-\Theta_L\to1-L(1-\nu)$; also $r_M=o(\alpha)$ and $\alpha'=\alpha(1-o(1))$, because $\alpha\ell_M^{3/2}\to0$ and $\alpha^2\ge1/\Lambda_L\ge1/M$ eventually. Part (a) of \cref{prop:staircase-finite} gives the lower bound. For the upper bound use part (b), where $n\ge2L$ eventually because $\Lambda_L\to\infty$: if $1-L(1-\nu)>0$ then $d_L>0$ and the bias is $\frac\alpha2d_L+o(\alpha)$; if $1-L(1-\nu)<0$ then $d_L<0$ eventually and the bias is $O(\alpha^2)+O(\Lambda_L^{-1/2})=o(\alpha)$; if $1-L(1-\nu)=0$ then $d_L=\mu\to0$. \Cref{cor:birthday-cell} is the case $L=1$, where $\Lambda_1\asymp n$ and $M\mu^2=n^2/M$. In \cref{cor:threshold}, part (a) is \cref{prop:staircase-finite}(b) with $L=L_\nu$, for which $1-L_\nu(1-\nu)\le0$ and hence $d_{L_\nu}\le\mu\to0$. Part (b) is \cref{thm:staircase} with $L=L_\nu-1$, for which $1-L(1-\nu)>0$ by the definition of $L_\nu$. \qed

\paragraph{Proof of \cref{cor:pairs}.}
\emph{Lower bound.} By \cref{lem:second-uniform}, $\inf_Q\beta\ge\frac{\alpha^2}8\tilde\kappa_{\mu_M}(\nu)-o(\alpha^2)$ when $\alpha\ell_M^3\to0$ and $M\alpha^4\to\infty$, the latter because $\Lambda_L\le M$. The coefficient $\tilde\kappa_\mu(\nu)$ is continuous in $\mu$ and tends to $\kappa_0(\nu)$.
\emph{Upper bound.} For small $\mu$ we have $\nu<\nu_L$ and $\mu-(1+\mu)(L-1-\mu)\le0$, so $\kappa^\star_L(\nu)=[\tilde\kappa_\mu(\nu)]_+$, and \cref{prop:staircase-finite}(b) gives bias $\frac{\alpha^2}8\kappa^\star_L(\nu)+o(\alpha^2)$ when $\Lambda_L\alpha^4\to\infty$. For $\nu\le\frac12$ and $\mu\to0$ the optimal law puts masses $\nu$, $1-2\nu$, $\nu$ at counts $0,1,2$: mean $1$ and variance $2\nu$. \qed

\subsection{Numerical Check}
\label{app:staircase-check}

\Cref{tab:staircase} simulates, in the Poisson design at $M=10^{12}$, $\alpha=0.1$ and $\nu=0.6$ on the two-level profile ($L_\nu=3$), the reference-weight rules of \cref{prop:staircase-finite}(b) with empty mass exactly $\nu$, that is, without the margin $\xi$; these parameters lie outside the explicit conditions of that proposition. The rules use the reference laws $\{\nu,1-\nu\}$ on counts $\{0,1\}$ and on $\{0,2\}$, and the balanced law on counts $0,2,3$; a sample with $D=0$ outputs from $p_0$. Their novelty on this profile, computed in the same simulation, is at least $0.594$ at every sample size of \cref{tab:staircase} and \cref{fig:hero}(b). Each entry averages the output law over $2\cdot10^5$ samples before the total variation distance is computed. The simulated bias follows the three steps $0.3$, $0.1$ and $0$ predicted by \cref{thm:staircase}, with transitions near $n=M^{1/2}$ and $n=M^{2/3}$. \Cref{fig:hero}(b) shows the same simulation on a finer grid of sample sizes. On the three-level profile at $M=10^9$ and $\mu=0.01$ ($\Lambda_2\approx5\cdot10^4$), the rule on counts $0,1,2$ has bias $0.00249$ at $\alpha=0.2$ and $\nu=0.25$, against the prediction $\alpha^2(2\nu-\mu^2)/8=0.00250$, which is $\frac{\alpha^2}8\tilde\kappa_\mu(\nu)$ of \cref{lem:second-uniform} at $j=1$ and tends to the value of \cref{cor:pairs}; the rule that uses no pairs has bias $0.01303$, against its linear price $\frac12d_1\,\E_F|x|=\frac\alpha4(\nu+\mu)=0.01300$ on the three-level profile. At fixed $n$ with binomial reference weights ($M=10^7$, $n=10^5$, $\Lambda_2\approx495$, $\alpha=0.1$, $\nu=0.6$, two-level profile, $3000$ samples), the rules with $L=1$ and $L=2$ have bias $0.3051\,\alpha$ and $0.1057\,\alpha$, against the predictions $0.3050\,\alpha$ and $0.1050\,\alpha$. In these simulations the distance between the average law and its response functional is far below the bound $\varrho/2$ of \cref{lem:uniform-var}, so the conditions on $\Lambda_L$ are sufficient but probably not necessary.

\begin{table}[!htbp]
\caption{Coincidence staircase at $M=10^{12}$, $\alpha=0.1$, $\nu=0.6$, two-level profile, Poisson design. Bias is divided by $\alpha$. Lower bound: $\max_L\frac12[d_L-\Theta_L]_+$ from \cref{prop:staircase-finite}(a) without its remainder. Rules: empty cells and cells holding one observation ($L=1$), empty cells and pairs ($L=2$), and the balanced law on counts $0,2,3$, each with empty mass exactly $\nu$ (novelty at least $0.594$).}
\label{tab:staircase}
\centering\small
\begin{tabular}{rrrrcccc}
\toprule
$\log_Mn$ & $\mu$ & $\Lambda_2$ & $\Lambda_3$ & leading lower bound & $L=1$ & $L=2$ & counts $0,2,3$\\
\midrule
0.36 & $2.1\cdot10^{-8}$ & $2.2\cdot10^{-4}$ & $1.5\cdot10^{-12}$ & 0.300 & 0.300 & 0.500 & 0.500\\
0.44 & $1.9\cdot10^{-7}$ & $1.8\cdot10^{-2}$ & $1.2\cdot10^{-9}$ & 0.278 & 0.300 & 0.484 & 0.484\\
0.52 & $1.7\cdot10^{-6}$ & $1.5$ & $8.8\cdot10^{-7}$ & 0.100 & 0.300 & 0.160 & 0.283\\
0.56 & $5.3\cdot10^{-6}$ & $14$ & $2.4\cdot10^{-5}$ & 0.100 & 0.300 & 0.109 & 0.254\\
0.60 & $1.6\cdot10^{-5}$ & $1.3\cdot10^{2}$ & $6.6\cdot10^{-4}$ & 0.099 & 0.300 & 0.103 & 0.250\\
0.64 & $4.8\cdot10^{-5}$ & $1.2\cdot10^{3}$ & $1.8\cdot10^{-2}$ & 0.064 & 0.300 & 0.102 & 0.231\\
0.72 & $4.4\cdot10^{-4}$ & $9.5\cdot10^{4}$ & $14$ & 0.000 & 0.300 & 0.102 & 0.006\\
0.80 & $4.0\cdot10^{-3}$ & $7.9\cdot10^{6}$ & $1.1\cdot10^{4}$ & 0.000 & 0.302 & 0.104 & 0.003\\
0.88 & $3.6\cdot10^{-2}$ & $6.4\cdot10^{8}$ & $7.7\cdot10^{6}$ & 0.000 & 0.318 & 0.120 & 0.003\\
\bottomrule
\end{tabular}
\end{table}

\Needspace{18\baselineskip}
\section{Smooth Classes}
\label{app:smooth}

\subsection{Statements}
\label{sec:smooth}

Let $\Holder$ be the H\"older ball of densities on the $d$-torus with $\|p-1\|_{C^s}\le R$. Cells of side $\rho$ have average count $\mu=n\rho^d$. Smooth bumps replace the flat cell perturbations, and the lower bound still allows generators to read positions within each cell.

\begin{theorem}[Price of novelty in H\"older classes]
\label{thm:holder}
Fix a smooth bump $\psi\in C_c^\infty((0,1)^d)$ taking values in $[0,1]$, with positive mass $\bar\psi:=\int\psi$. There is $c_0>0$ such that, with $\alpha=c_0R\rho^s$ and either sampling design, every generator capped at $\ell$ with novelty at least $\nu<1$ under every $p\in\Holder$ satisfies
\begin{align*}
\beta(Q;\Holder)&\ge\tfrac\alpha2[\bar\psi(1+\mu)-\ell(1-\nu)]_++o(\alpha),\\
\beta(Q;\Holder)&\ge\tfrac{\alpha^2}8[\tilde\kappa_\psi(\nu)]_++o(\alpha^2).
\end{align*}
The second bound assumes $\nu\le1-\bar\psi(1+\mu)/\ell$. Here $R,\mu,\ell,\psi$ are fixed and $\rho\to0$ through reciprocal integers. The position-aware integer coefficient $\tilde\kappa_\psi$ and full finite-sample bounds are in \cref{app:holder-quantitative}.
\end{theorem}

The quadratic scale is $R^2\rho^{2s}$ for every $d,s>0$.

\subsection{The Smooth Coefficient and Finite-Sample Form}
\label{app:holder-quantitative}
For a bump $\psi\in C_c^\infty((0,1)^d)$ with
values in $[0,1]$ and mass $\bar\psi:=\int\psi$, let $\tilde\kappa_\psi$ interpolate
$\kappa_\psi(\nu):=\bar\psi^2(1+\mu)^2\frac{\nu}{1-\nu}+\bar\psi^2-\bar\psi(1+\mu)$ linearly between the rungs
$\nu^\psi_j:=1-\bar\psi(1+\mu)/j$ (it is negative below $\nu_1^\psi$); for $\bar\psi=1$ these are $\tilde\kappa$ and $\nu_j$ of \cref{app:cell-quantitative}.

There is $c_0=c_0(\psi,s)>0$ such that the following holds for a sample of size $n$ or $\Poi(n)$ and the cells of side $\rho$, with $\rho^{-1}\in\mathbb N$,
$M=\rho^{-d}\ge16$, $\mu=n\rho^d$ and $\alpha=c_0R\rho^s\le\alpha_0^\psi(\mu,\ell)$. If $Q$ obeys the same cap convention and its novelty is at least $\nu<1$ under every $p\in\Holder$, then $\beta:=\beta(Q;\Holder)$
satisfies, with $\mathcal R_M:=\alpha^3+\alpha^2M^{-1/2}+e^{-M/2}+\zeta_M$ and a polynomial $C=C(\mu,\ell)$,
\begin{align*}
\beta&\ge\tfrac\alpha2\big[\bar\psi(1+\mu)-\ell(1-\nu)\big]_+-C(\mathcal R_M+\alpha/M),\\
\beta&\ge\tfrac{\alpha^2}8\big[\tilde\kappa_\psi(\nu)\big]_+-C(\mathcal R_M+\alpha^2/M)\quad(\nu\le\nu^\psi_\ell).
\end{align*}

\paragraph{Proof of \cref{thm:holder}.}
Let $B_k:=x_k+\rho[0,1)^d$ be the cubes of the grid of side $\rho$ on $\mathbb T^d$, $p_0$ uniform, and
$\psi_k(x):=\psi((x-x_k)/\rho)$, which vanishes outside $B_k$ and has $\int\psi_k=\bar\psi\rho^d=\bar\psi/M$; then
\eqref{eq:bumpfamily} is a bump family (\cref{app:cell-posterior}). Because the $\psi_k$ have disjoint supports inside the cells,
$\|\sum_k\sigma_k\psi_k\|_{C^s}\le2\rho^{-s}\|\psi\|_{C^s}$ for $\rho\le1$ (a H\"older quotient across two bumps is split at the
boundaries of their supports, where all derivatives vanish). As $p_\sigma-1=\alpha(\sum_k\sigma_k\psi_k-\bar\psi S_\sigma/M)/Z_\sigma$
with $Z_\sigma\ge\frac34$, $\|p_\sigma-1\|_{C^s}\le4\alpha\rho^{-s}(1+\|\psi\|_{C^s})\le R$ for $c_0:=1/(4(1+\|\psi\|_{C^s}))$, and
$p_\sigma\ge(1-\alpha)/Z_\sigma>0$: every $p_\sigma$ lies in $\Holder$, so $\mathcal G$ can be the set of all sign vectors. The
output's cell is empty with probability at least $\nu$ under both priors. Use the cap convention of
\cref{sec:setup}; on cap failure, the truncated response statistics in \cref{prop:bump} are zero. Their discarded contribution is bounded by $\zeta_M$. \Cref{prop:bump}
with $\Pi_2$ and $\delta\le\ell(1-\nu)-\bar\psi(1+\mu)$ gives the first bound, with
$E_1'\le C(\alpha^3+\alpha^2M^{-1/2}+\alpha M^{-1}+\epsilon_{\rm tail}+\zeta_M)$.
For $\nu\le\nu_\ell^\psi$ with $\tilde\kappa_\psi(\nu)>0$, the weighted combination \eqref{eq:secondgeneral}
gives the second bound: its error is at most
$C\alpha^3+E_2+(\alpha C_1/2)E_1
\le C(\alpha^3+\alpha^2M^{-1/2}+\alpha^2M^{-1}+\epsilon_{\rm tail}+\zeta_M)$.
Thus for fixed $R,\mu,\ell,\psi$ and $\rho\to0$, this error is $o(\alpha^2)$ for every $d,s>0$.
Here $\epsilon_{\rm tail}\le C e^{-M/2}$, giving $\mathcal R_M$ in \cref{app:holder-quantitative}; both tails decay exponentially in $M=\rho^{-d}$. Novelty at radius $\rho\sqrt d$ implies an empty cell, and at most $\ell$ training points within
$\rho\sqrt d$ of the output implies at most $\ell$ in its cell, since cells have diameter $\rho\sqrt d$. For a sample of fixed
size $n$ the same proof applies with $N=n$ (so $\hat\mu=\mu$ and $\epsilon_{\rm tail}=0$): \cref{lem:postrep,lem:localpost} and
\cref{prop:bump} use only the likelihood and the independence of $N$ and $\sigma$, never independence across cells. \qed

\section{Experimental Details}
\label{app:experiments}

\paragraph{Contents and scope.}
This appendix records the protocols and complete tables behind \cref{sec:experiments}. Scripts for every check are part of the accompanying code.

\subsection{Protocols, Controls and Complete Results}

\setcounter{topnumber}{6}
\setcounter{bottomnumber}{6}
\setcounter{totalnumber}{10}
\renewcommand{\topfraction}{0.95}
\renewcommand{\bottomfraction}{0.95}
\renewcommand{\textfraction}{0.05}
\renewcommand{\floatpagefraction}{0.85}

\paragraph{Cell model (\cref{sec:exp-cell}).}
Independent counts $\Poi(\mu\lambda_k)$ use $M=2\cdot10^5$, $\mu=0.5$, and two-level or symmetric three-level profiles.
Weights are $w(c)=m_c/\pi_c(\mu)$. Each draw first sums output probabilities over cells sharing a level $\lambda$,
giving $Q_\lambda^{(r)}$. We report $\hat b=\frac12\sum_\lambda|\frac1{150}\sum_rQ_\lambda^{(r)}-f_\lambda\lambda|$,
using exchangeability within levels, rather than per-cell Monte Carlo absolute errors.
For ten groups of fifteen draws, define $b_g$ by the same formula with the group's average; the grouped error is
$\mathrm{sd}_0(b_1,\ldots,b_{10})/\sqrt{10}$, with divisor ten in $\mathrm{sd}_0$.
For fixed $m_0=\nu$ and support $\{0,\dots,c_{\max}\}$, Nelder--Mead (softmax parametrization, $12$ restarts) minimizes
the larger two-profile closed-form bias; \cref{tab:optimum} also evaluates the best candidate on a grid of mean-one
profiles supported on at most three points of $[1-\alpha,1+\alpha]$. These local searches use flat-reference
$m_0=\nu$.
The finite-$M$ ladder experiment uses $M=2000$ symbols, $n=200$ multinomial draws and balanced perturbations of
amplitude $\alpha=0.2$ on a two-level profile ($6\cdot10^4$ samples per generator), and, for the second-order check, the
symmetric three-level profile with $\alpha\in\{0.2,0.4\}$ and $2\cdot10^5$ samples per generator at each amplitude
(\cref{tab:ladder3}); the prediction uses each generator's multiplicity law measured under $p_0$, and the expansion
\eqref{eq:expansion} predicts the bias to within $0.0023$ in all ten cases (standard error $0.0009$).

\emph{General generators and the polygon.} We simulate equivariant weights depending
on $N_1$'s parity, the indicator $N_2>1.004\,M\pi_2(\mu)$ (a non-flat-profile detector), or a smooth nonlinear function
of $N_2/N_1$. At $\alpha=0.2$, $M\in\{2000,2\cdot10^4,2\cdot10^5\}$ and the three-level profile, level masses match
$f_\lambda\sum_j\pi_j(\mu\lambda)\bar W(j)$ from averaged weights (\cref{lem:averaging}): errors are $O(M^{-1/2})$ for the detector
and at the Monte Carlo floor otherwise (\cref{tab:reduction}).
The polygon search minimizes the larger closed-form bias on the two- and three-level profiles over laws
on $\{0,\dots,8\}$ with $m_0=\nu$ (Nelder--Mead followed by Powell, $25$ starts including the explicit generator of
\cref{thm:price}); \cref{tab:polygon} gives the best objective found divided by $\frac{\alpha^2}8\tilde\kappa(\nu)$ and by
$\frac{\alpha^2}8\kappa(\nu)$ (both defined in \cref{app:cell-quantitative}). The ranges in \cref{fig:frontier}(c) are computed at
$\alpha=0.025$: each point is a restricted-profile optimum, and each bar top is the grid maximum of the unpadded reference-weight construction over two- and three-point
profiles on a $21$-point grid of $[1-\alpha,1+\alpha]$. \Cref{tab:frontier-points} lists these values.

\emph{The matching rule.} We run Algorithm~\ref{alg:matching} at $\mu=0.5$, $\ell=3$ and $M=2\cdot10^5$ for the reference
laws $(1/8,1/4,5/8,0)$, $(0.4,0,0.3,0.3)$ and $(0.7,0,0,0.3)$ on counts $0,\ldots,3$ ($\nu=1/8$, $0.4$ and $0.7$), padded as $m^\xi=(1-\xi)m+\xi\,\mathbf 1_{\{c=0\}}$ with
$\xi=\xi_\alpha+M^{-1/2}$. Here $\xi_\alpha$ is the smallest multiple of $10^{-4}$ for which the limiting novelty of
\cref{lem:uniform} is at least $\nu$ on every mean-one profile supported on at most two points of a $41$-point grid of
$[1-\alpha,1+\alpha]$; that novelty is a ratio of two linear functionals of the profile, so over profiles on the grid it is least
at such a profile. At these paddings \cref{lem:cert} certifies novelty at least $\nu$ for every profile in $\Pc_\alpha$: on the
$41$-point grid, the least $\E_Fh$ exceeds the interpolation allowance plus $\nu w_0/M$ by $0.00068$ to $0.0020$ across the six rows. \Cref{tab:matching} reports the bias on the two test profiles (protocol and grouped error of
\cref{tab:cell-full}), the closed form for the padded law, the leading term of \cref{thm:price}, and the novelty at the least
favorable grid profile. Every simulated bias is within two grouped errors of its closed form. Without padding the least limiting
novelty at $\alpha=0.2$ is $0.3930$ for $\nu=0.4$ and $0.6877$ for $\nu=0.7$. In the linear regime the two-level bias exceeds its leading
term by the $O(\alpha^2)$ contribution of the padding.

\emph{Reading the copy row of \cref{tab:cell}.} The copy row checks the measurement near zero bias: its response and expansion are zero, and its small positive simulated value is the noise floor of the nonlinear estimator. In the cancellation region the vanishing quadratic coefficient follows from the moment calculation and the upper bound.

\emph{The posterior method.} The expansion checks evaluate $2\cdot10^5$ configurations
($j\le8$, $t\le6$, $\alpha(j+t)\le1/4$), with remainder-to-bound ratios at most $0.0104$; checks of the targets $T_{\mathsf t}$ in the proof of \cref{prop:bump} use $M\le1000$.
Finite-$M$ simulations ($M=4000$, $\mu=0.5$, $4\cdot10^4$ replicates) include a rule switching with total count:
at $\alpha=0.1$ both functionals agree with their expansions within two standard errors.

\begin{table}[!htbp]
\caption{Generators whose weights depend on the count histogram (three-level profile, $\alpha=0.2$): total error of the
closed form with averaged weights in the level masses, the same multiplied by $\sqrt M$, and the bias measured vs.\
predicted.}
\label{tab:reduction}
\centering\small
\begin{tabular}{lrccc}
\toprule
weights & $M$ & $\sum_\lambda|\text{error}|$ & $\sqrt M\times$error & TV: true / closed form\\
\midrule
jump on parity of $N_1$ & 2000 & 3.5e-04 & 0.016 & 0.04228 / 0.04225\\
 & 20000 & 1.4e-04 & 0.020 & 0.04207 / 0.04214\\
 & 200000 & 1.0e-04 & 0.045 & 0.04276 / 0.04278\\
profile detector & 2000 & 7.0e-03 & 0.313 & 0.05833 / 0.05770\\
 & 20000 & 2.1e-03 & 0.297 & 0.05785 / 0.05767\\
 & 200000 & 7.8e-04 & 0.347 & 0.05747 / 0.05744\\
non-linear in $N_2/N_1$ & 2000 & 1.5e-03 & 0.066 & 0.04882 / 0.04870\\
 & 20000 & 3.1e-04 & 0.044 & 0.04872 / 0.04871\\
 & 200000 & 1.7e-04 & 0.077 & 0.04870 / 0.04872\\
\bottomrule
\end{tabular}

\end{table}

\begin{table}[!htbp]
\caption{The points and bars of \cref{fig:frontier}(c): $\mu=0.5$, cap $\ell=3$, $\alpha=0.025$, empty mass $m_0=\nu$; all entries are $8/\alpha^2$ times a bias. Integer: the closed form $\kappa^\star_3(\nu)$. Point: best objective of the restricted-profile optimization on the two- and three-level profiles. Bar top: grid maximum of the explicit generator over sampled two- and three-point profiles.}
\label{tab:frontier-points}
\centering\small
\begin{tabular}{cccc}
\toprule
$\nu$ & Integer & Point & Bar top\\
\midrule
0.1 & 0.000 & 0.000 & 0.050\\
0.2 & 0.150 & 0.149 & 0.150\\
0.3 & 0.550 & 0.541 & 0.550\\
0.4 & 1.150 & 1.130 & 1.150\\
0.5 & 1.750 & 1.719 & 1.749\\
\bottomrule
\end{tabular}
\end{table}

\begin{table}[!htbp]
\caption{Restricted-profile optimization with $\mu=0.5$ and weights supported on counts $0,\ldots,8$. The Continuous and Integer columns compare the two variance-gap coefficients. Entries at each amplitude are the best two-profile objective found divided by the integer prediction (in parentheses: the continuous prediction). The constraint is on the empty mass $m_0=\nu$. The complete grid is shown; $\nu=0.7$ is an integer transition point.}
\label{tab:polygon}
\centering\small
\begin{tabular}{lcccccc}
\toprule
$\nu$ & Continuous & Integer & $\alpha=0.1$ & $\alpha=0.05$ & $\alpha=0.025$ & $\alpha=0.0125$\\
\midrule
0.40 & 1.000 & 1.150 & 0.944 (1.085) & 0.967 (1.113) & 0.983 (1.130) & 0.991 (1.140)\\
0.60 & 2.875 & 2.950 & 0.897 (0.920) & 0.943 (0.968) & 0.970 (0.996) & 0.985 (1.010)\\
0.70 & 4.750 & 4.750 & 0.852 (0.852) & 0.920 (0.920) & 0.958 (0.958) & 0.979 (0.979)\\
0.80 & 8.500 & 8.550 & 0.748 (0.752) & 0.853 (0.858) & 0.923 (0.928) & 0.960 (0.966)\\
\bottomrule
\end{tabular}

\end{table}

\begin{table}[!htbp]
\caption{Cell response at $\mu=0.5$, $M=2\cdot10^5$ and three-level amplitude $\alpha=0.2$. Rung $\ell$ (the cap-$\ell$ rule of \cref{thm:price}) puts mass $\nu_\ell$ at count $0$ and the rest at count $\ell$; levels 2 and 5 put mass $1/2$ at count $0$ and the rest at counts $2$ and $5$. Gap is $\Var_m(c)-\mu$; bound is the positive part of the minimum variance excess at the listed empty mass $m_0=\nu$. Simulated bias averages $150$ samples before TV; parentheses give the grouped error defined in \cref{app:experiments}, in units of the last digit. Copying is the uncapped baseline. The response and expansion are \eqref{eq:response-main} and \eqref{eq:expansion}.}
\label{tab:cell}
\centering\small
\begin{tabular}{lcccccc}
\toprule
Generator & $\nu$ & Gap & Bound & Sim.\ (s.e.) & Response & Expansion\\
\midrule
copy & 0 & 0 & 0 & 0.0002(1) & 0.0000 & 0.0000\\
rung $\ell{=}2$ & 0.25 & 0.25 & 0.25 & 0.0011(1) & 0.0013 & 0.0013\\
rung $\ell{=}3$ & 0.5 & 1.75 & 1.75 & 0.0088(4) & 0.0086 & 0.0088\\
rung $\ell{=}4$ & 0.625 & 3.25 & 3.25 & 0.0162(12) & 0.0157 & 0.0163\\
levels 2 and 5 & 0.5 & 2.75 & 1.75 & 0.0141(10) & 0.0135 & 0.0138\\
\bottomrule
\end{tabular}

\end{table}

\begin{table}[!htbp]
\caption{Cell model, full grid ($\mu=0.5$, $M=2\cdot10^5$): simulated bias ($\pm$ grouped error), closed form
\eqref{eq:closedform} and expansion \eqref{eq:expansion} on the two-level and three-level profiles.}
\label{tab:cell-full}
\centering\small
\begin{tabular}{llcccccc}
\toprule
generator & $\alpha$ & \multicolumn{3}{c}{two-level profile} & \multicolumn{3}{c}{three-level profile}\\
\cmidrule(lr){3-5}\cmidrule(lr){6-8}
 & & sim.\ ($\pm$ s.e.) & closed & expan. & sim.\ ($\pm$ s.e.) & closed & expan.\\
\midrule
copy & 0.1 & 0.0003 $\pm$ 0.0001 & 0.0000 & 0.0000 & 0.0001 $\pm$ 0.0001 & 0.0000 & 0.0000\\
 & 0.2 & 0.0002 $\pm$ 0.0001 & 0.0000 & 0.0000 & 0.0002 $\pm$ 0.0001 & 0.0000 & 0.0000\\
 & 0.4 & 0.0002 $\pm$ 0.0001 & 0.0000 & 0.0000 & 0.0001 $\pm$ 0.0001 & 0.0000 & 0.0000\\
novelty mixture $\nu{=}0.25$ & 0.1 & 0.0188 $\pm$ 0.0001 & 0.0188 & 0.0187 & 0.0094 $\pm$ 0.0001 & 0.0094 & 0.0094\\
 & 0.2 & 0.0375 $\pm$ 0.0000 & 0.0376 & 0.0375 & 0.0190 $\pm$ 0.0000 & 0.0189 & 0.0189\\
 & 0.4 & 0.0758 $\pm$ 0.0001 & 0.0758 & 0.0750 & 0.0384 $\pm$ 0.0000 & 0.0384 & 0.0381\\
rung $\ell{=}2$ & 0.1 & 0.0004 $\pm$ 0.0001 & 0.0002 & 0.0000 & 0.0001 $\pm$ 0.0001 & 0.0003 & 0.0003\\
 & 0.2 & 0.0012 $\pm$ 0.0002 & 0.0013 & 0.0000 & 0.0011 $\pm$ 0.0001 & 0.0013 & 0.0013\\
 & 0.4 & 0.0108 $\pm$ 0.0002 & 0.0108 & 0.0000 & 0.0071 $\pm$ 0.0001 & 0.0071 & 0.0050\\
rung $\ell{=}3$ & 0.1 & 0.0006 $\pm$ 0.0002 & 0.0005 & 0.0000 & 0.0024 $\pm$ 0.0003 & 0.0022 & 0.0022\\
 & 0.2 & 0.0043 $\pm$ 0.0004 & 0.0037 & 0.0000 & 0.0088 $\pm$ 0.0004 & 0.0086 & 0.0088\\
 & 0.4 & 0.0268 $\pm$ 0.0003 & 0.0264 & 0.0000 & 0.0314 $\pm$ 0.0005 & 0.0322 & 0.0350\\
rung $\ell{=}4$ & 0.1 & 0.0004 $\pm$ 0.0003 & 0.0005 & 0.0000 & 0.0041 $\pm$ 0.0006 & 0.0040 & 0.0041\\
 & 0.2 & 0.0038 $\pm$ 0.0006 & 0.0041 & 0.0000 & 0.0162 $\pm$ 0.0012 & 0.0157 & 0.0163\\
 & 0.4 & 0.0275 $\pm$ 0.0007 & 0.0273 & 0.0000 & 0.0573 $\pm$ 0.0008 & 0.0569 & 0.0650\\
levels 2 and 5 & 0.1 & 0.0006 $\pm$ 0.0004 & 0.0003 & 0.0000 & 0.0024 $\pm$ 0.0008 & 0.0034 & 0.0034\\
 & 0.2 & 0.0041 $\pm$ 0.0008 & 0.0021 & 0.0000 & 0.0141 $\pm$ 0.0010 & 0.0135 & 0.0138\\
 & 0.4 & 0.0151 $\pm$ 0.0009 & 0.0154 & 0.0000 & 0.0520 $\pm$ 0.0011 & 0.0507 & 0.0550\\
\bottomrule
\end{tabular}

\end{table}

\begin{table}[!htbp]
\caption{Numerical fixed-weight candidates: best two-profile objective found, the grid maximum for that candidate,
and reference formulas \eqref{eq:first} and \eqref{eq:second}. Here $\nu=m_0$; the second-order expression is also
evaluated beyond $\nu_\ell$ for comparison.}
\label{tab:optimum}
\centering\small
\begin{tabular}{lcccccc}
\toprule
cap & $\alpha$ & $m_0$ & two-profile estimate & profile-grid maximum & first-order term & polygon term\\
\midrule
$\le3$ & 0.1 & 0.25 & 0.00031 & 0.00032 & 0.00000 & 0.00031\\
 &  & 0.4 & 0.00136 & 0.00173 & 0.00000 & 0.00144\\
 &  & 0.5 & 0.00206 & 0.00264 & 0.00000 & 0.00219\\
 &  & 0.6 & 0.01529 & 0.01529 & 0.01500 & 0.00369\\
 &  & 0.7 & 0.03014 & 0.03014 & 0.03000 & 0.00594\\
 &  & 0.8 & 0.04504 & 0.04504 & 0.04500 & 0.01069\\
$\le3$ & 0.2 & 0.25 & 0.00128 & 0.00146 & 0.00000 & 0.00125\\
 &  & 0.4 & 0.00528 & 0.00642 & 0.00000 & 0.00575\\
 &  & 0.5 & 0.00790 & 0.00970 & 0.00000 & 0.00875\\
 &  & 0.6 & 0.03224 & 0.03224 & 0.03000 & 0.01475\\
 &  & 0.7 & 0.06112 & 0.06112 & 0.06000 & 0.02375\\
 &  & 0.8 & 0.09034 & 0.09034 & 0.09000 & 0.04275\\
$\le8$ & 0.1 & 0.25 & 0.00031 & 0.00038 & 0.00000 & 0.00031\\
 &  & 0.4 & 0.00136 & 0.00173 & 0.00000 & 0.00144\\
 &  & 0.5 & 0.00209 & 0.00269 & 0.00000 & 0.00219\\
 &  & 0.6 & 0.00331 & 0.00428 & 0.00000 & 0.00369\\
 &  & 0.7 & 0.00506 & 0.00662 & 0.00000 & 0.00594\\
 &  & 0.8 & 0.00799 & 0.01067 & 0.00000 & 0.01069\\
$\le8$ & 0.2 & 0.25 & 0.00128 & 0.00146 & 0.00000 & 0.00125\\
 &  & 0.4 & 0.00528 & 0.00642 & 0.00000 & 0.00575\\
 &  & 0.5 & 0.00790 & 0.00970 & 0.00000 & 0.00875\\
 &  & 0.6 & 0.01218 & 0.01523 & 0.00000 & 0.01475\\
 &  & 0.7 & 0.01766 & 0.02254 & 0.00000 & 0.02375\\
 &  & 0.8 & 0.02530 & 0.03337 & 0.00000 & 0.04275\\
\bottomrule
\end{tabular}

\end{table}

\begin{table}[!htbp]
\caption{Finite-$M$ check of the second-order term ($M=2000$, $n=200$, three-level profile): measured bias against the
expansion \eqref{eq:expansion} evaluated at the measured multiplicity law, its pure second-order part
$\Gamma_m\alpha^2/8$, and its first-order part alone.}
\label{tab:ladder3}
\centering\small
\begin{tabular}{lcccccccc}
\toprule
generator & $\nu$ & $\delta$ & $\Gamma_m$ & $\alpha$ & measured ($\pm$ s.e.) & expansion \eqref{eq:expansion} & $\Gamma_m\alpha^2/8$ & first order only\\
\midrule
copy & 0.000 & -0.000 & -0.001 & 0.2 & 0.0023 $\pm$ 0.0009 & 0.0000 & -0.0000 & 0.0000\\
copy & 0.000 & -0.000 & -0.001 & 0.4 & 0.0016 $\pm$ 0.0009 & 0.0000 & -0.0000 & 0.0000\\
novelty mixture 0.5 & 0.499 & -0.548 & 0.006 & 0.2 & 0.0277 $\pm$ 0.0009 & 0.0274 & 0.0000 & 0.0274\\
novelty mixture 0.5 & 0.499 & -0.548 & 0.006 & 0.4 & 0.0565 $\pm$ 0.0009 & 0.0549 & 0.0001 & 0.0548\\
ladder 0.3 & 0.301 & 0.135 & 1.392 & 0.2 & 0.0103 $\pm$ 0.0009 & 0.0102 & 0.0070 & 0.0067\\
ladder 0.3 & 0.301 & 0.135 & 1.392 & 0.4 & 0.0256 $\pm$ 0.0009 & 0.0278 & 0.0278 & 0.0135\\
ladder 0.45 & 0.451 & -0.004 & 1.441 & 0.2 & 0.0063 $\pm$ 0.0009 & 0.0072 & 0.0072 & 0.0002\\
ladder 0.45 & 0.451 & -0.004 & 1.441 & 0.4 & 0.0280 $\pm$ 0.0009 & 0.0288 & 0.0288 & 0.0004\\
ladder 0.55 & 0.552 & -0.005 & 1.643 & 0.2 & 0.0077 $\pm$ 0.0009 & 0.0082 & 0.0082 & 0.0003\\
ladder 0.55 & 0.552 & -0.005 & 1.643 & 0.4 & 0.0329 $\pm$ 0.0009 & 0.0329 & 0.0329 & 0.0005\\
\bottomrule
\end{tabular}

\end{table}

\begin{table}[!htbp]
\caption{Algorithm~\ref{alg:matching} with its uniform-novelty adjustment ($\mu=0.5$, $\ell=3$, $M=2\cdot10^5$): padding $\xi$, leading term of
\cref{thm:price}, simulated bias (grouped error in units of the last digit) and closed form on the three-level and two-level
profiles, and the least limiting novelty over the profile grid with its simulated value at that profile.}
\label{tab:matching}
\centering\small
\setlength{\tabcolsep}{4pt}
\begin{tabular}{llcccccccc}
\toprule
$\nu$ & $\alpha$ & $\xi$ & leading & \multicolumn{2}{c}{three-level profile} & \multicolumn{2}{c}{two-level profile} & \multicolumn{2}{c}{least novelty}\\
\cmidrule(lr){5-6}\cmidrule(lr){7-8}\cmidrule(lr){9-10}
 & & & term & sim.\ (s.e.) & closed & sim.\ (s.e.) & closed & limit & sim.\ (s.e.)\\
\midrule
$1/8$ & 0.1 & 0.0022 & 0.00000 & 0.00028(9) & 0.00012 & 0.00025(10) & 0.00024 & 0.1270 & 0.1269(1)\\
$1/8$ & 0.2 & 0.0022 & 0.00000 & 0.00069(11) & 0.00047 & 0.00113(20) & 0.00093 & 0.1270 & 0.1269(1)\\
$0.4$ & 0.1 & 0.0052 & 0.00144 & 0.00126(22) & 0.00143 & 0.00060(15) & 0.00074 & 0.4013 & 0.4016(2)\\
$0.4$ & 0.2 & 0.0140 & 0.00575 & 0.00565(21) & 0.00561 & 0.00495(31) & 0.00479 & 0.4014 & 0.4015(2)\\
$0.7$ & 0.1 & 0.0126 & 0.03000 & 0.01603(21) & 0.01604 & 0.03056(16) & 0.03071 & 0.7007 & 0.7003(4)\\
$0.7$ & 0.2 & 0.0422 & 0.06000 & 0.03471(16) & 0.03495 & 0.06490(19) & 0.06480 & 0.7007 & 0.7004(3)\\
\bottomrule
\end{tabular}

\end{table}

\clearpage
\section{Proofs for the Price of Privacy}
\label{app:privacy}

Throughout this appendix the sample size $n$ is fixed and two samples are \emph{neighbors} if they differ in one observation. A generator is $\varepsilon$-private if $q_S(E)\le e^{\varepsilon}q_{S'}(E)$ for all neighbors $S,S'$ and all measurable $E$. As in \cref{app:cell-setting}, $u_k=p_0(\cdot\mid B_k)$ and $c_k$ is the count of cell $B_k$; the class $\Pc_\infty$ consists of the laws $\sum_kp(B_k)\,u_k$. \Cref{app:privacy-local} proves \cref{thm:privacy}(a) with the tools of \cref{app:cell}. \Cref{app:privacy-lower,app:privacy-rule,app:privacy-proof} prove \cref{thm:privacy}(b) and use nothing from the other appendices.

\subsection{The Local Class}
\label{app:privacy-local}

\begin{lemma}[Privacy caps the mean count]
\label{lem:dp-mean}
Let $Q$ be $\varepsilon$-private and let $p$ be any law on $\X$. Then
\[
\E_p\,c(Y)\ \le\ e^{\varepsilon}n\sum_kp(B_k)\,\qbar_p(B_k)\ \le\ e^{\varepsilon}n\max_kp(B_k).
\]
\end{lemma}

\begin{proof}
$c(Y)=\sum_i\ind\{X_i\in B(Y)\}$. Fix $i$, let $X_i'\sim p$ be independent of $(S,Y)$ and let $S^{(i)}$ be $S$ with $X_i$ replaced by $X_i'$. Then $q_S(B_k)\le e^{\varepsilon}q_{S^{(i)}}(B_k)$ for every cell, so
\[
\Prob\{X_i\in B(Y)\}=\E\sum_k\ind\{X_i\in B_k\}\,q_S(B_k)\le e^{\varepsilon}\,\E\sum_k\ind\{X_i\in B_k\}\,q_{S^{(i)}}(B_k)=e^{\varepsilon}\sum_kp(B_k)\,\qbar_p(B_k),
\]
because $X_i$ is independent of $S^{(i)}$, which has law $p^n$. Sum over $i$.
\end{proof}

For count weights the same cap is visible in the reference law \eqref{eq:reference}: since $c\,\pi_c(\mu)=\mu\,\pi_{c-1}(\mu)$, $\E_mc=\mu\sum_cw(c+1)\pi_c(\mu)/\sum_cw(c)\pi_c(\mu)\le\mu e^{\varepsilon}$ whenever $w(c+1)\le e^{\varepsilon}w(c)$.

\paragraph{Proof of \cref{thm:privacy}(a).}
Write $\Delta_\varepsilon:=1+\mu-\mu e^{\varepsilon}$; constants $C$ depend only on $\mu$ and $\varepsilon$.

\emph{Lower bound.} Only $\Delta_\varepsilon>0$ needs proof. Let $Q$ be $\varepsilon$-private, put $\ell:=\lceil\log M\rceil$, and let $Q'$ agree with $Q$ on $\{\max_kc_k\le\ell\}$ and follow the cap convention on the complement. By the truncation bound \eqref{eq:trunc}, $\beta(Q;\Pc_\alpha)\ge\beta(Q';\Pc_\alpha)-e_\ell$. Use the cell family with the two-level prior $\Pi_2$, and the amplitude $\alpha'$ and the set $\mathcal G$ of the proof of \cref{thm:price}. For $\alpha\le\alpha_0(\mu,\ell)$ and $M\ge16$, \cref{prop:bump} applied to $Q'$ with cap $\ell$ and $\nu=0$ gives
\[
\beta(Q';\Pc_\alpha)\ \ge\ \tfrac{\alpha'}2\,|\delta|-E_1'-2/M^2,\qquad\delta=\E_{\rm out}c^*-(1+\mu),
\]
where $c^*$ is the count of the output cell of $Q'$ and $E_1'\le C(\alpha^3\ell^3+\alpha^2M^{-1/2}+\alpha/M+\zeta_M)$. On $\{\max_kc_k\le\ell\}$ the outputs of $Q$ and $Q'$ have the same law, and $c^*\le\ell$ always, so $\E_{\rm out}c^*\le\E\,c(Y)+\ell\,\Prob(\max_kc_k>\ell)$, where $Y\sim q_S$ and the probabilities are under the prior. Each $p_\sigma$ gives every cell mass at most $(1+\alpha)/M$ if $\sigma\in\mathcal G$ and at most $3/M$ in general, and $\Prob(\mathcal G^c)\le2/M^2$. \Cref{lem:dp-mean} and the union--Chernoff bound for cell masses at most $3/M$ therefore give
\[
\E_{\rm out}c^*\ \le\ e^{\varepsilon}\mu(1+\alpha)+6e^{\varepsilon}\mu/M^2+\ell\,M\bigl[3e\mu/(\ell+1)\bigr]^{\ell+1}.
\]
The last term and $e_\ell$ are smaller than every power of $M$. Hence $|\delta|\ge\Delta_\varepsilon-\mu e^{\varepsilon}\alpha-CM^{-2}$, and with $\alpha'\ge\alpha(1-2\eta_M)$, uniformly over $\varepsilon$-private $Q$,
\[
\beta(Q;\Pc_\alpha)\ \ge\ \tfrac\alpha2\,\Delta_\varepsilon-C\bigl(\alpha^2+\alpha^3(\log M)^3+\alpha\sqrt{\log M/M}+M^{-2}\bigr).
\]
The remainder is $o(\alpha)$ when $\alpha(\log M)^{3/2}\to0$ and $\alpha M^2\to\infty$, in particular in the limit of \cref{cor:nocap}.

\emph{Upper bound.} Let $\varsigma_M:=2(e^{\varepsilon}-1)M^{-3/4}$ and $\varepsilon_a:=\min\{\varepsilon-\varsigma_M,\log(1+1/\mu)\}$, which is positive for large $M$. With $\ell_\varepsilon:=\lceil\log M/(4\varepsilon_a)\rceil$, take the count weights
\[
w(c):=e^{\varepsilon_a\min(c,\ell_\varepsilon)},\qquad1\le w\le\bar w:=e^{\varepsilon_a\ell_\varepsilon}\le e^{\varepsilon_a}M^{1/4}.
\]
The rule selects $B_k$ with probability $w(c_k)/D$, $D:=\sum_jw(c_j)\ge M$, and then draws from $u_k$.
\emph{Privacy.} Let $S'$ be a neighbor of $S$. If the changed observation stays in its cell, nothing changes. Otherwise one count falls by one and another rises by one. Each weight changes by a factor in $[e^{-\varepsilon_a},e^{\varepsilon_a}]$, and $D$ decreases by at most $\bar w(1-e^{-\varepsilon_a})$, so the ratio of the old to the new normalizer is at most $1/(1-\bar w(1-e^{-\varepsilon_a})/M)\le1/(1-\varsigma_M/2)\le e^{\varsigma_M}$ once $\varsigma_M\le1$. Hence $q_{S'}(B_k)\le e^{\varepsilon_a+\varsigma_M}q_S(B_k)\le e^{\varepsilon}q_S(B_k)$ for every cell. Within cells both laws are $u_k$, so the rule is $\varepsilon$-private.
\emph{Bias.} By \cref{lem:uniform} at fixed $n$, with $g_0\ge1$ because $w\ge1$, the bias at any $p\in\Pc_\alpha$ differs from the response functional of the reference law $m_c\propto w(c)\,\Prob(\mathrm{Bin}(n,1/M)=c)$ by at most $\bar w\sqrt{2n}/(2M)\le e^{\varepsilon_a}\sqrt{\mu/2}\,M^{-1/4}$. For the untruncated weights $e^{\varepsilon_ac}$ the binomial theorem gives
\[
\Psi^{n,M}_m(\lambda)=\Bigl(\frac{1+\lambda b}{1+b}\Bigr)^n,\qquad b:=\frac{e^{\varepsilon_a}-1}M .
\]
Truncation at $\ell_\varepsilon$ changes $\E_{\mathrm{Bin}(n,\lambda/M)}w$ by at most $\sum_{c>L}(2\mu e^{\varepsilon_a})^c/c!$ for $\lambda\le2$, because $\Prob(\mathrm{Bin}(n,\lambda/M)=c)\le(\mu\lambda)^c/c!$; as $\ell_\varepsilon\ge\log M/(4\varepsilon_a)$ this is smaller than every power of $M$, and so is the resulting change of $\Psi^{n,M}_m$ on $[1-\alpha,1+\alpha]$. With $x:=\lambda-1$ and $\theta:=nb/(1+b)\le\mu(e^{\varepsilon_a}-1)\le1$,
$\Psi^{n,M}_m(\lambda)=e^{\theta x}(1+O(\alpha^2/M))$, and $\E_Fx=0$ gives $\E_F\Psi^{n,M}_m=1+O(\alpha^2)$. Therefore
\[
\tfrac12\,\E_F\Bigl|\frac{\Psi^{n,M}_m(\lambda)}{\E_F\Psi^{n,M}_m}-\lambda\Bigr|\ \le\ \tfrac12(1-\theta)\,\E_F|x|+C\alpha^2\ \le\ \tfrac\alpha2(1-\theta)+C\alpha^2 .
\]
Finally $1-\theta\le1+\mu-\mu e^{\varepsilon_a}+\mu(e^{\varepsilon}-1)^2/M$, and $1+\mu-\mu e^{\varepsilon_a}\le[\Delta_\varepsilon]_++\mu e^{\varepsilon}\varsigma_M$ in both cases of the definition of $\varepsilon_a$. The bias of the rule over $\Pc_\alpha$ is thus at most $\frac\alpha2[\Delta_\varepsilon]_++C(\alpha^2+M^{-1/4})$, which is $\frac\alpha2[\Delta_\varepsilon]_++o(\alpha)$ when $M\alpha^4\to\infty$. \qed

\subsection{A Lower Bound at Every Sample Size}
\label{app:privacy-lower}

\begin{lemma}[Shifting mass]
\label{lem:dp-shift}
Let $p'\in\Pc_\infty$ with $p'(B_1)>0$, let $j\ne1$ and $0\le\tau\le p'(B_1)$, and put $p:=p'+\tau(u_j-u_1)$. For every $\varepsilon$-private generator and every measurable $E$,
\[
\qbar_p(E)\ \le\ \Bigl(1+\frac{\tau\,(e^{\varepsilon}-1)}{p'(B_1)}\Bigr)^{n}\,\qbar_{p'}(E).
\]
\end{lemma}

\begin{proof}
Let $S'=(X_1',\dots,X_n')\sim p'^n$. Independently for each $i$: if $X_i'\in B_1$, let $X_i$ be a fresh draw from $u_j$ with probability $\tau/p'(B_1)$ and $X_i=X_i'$ otherwise; if $X_i'\notin B_1$, let $X_i=X_i'$. Since $p'$ restricted to $B_1$ is $p'(B_1)\,u_1$, the $X_i$ are i.i.d.\ with law $p$. Given $S'$, the number $K$ of changed observations is binomial with parameters $c_1(S')\le n$ and $\tau/p'(B_1)$. Privacy along a chain of $K$ single replacements gives $q_S(E)\le e^{\varepsilon K}q_{S'}(E)$, and $\E[e^{\varepsilon K}\mid S']=(1+\tau(e^{\varepsilon}-1)/p'(B_1))^{c_1(S')}$. Take the conditional expectation given $S'$, then the expectation.
\end{proof}

\begin{proposition}[Lower bound at every sample size]
\label{prop:dp-lower}
Let $M\ge2$ and let $Q$ be $\varepsilon$-private with $\beta:=\beta(Q;\Pc_\infty)$. For every integer $1\le a\le M-1$ and every $\tau\in(0,1/a)$,
\begin{equation}
\label{eq:dp-lower}
a\tau-\beta\ \le\ \frac{a}{M-a}\,\Omega\,\beta,\qquad\Omega:=\Bigl(1+\frac{\tau\,(e^{\varepsilon}-1)}{1-(a-1)\tau}\Bigr)^{n}.
\end{equation}
In particular $\beta>0$, and for every $r\in(1,1/\beta)$,
\begin{equation}
\label{eq:dp-lower-n}
n\,\beta\,(e^{\varepsilon}-1)\ \ge\ \frac{a\,(1-r\beta)}{r}\,\log\frac{(r-1)(M-a)}{a}.
\end{equation}
\end{proposition}

\begin{proof}
For $A\subseteq\{2,\dots,M\}$ with $|A|\le a$ let $p_A:=(1-|A|\tau)\,u_1+\tau\sum_{k\in A}u_k\in\Pc_\infty$ and $\X_A:=\bigcup_{k\in A}B_k$. Let $|A|=a$, $j\in A$ and $A'=A\setminus\{j\}$. Then $p_A=p_{A'}+\tau(u_j-u_1)$ and $p_{A'}(B_1)=1-(a-1)\tau$, so \cref{lem:dp-shift} with $E=B_j$ gives $\qbar_{p_A}(B_j)\le\Omega\,\qbar_{p_{A'}}(B_j)$. Sum over $j\in A$ and over all $A$ of size $a$. Each pair $(A',j)$ with $|A'|=a-1$ and $j\in\{2,\dots,M\}\setminus A'$ arises exactly once, so
\[
\sum_{|A|=a}\qbar_{p_A}(\X_A)\ \le\ \Omega\sum_{|A'|=a-1}\qbar_{p_{A'}}\bigl(\X\setminus(B_1\cup\X_{A'})\bigr).
\]
Because $\TV(\qbar_p,p)\le\beta$ on $\Pc_\infty$, each term on the left is at least $p_A(\X_A)-\beta=a\tau-\beta$, and each term on the right is at most $\beta$, since $p_{A'}$ gives that set no mass. There are $\binom{M-1}{a}$ terms on the left and $\binom{M-1}{a-1}$ on the right, and $\binom{M-1}{a-1}/\binom{M-1}{a}=a/(M-a)$. This is \eqref{eq:dp-lower}, and $\beta=0$ would contradict it.

For \eqref{eq:dp-lower-n} take $\tau=r\beta/a$: then \eqref{eq:dp-lower} reads $(r-1)(M-a)/a\le\Omega$, and $\log\Omega\le n\tau(e^{\varepsilon}-1)/(1-r\beta)$ because $(a-1)\tau\le r\beta$.
\end{proof}

\subsection{The Balancing Rule}
\label{app:privacy-rule}

A rule with positive cell weights $w_1,\dots,w_M$ selects $B_k$ with probability $w_k/D$, $D:=\sum_kw_k$, and then draws from $u_k$. Let $\hat p_S:=\sum_k(c_k/n)\,u_k$ be the law that copies the cell of a uniformly chosen observation.

\begin{lemma}[Comparison with the empirical cell frequencies]
\label{lem:dp-compare}
Let $R_+:=\sum_k(w_k-c_k)_+$ and $R_-:=\sum_k(c_k-w_k)_+$ be the total excess and the total shortfall of the weights, so that $D=n+R_+-R_-$. The output law $q$ of the rule satisfies $\TV(q,\hat p_S)\le\max(R_+,R_-)/D$.
\end{lemma}

\begin{proof}
With $r_k:=w_k-c_k$ we have $w_k/D-c_k/n=\bigl(nr_k-c_k(R_+-R_-)\bigr)/(nD)$, so
$\sum_k|w_k/D-c_k/n|\le\bigl(n(R_++R_-)+n|R_+-R_-|\bigr)/(nD)=2\max(R_+,R_-)/D$.
\end{proof}

For $p\in\Pc_\infty$ we have $\E_S\hat p_S=p$, so convexity of the total variation distance gives
\begin{equation}
\label{eq:dp-jensen}
\TV(\qbar_p,p)\ \le\ \E_S\TV(q_S,\hat p_S).
\end{equation}

Fix $\varepsilon'>0$. For a level $d\ge0$ and real $c\ge0$ define the \emph{smoothed-copy weight}
\[
w_d(c):=\frac{e^{\varepsilon'c-1-d}}{\varepsilon'}\quad\Bigl(c\le\frac{1+d}{\varepsilon'}\Bigr),\qquad w_d(c):=c-\frac d{\varepsilon'}\quad\Bigl(c\ge\frac{1+d}{\varepsilon'}\Bigr).
\]

\begin{lemma}[Properties of the weights]
\label{lem:dp-weights}
\begin{enumerate}
\item[(i)] $w_d$ is continuously differentiable and increasing in $c$, with $\partial_cw_d\le1$ and $\partial_c\log w_d\le\varepsilon'$. Hence $0\le w_d(c+1)-w_d(c)\le1$ and $w_d(c+1)\le e^{\varepsilon'}w_d(c)$.
\item[(ii)] $-d/\varepsilon'\le w_d(c)-c\le e^{-1-d}/\varepsilon'$ for all $c\ge0$; in particular $w_0(c)\ge c$.
\item[(iii)] For fixed $c$, $d\mapsto w_d(c)$ is continuously differentiable and decreasing, with $-\partial_dw_d(c)\ge e^{-1-d}/\varepsilon'$ and $|\partial_d\log w_d(c)|\le1$.
\end{enumerate}
\end{lemma}

\begin{proof}
Write $t:=\varepsilon'c$. (i) For $t\le1+d$, $\partial_cw_d=e^{t-1-d}\le1$ and $\partial_c\log w_d=\varepsilon'$; for $t\ge1+d$, $\partial_cw_d=1$ and $\partial_c\log w_d=\varepsilon'/(t-d)\le\varepsilon'$. The two branches agree to first order at $t=1+d$.
(ii) The quantity $\varepsilon'(w_d(c)-c)$ equals $e^{t-1-d}-t$ for $t\le1+d$, which decreases from $e^{-1-d}$ to $-d$, and equals $-d$ beyond.
(iii) $\varepsilon'\partial_dw_d$ equals $-e^{t-1-d}\in[-1,-e^{-1-d}]$ on the first branch and $-1$ on the second, and is continuous at $t=1+d$; $\partial_d\log w_d$ equals $-1$, respectively $-1/(t-d)\in[-1,0)$.
\end{proof}

For a sample $S$ with counts $c_k$ let $D_S(d):=\sum_kw_d(c_k)$. By \cref{lem:dp-weights}, $D_S$ is continuous and strictly decreasing in $d$, and $D_S(0)\ge n$. Define the level
\[
\hat d(S):=1\ \text{ if }D_S(1)\ge n,\qquad\text{and otherwise }\hat d(S):=\text{the root of }D_S(d)=n\text{ in }[0,1).
\]
The \emph{balancing rule} selects $B_k$ with probability $w_{\hat d(S)}(c_k)/D_S(\hat d(S))$ and then draws from $u_k$. Its normalizer is $D_S(\hat d(S))=\max\{n,D_S(1)\}$.

\begin{proposition}[The balancing rule]
\label{prop:dp-rule}
Let $\varepsilon'>0$, $M\ge2$ and $n\ge2$. The balancing rule is $\varepsilon$-private with
\[
\varepsilon=\varepsilon'\Bigl(1+\frac{e^{2}}{M}\Bigr)+\log\frac{n}{n-1},
\]
and $\TV(q_S,\hat p_S)\le C_\star M/(\varepsilon'n)$ on \emph{every} sample $S$. Consequently its bias over $\Pc_\infty$ is at most $C_\star/(\varepsilon'\mu)$.
\end{proposition}

\begin{proof}
\emph{Accuracy.} Write $d=\hat d(S)$ and apply \cref{lem:dp-compare} with $w_k=w_d(c_k)$. Let $s$ be the fraction of cells with $w_k>c_k$, the overweighted cells of \cref{sec:privacy}. By \cref{lem:dp-weights}(ii),
\[
R_+\le\frac M{\varepsilon'}\,s\,e^{-1-d},\qquad R_-\le\frac M{\varepsilon'}\,(1-s)\,d .
\]
If $d<1$, then $D=n$, that is $R_+=R_-$, and
\[
\max(R_+,R_-)=\min(R_+,R_-)\le\frac M{\varepsilon'}\max_{s\in[0,1]}\min\bigl\{s\,e^{-1-d},(1-s)\,d\bigr\}=\frac M{\varepsilon'}\,\frac{d\,e^{-1-d}}{d+e^{-1-d}}\le\frac{C_\star M}{\varepsilon'},
\]
so \cref{lem:dp-compare} gives the claim with $D=n$. If $d=1$, then $D\ge n$, that is $R_+\ge R_-$, and $\max(R_+,R_-)/D\le R_+/n\le Me^{-2}/(\varepsilon'n)$, where $e^{-2}<C_\star$. The bound on the bias follows from \eqref{eq:dp-jensen}.

\emph{Stability of the level.} Let $S,S'$ be neighbors. If the changed observation stays in its cell, the counts and the output law do not change. Otherwise one count falls by one and another rises by one, so $|D_S(d)-D_{S'}(d)|\le1$ for every $d$ by \cref{lem:dp-weights}(i), and $\partial_dD_S(d)\le-Me^{-1-d}/\varepsilon'\le-M/(e^{2}\varepsilon')$ on $[0,1]$ by (iii). Suppose $\hat d(S)<\hat d(S')$. Then $D_S(\hat d(S))=n$ and $D_{S'}(\hat d(S'))\ge n$, so
\[
n\le D_{S'}(\hat d(S'))\le D_S(\hat d(S'))+1\le n-\frac{M}{e^{2}\varepsilon'}\bigl(\hat d(S')-\hat d(S)\bigr)+1 ,
\]
that is, $|\hat d(S)-\hat d(S')|\le e^{2}\varepsilon'/M$; the other case is symmetric.

\emph{Privacy.} Let $d=\hat d(S)$ and $d'=\hat d(S')$, with counts $c_k$ and $c_k'$. By \cref{lem:dp-weights}(iii) and (i),
\[
\frac{w_{d'}(c_k')}{w_d(c_k)}=\frac{w_{d'}(c_k')}{w_d(c_k')}\cdot\frac{w_d(c_k')}{w_d(c_k)}\le e^{|d'-d|}\,e^{\varepsilon'}\le e^{\varepsilon'(1+e^{2}/M)}.
\]
The normalizers $\max\{n,D_S(1)\}$ and $\max\{n,D_{S'}(1)\}$ differ by at most $1$ and are at least $n$, so their ratio is at most $n/(n-1)$. Hence $q_{S'}(B_k)\le e^{\varepsilon}q_S(B_k)$ for every cell and, since both laws are $u_k$ within cells, for every measurable set.
\end{proof}

\subsection{The Constant and the Proof of Part (b)}
\label{app:privacy-proof}

\begin{lemma}[The constant]
\label{lem:dp-constant}
Let $d_\star\approx\privDstar$ solve $d_\star e^{(1+d_\star)/2}=1$. Then
\[
C_\star=\max_{d>0}\frac{d\,e^{-1-d}}{d+e^{-1-d}}=\frac{d_\star^2}{1+d_\star}=\sup_{s\in(0,1),\ r>1}\frac{1-s}r\log\frac{(r-1)\,s}{1-s}\approx\privCstar,
\]
and the supremum is attained at $s_\star:=1/(1+d_\star)\approx\privSstar$ and $r_\star:=1+1/d_\star\approx\privRstar$.
\end{lemma}

\begin{proof}
The function $f(d):=d\,e^{-1-d}/(d+e^{-1-d})=d/(1+d\,e^{1+d})$ has $f'(d)=(1-d^2e^{1+d})/(1+d\,e^{1+d})^2$, so its maximum is at $d_\star$, where $d_\star e^{1+d_\star}=1/d_\star$ and $f(d_\star)=d_\star^2/(1+d_\star)$. For the supremum put $x:=\log\frac{(r-1)s}{1-s}$, so that $r=1+\frac{1-s}{s}e^{x}$ and the function equals $s(1-s)x/(s+(1-s)e^{x})$; only $x>0$ matters. For fixed $x$ its maximum over $s$ is $x/(1+e^{x/2})^2$, at $1-s=1/(1+e^{x/2})$. Maximizing over $x$ gives $(x-1)e^{x/2}=1$, that is $x=1+d_\star$, and the value $(x-1)^2/x$. At this point $e^{x/2}=1/d_\star$, so $s=1/(1+d_\star)$ and $r=1+1/d_\star$.
\end{proof}

\paragraph{Proof of \cref{thm:privacy}(b).}
\emph{Upper bound.} Since $n\varepsilon=M\mu\varepsilon\to\infty$, for $n\ge2$ eventually $\varepsilon':=(\varepsilon-\log\frac n{n-1})/(1+e^{2}/M)>0$ and $\varepsilon'/\varepsilon\to1$. \Cref{prop:dp-rule} then gives an $\varepsilon$-private rule whose bias over $\Pc_\infty$ is at most $C_\star/(\varepsilon'\mu)=C_\star(1+o(1))/(\mu\varepsilon)$ and whose output law is within that distance of $\hat p_S$ on every sample. If $n=1$, then $\varepsilon/M\to\infty$, and the count weights $c+1/(e^{\varepsilon}-1)$ are $\varepsilon$-private with bias at most $M/(e^{\varepsilon}-1)=o(M/\varepsilon)$ by \cref{lem:dp-compare}.

\emph{Lower bound.} Let $Q$ be $\varepsilon$-private with $\beta:=\beta(Q;\Pc_\infty)$ at most $(1+1/M)$ times the infimum; by the upper bound, $\beta\to0$. Fix $s\in(0,1)$ and $r>1$ and use \eqref{eq:dp-lower-n} with $a=\lceil(1-s)(M-1)\rceil$, so that a fraction $s$ of the light cells stays empty. As $a/M\to1-s$, $(M-a)/a\to s/(1-s)$ and $r\beta\to0$,
\[
\liminf\ \mu\,(e^{\varepsilon}-1)\,\beta\ \ge\ \frac{1-s}r\log\frac{(r-1)\,s}{1-s}.
\]
Take the supremum over $s$ and $r$ and use \cref{lem:dp-constant}. \qed

\begin{remark}[Relation to earlier bounds and rules]
\label{rem:dp-prior}
The family $p_A$ is that of \citet{raskhodnikova2021sampling}: one heavy cell and an unknown set of light cells. There the set is half of the light cells and its mass a fixed multiple of the bias. Their Lemma~4.4 passes through Poisson sample sizes and count-based samplers; their Theorem~4.10 extends the order to all private samplers at fixed $n$ without an explicit constant; constants are not optimized. Here the size and the mass of the set are free, the coupling of \cref{lem:dp-shift} replaces the count reduction, and \eqref{eq:dp-lower} holds for every generator at every $n$. The extremal set contains a fraction $1-s_\star$ of the light cells with total mass $r_\star\beta$. Where the bound binds, its cells have mean count $(1+d_\star)/(e^{\varepsilon}-1)$, which for small $\varepsilon$ is the count at which the weight $w_{d_\star}$ changes from exponential to linear; the fraction $s_\star$ is also extremal in the proof of \cref{prop:dp-rule}. The lower bound sharpens this argument, and the balancing rule matches it. The published rules \citep{cheu2025multisampling,tasnim2025reveal} mix a copied observation with a uniform cell. With the mixing probability of \citet{tasnim2025reveal} they are the count weights $c+1/(e^{\varepsilon}-1)$. These weights are $\varepsilon$-private: between neighbors each changes by at most the factor $1+(e^{\varepsilon}-1)=e^{\varepsilon}$, and their sum $n+M/(e^{\varepsilon}-1)$ does not change. \Cref{lem:dp-compare} gives $\TV(q_S,\hat p_S)\le M/((e^{\varepsilon}-1)n)$ on every sample, so by \eqref{eq:dp-jensen} their bias over $\Pc_\infty$ is at most $1/(\mu(e^{\varepsilon}-1))$. This is the constant $1$ in place of $C_\star$ as $\varepsilon\to0$, and it is below the upper bound of \cref{thm:privacy}(b) once $\varepsilon/(e^{\varepsilon}-1)<C_\star$, which holds for $\varepsilon>3.03$. \citet{tasnim2025reveal} also choose the mixing probability from the data (DS-ROO), with privacy proved and utility compared empirically. A fixed level $d$ without balancing gives $\TV(q_S,\hat p_S)\le M\max\{d,e^{-1-d}\}/(\varepsilon'n-Md)$, with least constant $W_0(1/e)\approx\privFixedLevel$, where $W_0$ is the principal branch of the Lambert function.
\end{remark}

\begin{remark}[Approximate privacy]
\label{rem:dp-approx}
Suppose only that $q_S(E)\le e^{\varepsilon}q_{S'}(E)+\delta_{\rm DP}$ for neighbors. A chain of $K$ replacements then adds at most $\delta_{\rm DP}(e^{\varepsilon K}-1)/(e^{\varepsilon}-1)$, so \cref{lem:dp-shift} holds with the additional term $\delta_{\rm DP}(\Omega-1)/(e^{\varepsilon}-1)$ and \eqref{eq:dp-lower} with the additional term $a\delta_{\rm DP}(\Omega-1)/(e^{\varepsilon}-1)$ on the right. With $\tau=r\beta/a$, the ratio $a/(M-a)$ in \eqref{eq:dp-lower-n} becomes $a/(M-a)+a\delta_{\rm DP}/(\beta(e^{\varepsilon}-1))$. The lower bound of \cref{thm:privacy}(b) therefore holds for such generators whenever $\delta_{\rm DP} M/(\beta(e^{\varepsilon}-1))\to0$; for biases of the order in the theorem this is the condition $n\delta_{\rm DP}\to0$. The balancing rule is unchanged.
\end{remark}

\subsection{Numerical Checks}
\label{app:privacy-checks}

\paragraph{The rule and the lower bound.}
Every number below is read from the output of the accompanying code. On \privEnumCases\ small instances ($n\le\privEnumMaxN$, $M\le\privEnumMaxM$) all samples and all neighbors were enumerated: the largest $|\log(q_{S'}(B_k)/q_S(B_k))|$ of the balancing rule lies between $\privEnumRatioMin$ and $\privEnumRatioMax$ of the level in \cref{prop:dp-rule}, whose overhead $e^{2}\varepsilon'/M$ is visible for such small $M$; on random neighboring pairs at $M\le\privRandMaxM$ it is at most $\privRandRatioMax$ of that level. On three of these instances the exact average output laws of the balancing rule and of the published weights $c+1/(e^{\varepsilon}-1)$ were computed over the whole family $\{p_A\}$, for every $a$ and four values of $\tau$; the largest bias always exceeds the bound $a\tau/(1+a\Omega/(M-a))$ that \eqref{eq:dp-lower} gives at each rule's own privacy level (smallest margin: $\privSmallBias$ against $\privSmallBound$). A linear program over all $\varepsilon$-private generators computes the least bias attainable on the laws $p_A$ with $|A|\in\{a-1,a\}$, the only ones used in the proof of \cref{prop:dp-lower}: in all $\privLpLowerCases$ cases with $n\le\privLpLowerMaxN$ and $M\le\privLpLowerMaxM$ it is at least that bound, with equality up to rounding in $\privLpLowerTight$ cases, all with $a=1$. A randomized search over samples for the largest value of $\TV(q_S,\hat p_S)\,\varepsilon'n/M$ did not exceed its value at the extremal configuration of \cref{rem:dp-prior}, which is $\privSearchMax$, just below $C_\star\approx\privCstarSix$. The lemmas were also checked directly: \cref{lem:dp-weights} on a grid, \cref{lem:dp-compare} on $\privCompareDraws$ random weight vectors, and \cref{lem:dp-shift} exactly on the three instances.

\begin{table}[!htbp]
\caption{Private sampling on $M$ cells: largest simulated bias over six laws at the sample size $n$ at which \cref{prop:dp-rule} guarantees bias $\beta_0$, with the lower bound \eqref{eq:dp-lower}.}
\label{tab:privacy-acc}
\centering\small
\setlength{\tabcolsep}{4pt}
\begin{tabular}[t]{rrrcccc}
\toprule
$M$ & $\varepsilon$ & $n$ & $\beta_0$ & rule & published & lower bound\\
\midrule
400 & 0.1 & 12{,}592 & 0.05 & 0.0490 & 0.2314 & 0.0412\\
400 & 0.1 & 31{,}463 & 0.02 & 0.0196 & 0.1076 & 0.0177\\
2{,}000 & 0.1 & 154{,}992 & 0.02 & 0.0196 & 0.1092 & 0.0179\\
2{,}000 & 0.5 & 30{,}999 & 0.02 & 0.0182 & 0.0904 & 0.0147\\
\bottomrule
\end{tabular}

\end{table}

\paragraph{Sample sizes and simulated bias.}
\Cref{tab:privacy} compares the bounds at finite parameters. Its lower-bound column is the smallest $n$ not excluded by \eqref{eq:dp-lower}, maximized over a grid of $(a,\tau)$; the rule column is the smallest $n$ covered by \cref{prop:dp-rule}; the published column uses the fixed-mixing rule (ROO) of \citet{tasnim2025reveal}, whose exact worst-case bias is $(M-1)/(n(e^{\varepsilon}-1)+M)$; and the earlier column is the per-cell lower bound of \citet[Lemma~4.4]{raskhodnikova2022sampling}, which requires $\beta_0\le0.02$ and $\varepsilon\le1/\log(1/\beta_0)$ and is given only in those rows. At $\varepsilon=\privEgEps$ the lower bound and the balancing rule are within $\privEgGapPercent\%$ of each other and of $C_\star$; at $\varepsilon=1$ their ratio is $\privGapAtOne$, against the limiting factor $(e^{\varepsilon}-1)/\varepsilon\approx\privOpenFactorAtOne$ of \cref{thm:privacy}(b). In the simulations (\cref{tab:privacy-acc}) the largest bias of the balancing rule occurs at the extremal two-level family in every row, and $\TV(q_S,\hat p_S)$ never exceeds the guarantee on any simulated sample. The six laws are a point mass, the extremal family, one heavy cell with all light cells at mean count $(1+d_\star)/\varepsilon'$, a Dirichlet draw, a Zipf law and the uniform law; for the uniform law, where the exact bias is zero by symmetry, the estimates lie between $\privNoiseMin$ and $\privNoiseMax$, the noise floor of the simulation.

\paragraph{The local class.}
A linear program maximizes $\E_pc(Y)-e^{\varepsilon}n\sum_kp(B_k)\qbar_p(B_k)$ over all $\varepsilon$-private generators on six instances with $n\le6$ and $M\le4$, for $\varepsilon\in\{0.2,1,2\}$ and two laws each; the maximum is negative in all $\privLpCases$ cases (largest value $\privLpMax$), as \cref{lem:dp-mean} requires. Enumeration confirms the privacy level of the truncated exponential weights on $\privLocalEnumCases$ small instances. At $M=2\cdot10^5$ and the two-level profile, the simulated bias of the rule in the proof of \cref{thm:privacy}(a) agrees with its response functional within $\privLocalMaxZ$ standard errors in all $\privLocalSimCases$ settings; at $\mu=0.5$, $\varepsilon=0.5$ and $\alpha=0.1$ it is $\privLocalEgBias$, against the leading term $\privLocalEgLeading$. For $\varepsilon\ge1$ the truncation level of the proof is $3$ or $4$ at this $M$, which raises the bias to $\privLocalTruncBias$, against $\privLocalTruncFree$ without truncation at $\mu=0.5$, $\varepsilon=1.5$, $\alpha=0.1$.

\section{Further Related Work}\label{app:related-more}
The covariance-with-the-score identity also appears in privacy lower bounds \citep{bun2014fingerprinting,cai2023score}. Information inequalities connect generalization with training dependence \citep{xu2017information,feldman2020does,brown2021memorization,attias2024information}. Completeness and Rao--Blackwellization supply the sufficiency framework \citep{blackwell1947conditional,lehmann1950completeness}. No estimator is unbiased for every continuous density \citep{rosenblatt1956remarks}; in parametric families, the conditional density of one observation given a complete sufficient statistic is the minimum-variance unbiased density estimator \citep{seheult1971unbiased}.

Copying tests and authenticity metrics compare generated and fresh samples \citep{meehan2020non,bhattacharjee2023data,alaa2022faithful}, and birthday-paradox tests estimate the support size of a generator from near-duplicates among its samples \citep{arora2017gans}. Leave-one-out likelihood changes measure a different aspect of memorization \citep{vandenburg2021memorization}. Tracing attacks detect from aggregate statistics whether a record was used \citep{dwork2015robust}, and membership inference attacks ask the same of generative models \citep{hilprecht2019monte}. For language models, copying is measured by the novelty of generated $n$-grams relative to training or web text \citep{mccoy2023much,merrill2024evaluating,lu2025ai}.

\end{document}